%% file: main.tex
\documentclass[journal]{IEEEtran}

\usepackage{cite}

\ifCLASSINFOpdf
  \usepackage[pdftex]{graphicx}
\else
\fi

\usepackage{amsmath}
\usepackage{amssymb}

\usepackage{algorithmic}

\usepackage{algorithm}

\usepackage{float}

\usepackage{stfloats}

\usepackage{comment}
\usepackage{color}
\usepackage{xcolor}
\usepackage{soul}
\usepackage{booktabs}
\usepackage{graphicx}
\usepackage{makecell}
\usepackage{subfig}
\begin{document}
\title{Benchmarking Neural Combinatorial Optimisation against Evolutionary and Local Search Methods for Multi-Objective Optimisation}

\markboth{\MakeLowercase{ar}X\MakeLowercase{iv preprint}}{}

\author{Yinchu~Feng, Qiuyue~Liu, Zimin~Liang, Chengrui~Gao, Leandro~L.~Minku, Chao~Qian, and~Miqing~Li$^{*}$%
\thanks{Y. Feng, Q. Liu, Z. Liang, L. L. Minku and M. Li ($^{*}$\textit{corresponding author}) are with the School of Computer Science, University of Birmingham, Birmingham, West Midlands B15 2TT, UK.}%
\thanks{Q. Liu is also with the School of Traffic and Transportation Engineering, Central South University, Changsha 410075, China.}%
\thanks{C. Gao and C. Qian are with the National Key Laboratory for Novel Software Technology, Nanjing University, and also with the School of Artificial Intelligence, Nanjing University, Nanjing 210023, China.}%
}

\maketitle

\begin{abstract}
Over the last decade, neural combinatorial optimisation (NCO) has emerged as a new paradigm for solving multi-objective combinatorial optimisation problems (MOCOPs). However, how NCO performs compared with traditional search methods (e.g., multi-objective evolutionary algorithms and local search) remains largely unexplored, especially given recent evidence that general-purpose local search heuristics are highly competitive on MOCOPs. We conduct a systematic comparative study of multi-objective NCO and traditional evolutionary and local search methods. Our results reveal that the effectiveness of NCO varies substantially across problem domains. For routing (e.g., TSP and CVRP) and flexible job shop scheduling problems, NCO generally outperforms traditional methods, whereas for knapsack problems, it performs significantly worse than its evolutionary counterparts. Moreover, we observe strong cross-size generalisation ability of NCO models for routing and scheduling problems. Models trained on randomly generated instances with small problem sizes or uniformly distributed data remain competitive on larger instances and, to a certain extent, on instances with fairly different distributions, compared to traditional methods which directly optimise these instances. These findings indicate the potential of NCO as a powerful alternative to traditional optimisation techniques in the multi-objective setting, and also suggest the need to develop effective NCO models for broader problems.
\end{abstract}


\IEEEpeerreviewmaketitle

\input{content}

\ifCLASSOPTIONcaptionsoff
  \newpage
\fi

\bibliographystyle{IEEEtran}
\bibliography{IEEEabrv,reference}

\end{document}


\maketitle

\section{Instance Augmentation}
\label{sec:supp_aug}

For single-objective Euclidean TSP, a standard set of eight transformations can be applied by flipping or rotating the 2D coordinate system. Given a location $(x, y)$, these are $\mathcal{T} = \{(x, y), (y, x), \\(x, 1-y), (y, 1-x), (1-x, y), (1-y, x), (1-x, 1-y), (1-y, 1-x)\}$. For an $m$-objective TSP, each objective maintains an independent coordinate representation, so the transformations can be applied per objective, yielding $|\mathcal{T}|^m = 8^m$ distinct transformations per instance. For the bi-objective TSP instances considered here, this gives $8^2 = 64$ augmented instances; as the bi-objective CVRP uses a single coordinate system, only $8^1 = 8$ augmented instances are generated per instance. It is worth mentioning that instance augmentation is not applicable to MOKP and MO-FJSP.

\section{Which Factor Drives the Advantage of NCO on Routing?}
\label{sec:supp_factors}

MOTSP and MOCVRP simultaneously exhibit permutation symmetry, sequential construction, geometric locality and structured constraints. This section examines which of these four factors drives the advantage of the NCO methods on routing. We first test permutation symmetry, and then examine the other three.

\subsection{Permutation Symmetry}

A tour can be constructed from any node. The NCO methods exploit this symmetry by starting their rollouts (i.e., constructed solutions) from different nodes~\cite{kwon2020pomo}. To test its effect, we change only how the same NCO models decode:
\begin{itemize}
    \item \emph{Greedy} constructs one greedy rollout per preference, from the first node.
    \item \emph{Multi-start} constructs $n$ greedy rollouts per preference, each from a different node, where $n$ is the problem size, as in POMO~\cite{kwon2020pomo}.
    \item \emph{Sampling} constructs $n$ rollouts per preference from the same first node, where each next node is drawn from the probabilities given by the model. It thus has as many rollouts as Multi-start, but no different starting nodes.
\end{itemize}

Tables~\ref{tab:supp_decoding_tsp} and~\ref{tab:supp_decoding_cvrp} report the results on the four in-distribution routing test sets, without augmentation. At $n=50$, no NCO method outperforms all traditional heuristics under any of the three ways of decoding. At $n=100$, the three ways of decoding lead to different results:
\begin{itemize}
    \item With Greedy, no NCO method outperforms all traditional heuristics.
    \item With Multi-start, WE-CA outperforms all traditional heuristics on MOTSP-100, and EMNH and WE-CA do so on MOCVRP-100.
    \item With Sampling, EMNH and WE-CA still outperform all traditional heuristics on MOCVRP-100, where EMNH even obtains a higher mean HV than with Multi-start. On MOTSP-100, however, SEMO outperforms all NCO methods.
\end{itemize}

Compared with Greedy, Multi-start improves the HV of every NCO method on every test set. Sampling recovers 72--83\% of this improvement on MOTSP and 78--118\% on MOCVRP, where a value above 100\% means that the HV is higher than that of Multi-start. On MOTSP-100 and MOCVRP-100, 93--100 of the 100 rollouts of a preference are distinct on average with Sampling, about as many as with Multi-start (97--100). These results indicate that the advantage of the NCO methods comes primarily from the number of distinct rollouts rather than from the symmetry itself.

\subsection{The Other Three Factors}

The other three factors are difficult to test directly. For sequential construction, a direct test would require NCO methods that are not constructive, whereas multi-objective NCO mainly follows the constructive paradigm. For geometric locality, the NCO methods take the node coordinates as input, so a direct test would require modifying the model architecture to take a distance matrix as input. For structured constraints, the NCO methods mask the infeasible choices at each construction step (e.g., on MOCVRP, the customers whose demand exceeds the remaining capacity), so a direct test would require redesigning the training paradigm. We therefore compare routing with two problems that lack some of these factors, i.e., the knapsack problem and MO-FJSP:
\begin{itemize}
    \item \emph{Sequential construction is not sufficient.} The NCO methods construct every solution step by step, yet they show no advantage on routing with Greedy, nor on the in-distribution knapsack test sets.
    \item \emph{Geometric locality is not necessary.} MO-FJSP has no coordinates, yet all NCO methods outperform all traditional heuristics on SD1-20$\times$10.
    \item \emph{No particular kind of structured constraint is necessary or sufficient.} The NCO methods show an advantage under the vehicle capacity of MOCVRP as well as under the precedence and machine constraints of MO-FJSP. However, they show no advantage on the in-distribution knapsack test sets, although the knapsack capacity is handled by the same masking mechanism as the vehicle capacity.
\end{itemize}

\subsection{Limits of This Analysis}

This analysis has two limits. First, the permutation symmetry is tested only at inference, whereas the routing models are trained with multiple starting nodes~\cite{kwon2020pomo,lin2022pareto}. Second, the problems differ in several factors at once, so comparing them shows whether a factor is necessary or sufficient, but not how much it contributes.

\begin{table*}[!htbp]
\centering
\footnotesize
\setlength{\tabcolsep}{2pt}
\resizebox{\linewidth}{!}{
\begin{tabular}{l|ccc|ccc}
\toprule
\textbf{Method} & \multicolumn{3}{c|}{\textbf{MOTSP-50}} & \multicolumn{3}{c}{\textbf{MOTSP-100}} \\
 & Greedy & Sampling & Multi-start & Greedy & Sampling & Multi-start \\
\midrule
Random & \makecell{8.15e+1 (2.49e+0)\\\textbf{0/0/9}} & \makecell{8.15e+1 (2.49e+0)\\\textbf{0/0/9}} & \makecell{8.15e+1 (2.49e+0)\\\textbf{0/0/9}} & \makecell{2.03e+2 (5.47e+0)\\\textbf{0/0/9}} & \makecell{2.03e+2 (5.47e+0)\\\textbf{0/0/9}} & \makecell{2.03e+2 (5.47e+0)\\\textbf{0/0/9}} \\
\midrule
NSGA-II & \makecell{4.13e+2 (1.77e+0)\\\textbf{7/0/2}} & \makecell{4.13e+2 (1.77e+0)\\\textbf{6/1/2}} & \makecell{4.13e+2 (1.77e+0)\\\textbf{4/2/3}} & \makecell{1.93e+3 (1.25e+1)\\\textbf{3/0/6}} & \makecell{1.93e+3 (1.25e+1)\\\textbf{3/0/6}} & \makecell{1.93e+3 (1.25e+1)\\\textbf{3/0/6}} \\
MOEA/D & \makecell{4.10e+2 (2.50e+0)\\\textbf{5/0/4}} & \makecell{4.10e+2 (2.50e+0)\\\textbf{2/2/5}} & \makecell{4.10e+2 (2.50e+0)\\\textbf{1/0/8}} & \makecell{1.88e+3 (1.72e+1)\\\textbf{1/0/8}} & \makecell{1.88e+3 (1.72e+1)\\\textbf{1/0/8}} & \makecell{1.88e+3 (1.72e+1)\\\textbf{1/0/8}} \\
SMS-EMOA & \makecell{4.11e+2 (2.13e+0)\\\textbf{6/0/3}} & \makecell{4.11e+2 (2.13e+0)\\\textbf{5/1/3}} & \makecell{4.11e+2 (2.13e+0)\\\textbf{2/1/6}} & \makecell{1.89e+3 (1.54e+1)\\\textbf{2/0/7}} & \makecell{1.89e+3 (1.54e+1)\\\textbf{2/0/7}} & \makecell{1.89e+3 (1.54e+1)\\\textbf{2/0/7}} \\
SEMO & \makecell{4.16e+2 (1.10e+0)\\\textbf{8/1/0}} & \makecell{4.16e+2 (1.10e+0)\\\textbf{8/1/0}} & \makecell{4.16e+2 (1.10e+0)\\\textbf{8/1/0}} & \makecell{2.01e+3 (3.94e+0)\\\textbf{9/0/0}} & \makecell{2.01e+3 (3.94e+0)\\\textbf{9/0/0}} & \makecell{2.01e+3 (3.94e+0)\\\textbf{8/0/1}} \\
PPLS/D-C & \makecell{4.16e+2 (1.14e+0)\\\textbf{8/1/0}} & \makecell{4.16e+2 (1.14e+0)\\\textbf{8/1/0}} & \makecell{4.16e+2 (1.14e+0)\\\textbf{8/1/0}} & \makecell{1.95e+3 (6.59e+0)\\\textbf{7/0/2}} & \makecell{1.95e+3 (6.59e+0)\\\textbf{4/0/5}} & \makecell{1.95e+3 (6.59e+0)\\\textbf{4/0/5}} \\
\midrule
PMOCO & \makecell{3.97e+2 (N/A)\\\textbf{1/0/8}} & \makecell{4.08e+2 (2.32e-1)\\\textbf{1/0/8}} & \makecell{4.11e+2 (N/A)\\\textbf{2/1/6}} & \makecell{1.94e+3 (N/A)\\\textbf{4/2/3}} & \makecell{1.98e+3 (5.31e-1)\\\textbf{6/1/2}} & \makecell{1.99e+3 (N/A)\\\textbf{5/1/3}} \\
EMNH & \makecell{4.00e+2 (N/A)\\\textbf{2/1/6}} & \makecell{4.10e+2 (2.57e-1)\\\textbf{2/2/5}} & \makecell{4.13e+2 (N/A)\\\textbf{4/2/3}} & \makecell{1.94e+3 (N/A)\\\textbf{4/2/3}} & \makecell{1.98e+3 (7.06e-1)\\\textbf{5/0/4}} & \makecell{1.99e+3 (N/A)\\\textbf{5/1/3}} \\
CNH & \makecell{4.01e+2 (N/A)\\\textbf{2/1/6}} & \makecell{4.10e+2 (1.95e-1)\\\textbf{2/2/5}} & \makecell{4.13e+2 (N/A)\\\textbf{4/2/3}} & \makecell{1.94e+3 (N/A)\\\textbf{4/2/3}} & \makecell{1.98e+3 (5.50e-1)\\\textbf{6/1/2}} & \makecell{1.99e+3 (N/A)\\\textbf{7/0/2}} \\
WE-CA & \makecell{4.04e+2 (N/A)\\\textbf{4/0/5}} & \makecell{4.12e+2 (1.67e-1)\\\textbf{5/2/2}} & \makecell{4.15e+2 (N/A)\\\textbf{7/0/2}} & \makecell{1.97e+3 (N/A)\\\textbf{8/0/1}} & \makecell{2.00e+3 (4.42e-1)\\\textbf{8/0/1}} & \makecell{2.01e+3 (N/A)\\\textbf{9/0/0}} \\
\bottomrule

\end{tabular}}
\caption{Results on MOTSP under three ways of decoding, without augmentation. HV (mean and SD) over 20 instances, where the traditional heuristics and Sampling use 20 independent runs per instance; SD is not applicable (N/A) to Greedy and Multi-start. The results of the traditional heuristics do not depend on the decoding and are repeated in every column. Bold numbers count the comparisons in which the algorithm is statistically better/equal/worse (b/e/w), by the Wilcoxon signed-rank test with Holm correction over the 45 pairs of the 10 methods in each column, where the run of median HV on each instance is used for the traditional heuristics and Sampling.}
\label{tab:supp_decoding_tsp}
\end{table*}

\begin{table*}[!htbp]
\centering
\footnotesize
\setlength{\tabcolsep}{2pt}
\resizebox{\linewidth}{!}{
\begin{tabular}{l|ccc|ccc}
\toprule
\textbf{Method} & \multicolumn{3}{c|}{\textbf{MOCVRP-50}} & \multicolumn{3}{c}{\textbf{MOCVRP-100}} \\
 & Greedy & Sampling & Multi-start & Greedy & Sampling & Multi-start \\
\midrule
Random & \makecell{0.00e+0 (0.00e+0)\\\textbf{0/0/9}} & \makecell{0.00e+0 (0.00e+0)\\\textbf{0/0/9}} & \makecell{0.00e+0 (0.00e+0)\\\textbf{0/0/9}} & \makecell{0.00e+0 (0.00e+0)\\\textbf{0/0/9}} & \makecell{0.00e+0 (0.00e+0)\\\textbf{0/0/9}} & \makecell{0.00e+0 (0.00e+0)\\\textbf{0/0/9}} \\
\midrule
NSGA-II & \makecell{1.02e+0 (4.14e-2)\\\textbf{6/2/1}} & \makecell{1.02e+0 (4.14e-2)\\\textbf{4/4/1}} & \makecell{1.02e+0 (4.14e-2)\\\textbf{4/4/1}} & \makecell{3.96e-1 (6.82e-2)\\\textbf{3/3/3}} & \makecell{3.96e-1 (6.82e-2)\\\textbf{3/1/5}} & \makecell{3.96e-1 (6.82e-2)\\\textbf{3/1/5}} \\
MOEA/D & \makecell{1.00e+0 (5.90e-2)\\\textbf{5/3/1}} & \makecell{1.00e+0 (5.90e-2)\\\textbf{3/5/1}} & \makecell{1.00e+0 (5.90e-2)\\\textbf{2/6/1}} & \makecell{4.33e-1 (5.80e-2)\\\textbf{6/1/2}} & \makecell{4.33e-1 (5.80e-2)\\\textbf{5/0/4}} & \makecell{4.33e-1 (5.80e-2)\\\textbf{5/0/4}} \\
SMS-EMOA & \makecell{1.00e+0 (5.24e-2)\\\textbf{5/2/2}} & \makecell{1.00e+0 (5.24e-2)\\\textbf{3/4/2}} & \makecell{1.00e+0 (5.24e-2)\\\textbf{2/5/2}} & \makecell{3.98e-1 (6.87e-2)\\\textbf{3/3/3}} & \makecell{3.98e-1 (6.87e-2)\\\textbf{3/1/5}} & \makecell{3.98e-1 (6.87e-2)\\\textbf{3/1/5}} \\
SEMO & \makecell{1.06e+0 (2.86e-2)\\\textbf{9/0/0}} & \makecell{1.06e+0 (2.86e-2)\\\textbf{9/0/0}} & \makecell{1.06e+0 (2.86e-2)\\\textbf{9/0/0}} & \makecell{5.38e-1 (4.44e-2)\\\textbf{8/1/0}} & \makecell{5.38e-1 (4.44e-2)\\\textbf{6/1/2}} & \makecell{5.38e-1 (4.44e-2)\\\textbf{6/1/2}} \\
PPLS/D-C & \makecell{1.02e+0 (3.36e-2)\\\textbf{5/3/1}} & \makecell{1.02e+0 (3.36e-2)\\\textbf{3/5/1}} & \makecell{1.02e+0 (3.36e-2)\\\textbf{3/5/1}} & \makecell{1.32e-1 (5.10e-2)\\\textbf{2/0/7}} & \makecell{1.32e-1 (5.10e-2)\\\textbf{1/0/8}} & \makecell{1.32e-1 (5.10e-2)\\\textbf{1/0/8}} \\
\midrule
PMOCO & \makecell{3.16e-1 (N/A)\\\textbf{1/0/8}} & \makecell{6.36e-1 (2.93e-2)\\\textbf{1/0/8}} & \makecell{6.55e-1 (N/A)\\\textbf{1/0/8}} & \makecell{5.10e-2 (N/A)\\\textbf{1/0/8}} & \makecell{2.59e-1 (1.83e-2)\\\textbf{2/0/7}} & \makecell{2.27e-1 (N/A)\\\textbf{2/0/7}} \\
EMNH & \makecell{9.17e-1 (N/A)\\\textbf{3/1/5}} & \makecell{1.01e+0 (7.98e-3)\\\textbf{3/5/1}} & \makecell{1.02e+0 (N/A)\\\textbf{3/5/1}} & \makecell{5.33e-1 (N/A)\\\textbf{8/1/0}} & \makecell{6.13e-1 (5.52e-3)\\\textbf{9/0/0}} & \makecell{6.01e-1 (N/A)\\\textbf{8/1/0}} \\
CNH & \makecell{7.32e-1 (N/A)\\\textbf{2/0/7}} & \makecell{9.17e-1 (1.52e-2)\\\textbf{2/0/7}} & \makecell{9.53e-1 (N/A)\\\textbf{2/2/5}} & \makecell{3.12e-1 (N/A)\\\textbf{3/2/4}} & \makecell{5.16e-1 (1.12e-2)\\\textbf{6/1/2}} & \makecell{5.34e-1 (N/A)\\\textbf{6/1/2}} \\
WE-CA & \makecell{8.53e-1 (N/A)\\\textbf{3/1/5}} & \makecell{9.78e-1 (8.47e-3)\\\textbf{3/5/1}} & \makecell{1.01e+0 (N/A)\\\textbf{3/5/1}} & \makecell{4.40e-1 (N/A)\\\textbf{4/3/2}} & \makecell{5.76e-1 (5.88e-3)\\\textbf{8/0/1}} & \makecell{5.89e-1 (N/A)\\\textbf{8/1/0}} \\
\bottomrule
\end{tabular}}
\caption{Results on MOCVRP under three ways of decoding.}
\label{tab:supp_decoding_cvrp}
\end{table*}

\section{When Should NCO Be Expected to Outperform Traditional Heuristics?}
\label{sec:supp_when}

This section analyses when NCO should be expected to outperform the traditional heuristics from three perspectives, i.e., the type of problem, the problem size and the distribution of the instances.
\begin{itemize}
    \item \emph{Type of problem.} NCO should be expected to outperform the traditional heuristics on problems where the order of the decisions matters, such as routing and scheduling. Table~\ref{tab:supp_verdicts} shows an advantage of NCO on routing and scheduling, but not on the knapsack, whose solutions are sets, except on MOKP-500.
    \item \emph{Problem size.} As the problem size increases, the search space grows, and the traditional heuristics get less far within a fixed budget of $10^7$ function evaluations (FEs). NCO should be expected to outperform them on large enough instances. With $10^7$ function evaluations, as in our study, this size is about 100 nodes on routing and about 200 operations on scheduling (20 jobs and 10 machines). Without augmentation, Table~\ref{tab:supp_verdicts} shows no advantage below these sizes, and an advantage from these sizes upward on every in-distribution and cross-size test set of routing and scheduling. On the knapsack problem, NCO catches up with the traditional heuristics only at 500 items, where EMNH outperforms all of them.
    \item \emph{Distribution of the instances.} NCO should be expected to show an advantage on instances from the training distribution, but not on out-of-distribution instances. Without augmentation, Table~\ref{tab:supp_verdicts} shows no advantage on any of the eight cross-distribution test sets. With augmentation, NCO recovers the advantage on three of the four routing sets, but not on Clu-100, where SEMO still outperforms every NCO method.
\end{itemize}

Table~\ref{tab:supp_verdicts} below reports which paradigm, i.e., NCO or search heuristics (MOEAs and local search), leads on each test set.

\begin{table*}[!htbp]
\centering
\footnotesize
\setlength{\tabcolsep}{2pt}
\scalebox{0.9}{
\begin{tabular}{lcc@{\hspace{7pt}}ccc@{\hspace{7pt}}cc}
\toprule
& \multicolumn{2}{c}{\textbf{In-distribution}} & \multicolumn{3}{c}{\textbf{Cross-size}} &
\multicolumn{2}{c}{\textbf{Cross-distribution}} \\
\cmidrule(lr){2-3} \cmidrule(lr){4-6} \cmidrule(lr){7-8}
\textbf{MOTSP} & 50 & 100 & 150 & 200 & 500 & Kro-100 & Clu-100 \\
\quad w/o Aug & $-$ & $+$ & $+$ & $+$ & $+$ & $-$ & $-$ \\
\quad w/ Aug & $+$ & $+$ & $+$ & $+$ & $+$ & $+$ & $-$ \\
\midrule
\textbf{MOCVRP} & 50 & 100 & 150 & 200 & 500 & XML-Rand-100 & XML-Clu-100 \\
\quad w/o Aug & $=$ & $+$ & $+$ & $+$ & $+$ & $=$ & $=$ \\
\quad w/ Aug & $=$ & $+$ & $+$ & $+$ & $+$ & $+$ & $+$ \\
\midrule
\textbf{MOKP} & 100 & 200 & 150 & 200 & 500 & \makecell{Gaussian\\Value-100} & \makecell{Gaussian\\Weight-100} \\
& $-$ & $-$ & $-$ & $-$ & $+$ & $-$ & $-$ \\
\midrule
\textbf{MO-FJSP} & SD1-10$\times$5 & SD1-20$\times$10 & SD1-30$\times$10 & SD1-40$\times$10 & & SD2-20$\times$10 & Brandimarte \\
& $=$ & $+$ & $+$ & $+$ & & $=$ & $-$ \\
\bottomrule
\end{tabular}}
\caption{Comparison of the NCO methods with the search methods. Each search method has 20 independent runs of $10^7$ function evaluations (FEs) per instance, and counts on each instance by the particular run with the median final HV. 
For NCO, the HV is computed on all non-dominated rollouts of the 101 preferences.
w/o Aug and w/ Aug: NCO without and with instance augmentation on routing. Symbol $+$ means that, on the test set, at least one NCO method performs significantly better than all the search heuristics (a Wilcoxon signed-rank test over the instances at the 0.05 significance level, Holm-corrected within each test set). 
Symbol $-$ means that at least one search heuristic performs significantly better than all the NCO methods. Symbol $=$ means neither is the case.}
\label{tab:supp_verdicts}
\end{table*}

\clearpage
\section{Results with More Preferences}
\label{sec:supp_w10001}

In the paper, all NCO methods use 101 preferences, following the default setting in multi-objective NCO literature~\cite{lin2022pareto,chen2023efficient,chen2025rethinking,fan2024conditional,fan2025preference}. Here, we report the results with 10,001 preferences on MOKP-100, MOTSP-100 and MOCVRP-100. We consider the three single-model NCO methods (PMOCO, CNH and WE-CA). Note that using 10,001 preferences is impractical for multi-model EMNH, since it fine-tunes and stores a separate model for each preference. As in the main paper, the HV of an NCO method is computed on the non-dominated set of all its rollouts. Table~\ref{tab:supp_w10001} reports the results.

With 10,001 preferences, the HV of the NCO methods rises, except for PMOCO on MOCVRP-100, where it stays the same. On MOTSP-100 and MOCVRP-100, more preferences do not change the results of the comparison between the NCO methods and the traditional heuristics. On MOKP-100, they do:
\begin{itemize}
    \item With 101 preferences, PMOCO and CNH perform worse than all five traditional heuristics.
    \item With 10,001 preferences, PMOCO performs comparably to SEMO, and CNH performs better than SEMO and comparably to SMS-EMOA and PPLS/D-C.
    \item In both cases, NSGA-II and MOEA/D perform better than all three NCO methods.
\end{itemize}

However, with 10,001 preferences, inference takes 96 to 114 times as long as with 101, since the time grows in proportion to the number of preferences.

\begin{table*}[!htbp]
\centering
\footnotesize
\setlength{\tabcolsep}{1pt}
\scalebox{0.80}{%
\begin{tabular}{l|cc|cc|cc}
\toprule
\textbf{Method} & \multicolumn{2}{c|}{\textbf{MOKP-100}} & \multicolumn{2}{c|}{\textbf{MOTSP-100}} & \multicolumn{2}{c}{\textbf{MOCVRP-100}} \\
 & 101 & 10,001 & 101 & 10,001 & 101 & 10,001 \\
\midrule
Random & \makecell{17.18 (1.51)\\\textbf{0/0/8}} & \makecell{17.18 (1.51)\\\textbf{0/0/8}} & \makecell{203.4 (5.5)\\\textbf{0/0/11}} & \makecell{203.4 (5.5)\\\textbf{0/0/11}} & \makecell{0.0000 (0.0000)\\\textbf{0/0/11}} & \makecell{0.0000 (0.0000)\\\textbf{0/0/11}} \\
\midrule
NSGA-II & \makecell{77.63 (0.01)\\\textbf{8/0/0}} & \makecell{77.63 (0.01)\\\textbf{8/0/0}} & \makecell{1925.9 (12.5)\\\textbf{3/0/8}} & \makecell{1925.9 (12.5)\\\textbf{3/0/8}} & \makecell{0.3960 (0.0682)\\\textbf{3/2/6}} & \makecell{0.3960 (0.0682)\\\textbf{3/2/6}} \\
MOEA/D & \makecell{77.60 (0.03)\\\textbf{7/0/1}} & \makecell{77.60 (0.03)\\\textbf{7/0/1}} & \makecell{1879.6 (17.2)\\\textbf{1/0/10}} & \makecell{1879.6 (17.2)\\\textbf{1/0/10}} & \makecell{0.4334 (0.0580)\\\textbf{6/0/5}} & \makecell{0.4334 (0.0580)\\\textbf{6/0/5}} \\
SMS-EMOA & \makecell{77.57 (0.04)\\\textbf{6/0/2}} & \makecell{77.57 (0.04)\\\textbf{5/1/2}} & \makecell{1889.5 (15.4)\\\textbf{2/0/9}} & \makecell{1889.5 (15.4)\\\textbf{2/0/9}} & \makecell{0.3978 (0.0687)\\\textbf{3/2/6}} & \makecell{0.3978 (0.0687)\\\textbf{3/2/6}} \\
SEMO & \makecell{77.30 (0.17)\\\textbf{3/1/4}} & \makecell{77.30 (0.17)\\\textbf{1/2/5}} & \makecell{2005.6 (3.9)\\\textbf{7/0/4}} & \makecell{2005.6 (3.9)\\\textbf{7/0/4}} & \makecell{0.5379 (0.0444)\\\textbf{7/1/3}} & \makecell{0.5379 (0.0444)\\\textbf{7/1/3}} \\
PPLS/D-C & \makecell{77.51 (0.05)\\\textbf{5/0/3}} & \makecell{77.51 (0.05)\\\textbf{4/1/3}} & \makecell{1954.1 (6.6)\\\textbf{4/0/7}} & \makecell{1954.1 (6.6)\\\textbf{4/0/7}} & \makecell{0.1322 (0.0510)\\\textbf{1/0/10}} & \makecell{0.1322 (0.0510)\\\textbf{1/0/10}} \\
\midrule
PMOCO & \makecell{77.08 (N/A)\\\textbf{2/0/6}} & \makecell{77.31 (N/A)\\\textbf{1/1/6}} & \makecell{1987.5 (N/A)\\\textbf{5/0/6}} & \makecell{1991.7 (N/A)\\\textbf{5/0/6}} & \makecell{0.2270 (N/A)\\\textbf{2/0/9}} & \makecell{0.2270 (N/A)\\\textbf{2/0/9}} \\
CNH & \makecell{76.86 (N/A)\\\textbf{1/0/7}} & \makecell{77.53 (N/A)\\\textbf{4/2/2}} & \makecell{1990.2 (N/A)\\\textbf{6/0/5}} & \makecell{1994.7 (N/A)\\\textbf{6/0/5}} & \makecell{0.5345 (N/A)\\\textbf{7/1/3}} & \makecell{0.5670 (N/A)\\\textbf{7/1/3}} \\
WE-CA & \makecell{77.39 (N/A)\\\textbf{3/1/4}} & \makecell{77.41 (N/A)\\\textbf{2/1/5}} & \makecell{2007.8 (N/A)\\\textbf{8/2/1}} & \makecell{2010.3 (N/A)\\\textbf{8/1/2}} & \makecell{0.5891 (N/A)\\\textbf{9/1/1}} & \makecell{0.5962 (N/A)\\\textbf{9/0/2}} \\
\midrule
PMOCO-Aug & -- & -- & \makecell{2007.8 (N/A)\\\textbf{8/2/1}} & \makecell{2010.1 (N/A)\\\textbf{8/1/2}} & \makecell{0.3388 (N/A)\\\textbf{3/2/6}} & \makecell{0.3388 (N/A)\\\textbf{3/2/6}} \\
CNH-Aug & -- & -- & \makecell{2008.5 (N/A)\\\textbf{8/2/1}} & \makecell{2013.8 (N/A)\\\textbf{10/0/1}} & \makecell{0.5986 (N/A)\\\textbf{9/1/1}} & \makecell{0.6298 (N/A)\\\textbf{10/0/1}} \\
WE-CA-Aug & -- & -- & \makecell{2020.6 (N/A)\\\textbf{11/0/0}} & \makecell{2021.9 (N/A)\\\textbf{11/0/0}} & \makecell{0.6417 (N/A)\\\textbf{11/0/0}} & \makecell{0.6475 (N/A)\\\textbf{11/0/0}} \\
\bottomrule
\end{tabular}}
\caption{Results with 101 and 10,001 preferences on the in-distribution test sets. HV (mean and SD) over 20 instances, where the traditional heuristics use 20 independent runs per instance. SD is not applicable (N/A) to the NCO methods. Bold numbers count the comparisons in which the algorithm is statistically better/equal/worse (b/e/w), by the Wilcoxon signed-rank test with Holm correction over all pairs of methods in each column, where the run with the median HV on each instance is used for search methods. -Aug: with instance augmentation (not applicable to MOKP).}
\label{tab:supp_w10001}
\end{table*}

\clearpage

\section{Cross-distribution Test Sets}
\label{sec:supp_sets}

Table~\ref{tab:supp_sets} gives the distribution and source of each cross-distribution test set. Each test set has 20 instances, except the Brandimarte benchmark~\cite{brandimarte1993routing}, which has 15 instances.

\begin{table*}[!htbp]
\centering
\scriptsize
\setlength{\tabcolsep}{4pt}
\begin{tabular}{l|p{6.4cm}|p{5.5cm}}
\toprule
\textbf{Test set} & \textbf{Distribution} & \textbf{Source} \\
\midrule
\multicolumn{3}{l}{\textit{MOTSP}} \\
Kro-100 & Cities uniform on a $4000 \times 2000$ integer grid, scaled to $[0, 1] \times [0, 0.5]$ & kroA--E100 of TSPLIB~\cite{reinelt1991tsplib} and five we drew on the same grid \\
Clu-100 & Cities in four clusters, with uniform centres and normal offsets of SD 0.1 of the side & DIMACS generator with the settings of~\cite{lust2010twophase} \\
\midrule
\multicolumn{3}{l}{\textit{MOCVRP}} \\
XML-Rand-100 & Depot at the centre, customers uniform, demands uniform from 1 to 10, capacity 45 to 70 & XML100, group 2123~\cite{queiroga2022} \\
XML-Clu-100 & Depot at the centre, customers in clusters, demands uniform from 1 to 10, capacity 45 to 71 & XML100, group 2223~\cite{queiroga2022} \\
\midrule
\multicolumn{3}{l}{\textit{MOKP}} \\
Gaussian Value-100 & Item values from $N(0.5, 0.125^2)$ truncated to $(0, 1)$, weights uniform, capacity 25 & This work \\
Gaussian Weight-100 & Item weights from $N(0.5, 0.125^2)$ truncated to $(0, 1)$, values uniform, capacity 25 & This work \\
\midrule
\multicolumn{3}{l}{\textit{MO-FJSP}} \\
SD2-20$\times$10 & 20 jobs on 10 machines, 10 operations per job, each machine's processing time drawn from $U(1, 99)$ & SD2 of~\cite{wang2024flexible}, as released with DCAN~\cite{smit2026neural} \\
Brandimarte & 15 instances, 10 to 30 jobs on 4 to 15 machines, processing times from 1 to 29 & Public benchmark~\cite{brandimarte1993routing} \\
\bottomrule
\end{tabular}
\caption{Distribution and source of the cross-distribution test sets. Each Kro-100 instance pairs two of the ten kro instances, one per objective.}
\label{tab:supp_sets}
\end{table*}

\section{MOKP with Different Capacities}
\label{sec:supp_capacity}

In the main paper, the cross-size test sets of MOKP use the capacity $c = n/4$, which keeps the capacity at about half of the total weight of the items at every size, as in training at $n = 100$ with capacity $c=25$. 

Here, we compare the results with those of the fixed capacity $c = 25$, on the same instance sets. With $c = 25$, the capacity is 33\%, 25\% and 10\% of the expected total weight at $n = 150$, $200$ and $500$, respectively, so larger instances are also tighter. In both cases, the NCO methods use the models trained at $n = 100$ with $c = 25$. 

Table~\ref{tab:supp_capacity} reports the results of all ten methods, i.e., the three MOEAs (NSGA-II, MOEA/D and SMS-EMOA), the two local search methods (SEMO and PPLS/D-C), and the four NCO methods (PMOCO, EMNH, CNH and WE-CA), together with random sampling as the baseline.

\begin{table*}[!htbp]
\centering
\footnotesize
\setlength{\tabcolsep}{2pt}
\scalebox{0.82}{%
\begin{tabular}{l|cc|cc|cc}
\toprule
\textbf{Method} & \multicolumn{2}{c|}{$n=150$} & \multicolumn{2}{c|}{$n=200$} & \multicolumn{2}{c}{$n=500$} \\
 & $c = 25$ & $c = n/4$ & $c = 25$ & $c = n/4$ & $c = 25$ & $c = n/4$ \\
\midrule
Random & \makecell{3.26e+1 (2.48e+0)\\\textbf{0/0/9}} & \makecell{2.02e+1 (2.50e+0)\\\textbf{0/0/9}} & \makecell{3.69e+1 (2.89e+0)\\\textbf{0/0/9}} & \makecell{1.96e+1 (2.88e+0)\\\textbf{0/0/9}} & \makecell{3.63e+1 (3.81e+0)\\\textbf{0/0/9}} & \makecell{1.53e-2 (5.95e-2)\\\textbf{0/0/9}} \\
\midrule
NSGA-II & \makecell{1.51e+2 (5.88e-2)\\\textbf{9/0/0}} & \makecell{1.86e+2 (8.26e-2)\\\textbf{9/0/0}} & \makecell{2.07e+2 (1.03e-1)\\\textbf{9/0/0}} & \makecell{3.54e+2 (2.02e-1)\\\textbf{9/0/0}} & \makecell{4.99e+2 (5.42e-1)\\\textbf{9/0/0}} & \makecell{1.99e+3 (3.15e+0)\\\textbf{8/0/1}} \\
MOEA/D & \makecell{1.51e+2 (1.13e-1)\\\textbf{8/0/1}} & \makecell{1.86e+2 (1.25e-1)\\\textbf{8/0/1}} & \makecell{2.07e+2 (1.64e-1)\\\textbf{8/0/1}} & \makecell{3.53e+2 (3.19e-1)\\\textbf{6/0/3}} & \makecell{4.97e+2 (8.45e-1)\\\textbf{8/0/1}} & \makecell{1.97e+3 (4.14e+0)\\\textbf{5/1/3}} \\
SMS-EMOA & \makecell{1.51e+2 (1.61e-1)\\\textbf{7/0/2}} & \makecell{1.86e+2 (2.08e-1)\\\textbf{5/2/2}} & \makecell{2.07e+2 (2.60e-1)\\\textbf{7/0/2}} & \makecell{3.52e+2 (5.72e-1)\\\textbf{4/1/4}} & \makecell{4.95e+2 (1.57e+0)\\\textbf{7/0/2}} & \makecell{1.95e+3 (7.36e+0)\\\textbf{4/0/5}} \\
SEMO & \makecell{1.50e+2 (3.83e-1)\\\textbf{4/1/4}} & \makecell{1.85e+2 (2.82e-1)\\\textbf{3/1/5}} & \makecell{2.06e+2 (4.27e-1)\\\textbf{6/0/3}} & \makecell{3.53e+2 (4.62e-1)\\\textbf{4/1/4}} & \makecell{4.91e+2 (1.46e+0)\\\textbf{6/0/3}} & \makecell{1.98e+3 (4.16e+0)\\\textbf{7/0/2}} \\
PPLS/D-C & \makecell{1.51e+2 (2.53e-1)\\\textbf{5/1/3}} & \makecell{1.85e+2 (3.03e-1)\\\textbf{3/1/5}} & \makecell{2.06e+2 (4.97e-1)\\\textbf{5/0/4}} & \makecell{3.49e+2 (2.17e+0)\\\textbf{2/0/7}} & \makecell{4.72e+2 (8.29e+0)\\\textbf{5/0/4}} & \makecell{1.77e+3 (5.70e+1)\\\textbf{1/1/7}} \\
\midrule
PMOCO & \makecell{1.48e+2 (N/A)\\\textbf{2/1/6}} & \makecell{1.85e+2 (N/A)\\\textbf{2/0/7}} & \makecell{1.97e+2 (N/A)\\\textbf{2/1/6}} & \makecell{3.51e+2 (N/A)\\\textbf{3/0/6}} & \makecell{1.05e+2 (N/A)\\\textbf{1/0/8}} & \makecell{1.97e+3 (N/A)\\\textbf{5/1/3}} \\
EMNH & \makecell{1.49e+2 (N/A)\\\textbf{2/1/6}} & \makecell{1.86e+2 (N/A)\\\textbf{6/1/2}} & \makecell{1.98e+2 (N/A)\\\textbf{2/1/6}} & \makecell{3.54e+2 (N/A)\\\textbf{8/0/1}} & \makecell{4.23e+2 (N/A)\\\textbf{3/1/5}} & \makecell{2.00e+3 (N/A)\\\textbf{9/0/0}} \\
CNH & \makecell{1.45e+2 (N/A)\\\textbf{1/0/8}} & \makecell{1.83e+2 (N/A)\\\textbf{1/0/8}} & \makecell{1.74e+2 (N/A)\\\textbf{1/0/8}} & \makecell{3.48e+2 (N/A)\\\textbf{1/0/8}} & \makecell{1.57e+2 (N/A)\\\textbf{2/0/7}} & \makecell{1.82e+3 (N/A)\\\textbf{2/1/6}} \\
WE-CA & \makecell{1.51e+2 (N/A)\\\textbf{4/2/3}} & \makecell{1.86e+2 (N/A)\\\textbf{5/1/3}} & \makecell{2.05e+2 (N/A)\\\textbf{4/0/5}} & \makecell{3.54e+2 (N/A)\\\textbf{7/0/2}} & \makecell{4.07e+2 (N/A)\\\textbf{3/1/5}} & \makecell{1.80e+3 (N/A)\\\textbf{1/2/6}} \\
\bottomrule
\end{tabular}}
\caption{Results on MOKP with the fixed capacity $c = 25$ and the capacity $c = n/4$, on the same instances. HV (mean and SD) over 20 instances, where the traditional heuristics use 20 independent runs per instance; SD is not applicable (N/A) to the NCO methods. Bold numbers count the comparisons in which the algorithm is statistically better/equal/worse (b/e/w), by the Wilcoxon signed-rank test with Holm correction over all pairs of methods in each column, where the run of median HV on each instance is used for the traditional heuristics.}
\label{tab:supp_capacity}
\end{table*}

\begin{itemize}
    \item With $c = 25$, the three MOEAs outperform every NCO method at $n = 150$, and all five traditional heuristics do so at $n = 200$ and $n = 500$.
    \item With $c = n/4$, only NSGA-II and MOEA/D outperform every NCO method at $n = 150$, and only NSGA-II does so at $n = 200$. At $n = 500$, no traditional heuristic does so, and EMNH outperforms all traditional heuristics.
\end{itemize}
As a result, with a fixed capacity, NCO falls further behind on larger instances mainly because the capacity becomes tighter, rather than because the instances are larger.

\section{Sensitivity to the Parameters of the Traditional Heuristics}
\label{sec:supp_sens}

This section reports the detailed results of the sensitivity analysis. We change one parameter of a method at a time and keep the others at the main setting used in the main paper.

For the three MOEAs (NSGA-II, MOEA/D and SMS-EMOA), we test the mutation rate $p_m$ (main: 0.05 on routing and 1 on knapsack and scheduling; tested: 0.01, 0.1 and 0.5), the crossover rate $p_c$ (main: 1; tested: 0.8 and 0.9) and the population size $N$ (main: 100; tested: 50 and 200). 

For PPLS/D-C, we test the number of threads $L$ (main: 20; tested: 10 and 40). SEMO has no such parameters. 

The analysis uses the eight in-distribution test sets, two for each of the four problems (MOTSP, MOCVRP, MOKP and MO-FJSP). As in the main paper, each method is run 20 times on each of the 20 instances, with $10^7$ function evaluations per run. Tables~\ref{tab:supp_sens_routing} and~\ref{tab:supp_sens_kp_fjsp} report the results of the three MOEAs, and Table~\ref{tab:supp_sens_ls} reports those of PPLS/D-C.

\begin{table*}[!t]
\centering
\scriptsize
\setlength{\tabcolsep}{4.5pt}
\renewcommand{\arraystretch}{1.15}
\begin{tabular}{ll|c|ccc|cc|cc}
\toprule
 & & & \multicolumn{3}{c|}{\textbf{Mutation rate $p_m$}} & \multicolumn{2}{c|}{\textbf{Crossover rate $p_c$}} & \multicolumn{2}{c}{\textbf{Population size $N$}} \\
\textbf{Test set} & \textbf{Method} & \textbf{Main} & 0.01 & 0.1 & 0.5 & 0.8 & 0.9 & 50 & 200 \\
\midrule
MOTSP-50 & NSGA-II & 4.13e+2 & 4.06e+2$\downarrow$ & 4.14e+2$\uparrow$ & 4.16e+2$\uparrow$ & 4.13e+2$\uparrow$ & 4.13e+2 & 4.10e+2$\downarrow$ & 4.13e+2 \\
 & MOEA/D & 4.10e+2 & 3.99e+2$\downarrow$ & 4.12e+2$\uparrow$ & 4.15e+2$\uparrow$ & 4.11e+2$\uparrow$ & 4.11e+2$\uparrow$ & 4.09e+2$\downarrow$ & 4.10e+2$\uparrow$ \\
 & SMS-EMOA & 4.11e+2 & 4.01e+2$\downarrow$ & 4.13e+2$\uparrow$ & 4.15e+2$\uparrow$ & 4.13e+2$\uparrow$ & 4.12e+2$\uparrow$ & 4.11e+2 & 4.11e+2$\downarrow$ \\
\midrule
MOTSP-100 & NSGA-II & 1.93e+3 & 1.82e+3$\downarrow$ & 1.95e+3$\uparrow$ & 1.98e+3$\uparrow$ & 1.95e+3$\uparrow$ & 1.94e+3$\uparrow$ & 1.88e+3$\downarrow$ & 1.93e+3 \\
 & MOEA/D & 1.88e+3 & 1.78e+3$\downarrow$ & 1.91e+3$\uparrow$ & 1.97e+3$\uparrow$ & 1.89e+3$\uparrow$ & 1.89e+3$\uparrow$ & 1.86e+3$\downarrow$ & 1.89e+3$\uparrow$ \\
 & SMS-EMOA & 1.89e+3 & 1.77e+3$\downarrow$ & 1.93e+3$\uparrow$ & 1.98e+3$\uparrow$ & 1.93e+3$\uparrow$ & 1.91e+3$\uparrow$ & 1.90e+3$\uparrow$ & 1.87e+3$\downarrow$ \\
\midrule
MOCVRP-50 & NSGA-II & 1.02e+0 & 9.58e-1$\downarrow$ & 1.04e+0 & 1.07e+0$\uparrow$ & 1.03e+0 & 1.03e+0 & 1.02e+0 & 1.02e+0 \\
 & MOEA/D & 1.01e+0 & 9.48e-1$\downarrow$ & 1.03e+0$\uparrow$ & 1.05e+0$\uparrow$ & 1.01e+0 & 1.01e+0 & 9.95e-1 & 1.01e+0 \\
 & SMS-EMOA & 9.98e-1 & 9.38e-1$\downarrow$ & 1.02e+0$\uparrow$ & 1.07e+0$\uparrow$ & 1.02e+0$\uparrow$ & 1.01e+0$\uparrow$ & 1.03e+0$\uparrow$ & 9.43e-1$\downarrow$ \\
\midrule
MOCVRP-100 & NSGA-II & 3.93e-1 & 2.59e-1$\downarrow$ & 4.44e-1$\uparrow$ & 5.05e-1$\uparrow$ & 4.15e-1$\uparrow$ & 4.17e-1$\uparrow$ & 4.13e-1$\uparrow$ & 3.98e-1 \\
 & MOEA/D & 4.33e-1 & 3.21e-1$\downarrow$ & 4.56e-1$\uparrow$ & 5.07e-1$\uparrow$ & 4.18e-1 & 4.26e-1 & 4.17e-1 & 4.27e-1 \\
 & SMS-EMOA & 3.97e-1 & 3.01e-1$\downarrow$ & 4.24e-1$\uparrow$ & 4.88e-1$\uparrow$ & 4.18e-1$\uparrow$ & 4.02e-1 & 4.17e-1$\uparrow$ & 3.44e-1$\downarrow$ \\
\bottomrule
\end{tabular}
\caption{Sensitivity of the three MOEAs on the routing test sets. Main: the main setting ($p_c=1$, $N=100$ and $p_m=0.05$). Each cell gives the HV of the run with the median HV, averaged over the 20 instances. $\uparrow$ and $\downarrow$ mark a significantly higher and lower HV than with the main setting (Wilcoxon signed-rank test on the median runs of the 20 instances, with Holm's correction over the seven tested values of a method on a test set, at the 0.05 level).}
\vspace{6mm}
\label{tab:supp_sens_routing}
\end{table*}

\begin{itemize}
    \item Mutation rate: on routing, the highest rate (0.5) gives the highest HV of every MOEA on all four test sets. On knapsack and scheduling, where the main rate (1.0) is already the highest possible one, every lower rate lowers the mean HV.
    \item Crossover rate: a rate below 1.0 often raises the HV on routing and sometimes on scheduling, but barely changes the HV on knapsack.
    \item Population size: there is no consistent effect.
    \item Number of threads of PPLS/D-C: more threads generally help on knapsack and scheduling but tend to lower the HV on routing.
\end{itemize}

\begin{table*}[!t]
\centering
\scriptsize
\setlength{\tabcolsep}{4.5pt}
\renewcommand{\arraystretch}{1.15}
\begin{tabular}{ll|c|ccc|cc|cc}
\toprule
 & & & \multicolumn{3}{c|}{\textbf{Mutation rate $p_m$}} & \multicolumn{2}{c|}{\textbf{Crossover rate $p_c$}} & \multicolumn{2}{c}{\textbf{Population size $N$}} \\
\textbf{Test set} & \textbf{Method} & \textbf{Main} & 0.01 & 0.1 & 0.5 & 0.8 & 0.9 & 50 & 200 \\
\midrule
MOKP-100 & NSGA-II & 7.76e+1 & 7.65e+1$\downarrow$ & 7.75e+1$\downarrow$ & 7.76e+1$\downarrow$ & 7.76e+1 & 7.76e+1 & 7.76e+1 & 7.76e+1$\downarrow$ \\
 & MOEA/D & 7.76e+1 & 7.63e+1$\downarrow$ & 7.74e+1$\downarrow$ & 7.76e+1$\downarrow$ & 7.76e+1 & 7.76e+1 & 7.76e+1 & 7.76e+1 \\
 & SMS-EMOA & 7.76e+1 & 7.53e+1$\downarrow$ & 7.73e+1$\downarrow$ & 7.75e+1$\downarrow$ & 7.76e+1 & 7.76e+1 & 7.76e+1 & 7.74e+1$\downarrow$ \\
\midrule
MOKP-200 & NSGA-II & 2.13e+2 & 2.05e+2$\downarrow$ & 2.12e+2$\downarrow$ & 2.13e+2$\downarrow$ & 2.13e+2$\downarrow$ & 2.13e+2 & 2.13e+2$\downarrow$ & 2.13e+2 \\
 & MOEA/D & 2.13e+2 & 2.05e+2$\downarrow$ & 2.11e+2$\downarrow$ & 2.13e+2$\downarrow$ & 2.13e+2 & 2.13e+2 & 2.13e+2$\downarrow$ & 2.13e+2 \\
 & SMS-EMOA & 2.13e+2 & 2.00e+2$\downarrow$ & 2.10e+2$\downarrow$ & 2.12e+2$\downarrow$ & 2.13e+2$\uparrow$ & 2.13e+2$\uparrow$ & 2.13e+2$\uparrow$ & 2.12e+2$\downarrow$ \\
\midrule
SD1-10$\times$5 & NSGA-II & 1.26e+3 & 1.13e+3$\downarrow$ & 1.20e+3$\downarrow$ & 1.23e+3 & 1.35e+3$\uparrow$ & 1.34e+3$\uparrow$ & 1.27e+3 & 1.22e+3 \\
 & MOEA/D & 1.31e+3 & 1.20e+3$\downarrow$ & 1.24e+3$\downarrow$ & 1.28e+3 & 1.31e+3 & 1.30e+3 & 1.34e+3$\uparrow$ & 1.29e+3 \\
 & SMS-EMOA & 1.10e+3 & 1.00e+3$\downarrow$ & 1.03e+3$\downarrow$ & 1.07e+3 & 1.31e+3$\uparrow$ & 1.24e+3$\uparrow$ & 1.13e+3$\uparrow$ & 1.08e+3 \\
\midrule
SD1-20$\times$10 & NSGA-II & 4.43e+2 & 7.05e+1 & 1.51e+2 & 2.22e+2 & 7.16e+2$\uparrow$ & 6.71e+2 & 3.19e+2 & 7.40e+2$\uparrow$ \\
 & MOEA/D & 1.60e+3 & 1.04e+2$\downarrow$ & 3.14e+2$\downarrow$ & 1.21e+3$\downarrow$ & 1.67e+3 & 1.65e+3 & 1.59e+3 & 1.52e+3 \\
 & SMS-EMOA & 1.58e+2 & 6.64e+1 & 1.10e+2 & 1.41e+2 & 5.64e+2 & 4.17e+2 & 1.66e+2 & 1.83e+2 \\
\bottomrule
\end{tabular}
\caption{Sensitivity of the three MOEAs on the knapsack and scheduling test sets. Main: the main setting used in the main paper ($p_c=1$, $N=100$ and $p_m=1$).}
\label{tab:supp_sens_kp_fjsp}
\end{table*}

Table~\ref{tab:supp_tuned} lists, for each test set, the tuned setting of each heuristic, i.e., the value (main or tested) with the highest mean HV, and the gain over the main setting. Table~\ref{tab:supp_tuned_outcome} compares the main and the tuned settings with the NCO methods. On all eight test sets, the NCO methods that outperform all traditional heuristics are the same with both settings. With the tuned settings, one additional heuristic outperforms every NCO method without augmentation on three test sets (NSGA-II on MOTSP-50, and PPLS/D-C on MOKP-100 and SD1-10$\times$5).

\begin{table}[!t]
\centering
\footnotesize
\setlength{\tabcolsep}{4pt}
\begin{tabular}{l|c|cc}
\toprule
 & \multicolumn{3}{c}{\textbf{Number of threads $L$}} \\
\textbf{Test set} & 20 (main) & 10 & 40 \\
\midrule
MOTSP-50 & 4.17e+2 & 4.16e+2 & 4.16e+2 \\
MOTSP-100 & 1.95e+3 & 1.94e+3$\downarrow$ & 1.95e+3$\downarrow$ \\
MOCVRP-50 & 1.02e+0 & 1.02e+0 & 9.91e-1$\downarrow$ \\
MOCVRP-100 & 1.22e-1 & 2.19e-1$\uparrow$ & 0.00e+0$\downarrow$ \\
\midrule
MOKP-100 & 7.75e+1 & 7.75e+1$\downarrow$ & 7.75e+1 \\
MOKP-200 & 2.11e+2 & 2.11e+2$\downarrow$ & 2.12e+2$\uparrow$ \\
\midrule
SD1-10$\times$5 & 1.43e+3 & 1.33e+3$\downarrow$ & 1.50e+3$\uparrow$ \\
SD1-20$\times$10 & 5.12e+3 & 4.43e+3$\downarrow$ & 5.23e+3$\uparrow$ \\
\bottomrule
\end{tabular}
\caption{Sensitivity of PPLS/D-C to the number of threads $L$. }
\label{tab:supp_sens_ls}
\end{table}

\begin{table}[!t]
\centering
\footnotesize
\setlength{\tabcolsep}{3pt}
\begin{tabular}{l|cccc}
\toprule
\textbf{Test set} & \textbf{NSGA-II} & \textbf{MOEA/D} & \textbf{SMS-EMOA} & \textbf{PPLS/D-C} \\
\midrule
MOTSP-50 & $p_m$ = 0.5 (+0.77\%) & $p_m$ = 0.5 (+1.21\%) & $p_m$ = 0.5 (+0.95\%) & unchanged \\
MOTSP-100 & $p_m$ = 0.5 (+2.90\%) & $p_m$ = 0.5 (+4.69\%) & $p_m$ = 0.5 (+4.92\%) & unchanged \\
\midrule
MOCVRP-50 & $p_m$ = 0.5 (+4.75\%) & $p_m$ = 0.5 (+4.89\%) & $p_m$ = 0.5 (+6.89\%) & $L$ = 10 (+0.25\%) \\
MOCVRP-100 & $p_m$ = 0.5 (+28.42\%) & $p_m$ = 0.5 (+17.05\%) & $p_m$ = 0.5 (+23.15\%) & $L$ = 10 (+79.28\%) \\
\midrule
MOKP-100 & $N$ = 50 (+0.003\%) & $p_c$ = 0.8 (+0.003\%) & $N$ = 50 (+0.021\%) & $L$ = 40 (+0.031\%) \\
MOKP-200 & unchanged & $p_c$ = 0.9 (+0.0009\%) & $p_c$ = 0.8 (+0.067\%) & $L$ = 40 (+0.071\%) \\
\midrule
SD1-10$\times$5 & $p_c$ = 0.8 (+7.45\%) & $N$ = 50 (+2.49\%) & $p_c$ = 0.8 (+19.36\%) & $L$ = 40 (+4.99\%) \\
SD1-20$\times$10 & $N$ = 200 (+67.03\%) & $p_c$ = 0.8 (+4.83\%) & $p_c$ = 0.8 (+256.37\%) & $L$ = 40 (+2.11\%) \\
\bottomrule
\end{tabular}
\caption{Tuned setting of each traditional heuristic on each test set, i.e., the value (main or tested) with the highest mean HV, and in parentheses the gain over the main setting in percent. ``unchanged'' means that no tested value has a higher mean HV than the main setting. }
\label{tab:supp_tuned}
\end{table}

\begin{table}[!t]
\centering
\scriptsize
\setlength{\tabcolsep}{3pt}
\begin{tabular}{l|cc|cc}
\toprule
 & \multicolumn{2}{c|}{\textbf{NCO methods that outperform all heuristics}} & \multicolumn{2}{c}{\textbf{Heuristics that outperform every NCO method}} \\
\textbf{Test set} & Without augmentation & With augmentation & Main & Added when tuned \\
\midrule
MOTSP-50 & none & all four & PPLS/D-C, SEMO & NSGA-II \\
MOTSP-100 & WE-CA & CNH, PMOCO, WE-CA & none & none \\
\midrule
MOCVRP-50 & none & none & none & none \\
MOCVRP-100 & EMNH, WE-CA & CNH, EMNH, WE-CA & none & none \\
\midrule
MOKP-100 & none & -- & MOEA/D, NSGA-II, SMS-EMOA & PPLS/D-C \\
MOKP-200 & none & -- & NSGA-II & none \\
\midrule
SD1-10$\times$5 & none & -- & none & PPLS/D-C \\
SD1-20$\times$10 & all six & -- & none & none \\
\bottomrule
\end{tabular}
\caption{NCO methods that outperform all traditional heuristics, and traditional heuristics that outperform every NCO method without augmentation, with the main and the tuned settings of the traditional heuristics. ``outperform'' means a significantly higher HV (Wilcoxon signed-rank test over the 20 instances, with Holm's correction, at the 0.05 level). A dash means that augmentation is not applicable there.}
\label{tab:supp_tuned_outcome}
\end{table}

\clearpage

\section{Constraint Handling on MOCVRP}
\label{sec:supp_constraint}

In the main paper, the three MOEAs (NSGA-II, MOEA/D and SMS-EMOA) always generate feasible solutions on MOCVRP, since the split procedure~\cite{prins2004simple} never lets a route exceed the capacity. SEMO and PPLS/D-C, in contrast, accept infeasible solutions and penalise them, with the adaptive penalty of hybrid genetic search (HGS)~\cite{vidal2022hybrid}. 

This section reports two experiments on MOCVRP-50 and MOCVRP-100. In the first, the three MOEAs use the same penalty as SEMO and PPLS/D-C (Section~\ref{sec:supp_same_penalty}). In the second, we analyse the sensitivity to the penalty coefficient by fixing it at four different values for all five search heuristics (Section~\ref{sec:supp_pen_coef}).

\subsection{Same Penalty for All Search Heuristics}
\label{sec:supp_same_penalty}

Here, we examine whether the difference between the two strategies affects the comparison. To this end, we run the three MOEAs with the split of HGS~\cite{vidal2022hybrid}, which allows a route to exceed the capacity, and penalise the excess load in the same way as SEMO and PPLS/D-C. SEMO and PPLS/D-C stay unchanged, and so do all other settings of the main paper.
Table~\ref{tab:supp_constraint} reports the results on MOCVRP-50 and MOCVRP-100.

\begin{itemize}
    \item With the same penalty, the HV of NSGA-II does not change significantly, while the HV of MOEA/D and SMS-EMOA becomes significantly lower on both test sets.
    \item SEMO still leads among the five search heuristics on both test sets.
    \item The NCO methods that outperform all five search heuristics are the same in both settings: none on MOCVRP-50, and EMNH and WE-CA (EMNH, CNH and WE-CA with augmentation) on MOCVRP-100.
\end{itemize}

\begin{table*}[htbp]
\centering
\scriptsize
\setlength{\tabcolsep}{4pt}
\begin{tabular}{l|cc|cc}
\toprule
 & \multicolumn{2}{c|}{\textbf{MOCVRP-50}} & \multicolumn{2}{c}{\textbf{MOCVRP-100}} \\
\textbf{Method} & Main & Same penalty & Main & Same penalty \\
\midrule
Random & \makecell{0.00e+0 (0.00e+0)\\\textbf{0/0/13}} & \makecell{0.00e+0 (0.00e+0)\\\textbf{0/0/13}} & \makecell{0.00e+0 (0.00e+0)\\\textbf{0/0/13}} & \makecell{0.00e+0 (0.00e+0)\\\textbf{0/0/13}} \\
\midrule
NSGA-II & \makecell{1.02e+0 (4.14e-2)\\\textbf{5/6/2}} & \makecell{1.02e+0 (5.23e-2)\\\textbf{6/5/2}} & \makecell{3.96e-1 (6.82e-2)\\\textbf{3/2/8}} & \makecell{4.07e-1 (7.98e-2)\\\textbf{4/2/7}} \\
MOEA/D & \makecell{1.00e+0 (5.90e-2)\\\textbf{3/7/3}} & \makecell{9.48e-1 (8.03e-2)$\downarrow$\\\textbf{2/5/6}} & \makecell{4.33e-1 (5.80e-2)\\\textbf{6/0/7}} & \makecell{3.88e-1 (7.75e-2)$\downarrow$\\\textbf{4/2/7}} \\
SMS-EMOA & \makecell{1.00e+0 (5.24e-2)\\\textbf{3/5/5}} & \makecell{9.39e-1 (8.85e-2)$\downarrow$\\\textbf{2/4/7}} & \makecell{3.98e-1 (6.87e-2)\\\textbf{3/2/8}} & \makecell{3.47e-1 (8.65e-2)$\downarrow$\\\textbf{3/1/9}} \\
SEMO & \makecell{1.06e+0 (2.86e-2)\\\textbf{8/5/0}} & \makecell{1.06e+0 (2.86e-2)\\\textbf{8/5/0}} & \makecell{5.38e-1 (4.44e-2)\\\textbf{7/1/5}} & \makecell{5.38e-1 (4.44e-2)\\\textbf{7/1/5}} \\
PPLS/D-C & \makecell{1.02e+0 (3.36e-2)\\\textbf{4/6/3}} & \makecell{1.02e+0 (3.36e-2)\\\textbf{4/6/3}} & \makecell{1.32e-1 (5.10e-2)\\\textbf{1/1/11}} & \makecell{1.32e-1 (5.10e-2)\\\textbf{1/1/11}} \\
\midrule
PMOCO & \makecell{6.55e-1 (N/A)\\\textbf{1/0/12}} & \makecell{6.55e-1 (N/A)\\\textbf{1/0/12}} & \makecell{2.27e-1 (N/A)\\\textbf{1/1/11}} & \makecell{2.27e-1 (N/A)\\\textbf{1/1/11}} \\
EMNH & \makecell{1.02e+0 (N/A)\\\textbf{4/7/2}} & \makecell{1.02e+0 (N/A)\\\textbf{6/5/2}} & \makecell{6.01e-1 (N/A)\\\textbf{9/2/2}} & \makecell{6.01e-1 (N/A)\\\textbf{9/2/2}} \\
CNH & \makecell{9.53e-1 (N/A)\\\textbf{3/2/8}} & \makecell{9.53e-1 (N/A)\\\textbf{3/2/8}} & \makecell{5.34e-1 (N/A)\\\textbf{7/1/5}} & \makecell{5.34e-1 (N/A)\\\textbf{7/1/5}} \\
WE-CA & \makecell{1.01e+0 (N/A)\\\textbf{4/5/4}} & \makecell{1.01e+0 (N/A)\\\textbf{5/4/4}} & \makecell{5.89e-1 (N/A)\\\textbf{9/2/2}} & \makecell{5.89e-1 (N/A)\\\textbf{9/2/2}} \\
\midrule
PMOCO-Aug & \makecell{8.82e-1 (N/A)\\\textbf{2/0/11}} & \makecell{8.82e-1 (N/A)\\\textbf{2/2/9}} & \makecell{3.39e-1 (N/A)\\\textbf{3/2/8}} & \makecell{3.39e-1 (N/A)\\\textbf{3/3/7}} \\
EMNH-Aug & \makecell{1.08e+0 (N/A)\\\textbf{11/2/0}} & \makecell{1.08e+0 (N/A)\\\textbf{11/2/0}} & \makecell{6.51e-1 (N/A)\\\textbf{13/0/0}} & \makecell{6.51e-1 (N/A)\\\textbf{13/0/0}} \\
CNH-Aug & \makecell{1.05e+0 (N/A)\\\textbf{6/5/2}} & \makecell{1.05e+0 (N/A)\\\textbf{7/4/2}} & \makecell{5.99e-1 (N/A)\\\textbf{9/2/2}} & \makecell{5.99e-1 (N/A)\\\textbf{9/2/2}} \\
WE-CA-Aug & \makecell{1.07e+0 (N/A)\\\textbf{11/2/0}} & \makecell{1.07e+0 (N/A)\\\textbf{11/2/0}} & \makecell{6.42e-1 (N/A)\\\textbf{12/0/1}} & \makecell{6.42e-1 (N/A)\\\textbf{12/0/1}} \\
\bottomrule
\end{tabular}
\caption{Results on MOCVRP with the main setting and with the same penalty for all five search heuristics. Main is the setting of the main paper. HV (mean and SD) over 20 instances, where the search heuristics use 20 independent runs per instance; SD is not applicable (N/A) to the NCO methods, which do not depend on the setting. $\downarrow$ marks a significantly lower HV than with the main setting (Wilcoxon signed-rank test on the median runs of the 20 instances, with Holm's correction, at the 0.05 level). Bold numbers count the comparisons in which the algorithm is statistically better/equal/worse (b/e/w), by the Wilcoxon signed-rank test with Holm correction over the 91 pairs of the 14 methods in each column.}
\label{tab:supp_constraint}
\end{table*}

\subsection{Sensitivity to the Penalty Coefficient}
\label{sec:supp_pen_coef}

The adaptive penalty changes its coefficient $\omega$ during the search, starting from $\omega_0$, the largest distance between two nodes divided by the largest demand~\cite{vidal2022hybrid}. Here, all five search heuristics use the penalty with $\omega$ fixed at $0.01$, $0.1$, $1$ and $10$ times $\omega_0$, and the three MOEAs use the split of HGS, as in Section~\ref{sec:supp_same_penalty}. All other settings of the main paper stay unchanged. Tables~\ref{tab:supp_pen50} and~\ref{tab:supp_pen100} report the results on MOCVRP-50 and MOCVRP-100, respectively.

\begin{table*}[!t]
\centering
\scriptsize
\setlength{\tabcolsep}{3pt}
\begin{tabular}{l|ccccc}
\toprule
\textbf{Method} & Main & $0.01\,\omega_0$ & $0.1\,\omega_0$ & $\omega_0$ & $10\,\omega_0$ \\
\midrule
Random & \makecell{0.00e+0 (0.00e+0)\\\textbf{0/0/13}} & \makecell{0.00e+0 (0.00e+0)\\\textbf{0/3/10}} & \makecell{0.00e+0 (0.00e+0)\\\textbf{0/0/13}} & \makecell{0.00e+0 (0.00e+0)\\\textbf{0/0/13}} & \makecell{0.00e+0 (0.00e+0)\\\textbf{0/0/13}} \\
\midrule
NSGA-II & \makecell{1.02e+0 (4.14e-2)\\\textbf{5/6/2}} & \makecell{2.44e-1 (6.73e-2)$\downarrow$\\\textbf{0/3/10}} & \makecell{9.25e-1 (7.84e-2)$\downarrow$\\\textbf{3/3/7}} & \makecell{1.03e+0 (4.65e-2)\\\textbf{5/5/3}} & \makecell{1.02e+0 (4.29e-2)\\\textbf{5/6/2}} \\
MOEA/D & \makecell{1.00e+0 (5.90e-2)\\\textbf{3/7/3}} & \makecell{8.42e-2 (4.38e-2)$\downarrow$\\\textbf{0/3/10}} & \makecell{7.70e-1 (1.12e-1)$\downarrow$\\\textbf{1/2/10}} & \makecell{9.91e-1 (5.76e-2)\\\textbf{3/6/4}} & \makecell{9.99e-1 (5.87e-2)\\\textbf{3/7/3}} \\
SMS-EMOA & \makecell{1.00e+0 (5.24e-2)\\\textbf{3/5/5}} & \makecell{2.21e-1 (6.66e-2)$\downarrow$\\\textbf{0/3/10}} & \makecell{9.06e-1 (7.60e-2)\\\textbf{3/3/7}} & \makecell{9.90e-1 (5.98e-2)\\\textbf{3/5/5}} & \makecell{9.99e-1 (5.37e-2)\\\textbf{3/5/5}} \\
SEMO & \makecell{1.06e+0 (2.86e-2)\\\textbf{8/5/0}} & \makecell{9.70e-1 (4.55e-2)$\downarrow$\\\textbf{6/4/3}} & \makecell{1.07e+0 (3.14e-2)\\\textbf{9/4/0}} & \makecell{1.03e+0 (3.94e-2)$\downarrow$\\\textbf{4/6/3}} & \makecell{1.02e+0 (4.23e-2)$\downarrow$\\\textbf{4/7/2}} \\
PPLS/D-C & \makecell{1.02e+0 (3.36e-2)\\\textbf{4/6/3}} & \makecell{9.81e-1 (3.61e-2)$\downarrow$\\\textbf{6/5/2}} & \makecell{1.07e+0 (2.05e-2)$\uparrow$\\\textbf{9/4/0}} & \makecell{1.04e+0 (3.01e-2)\\\textbf{8/4/1}} & \makecell{1.04e+0 (3.00e-2)\\\textbf{6/5/2}} \\
\midrule
PMOCO & \makecell{6.55e-1 (N/A)\\\textbf{1/0/12}} & \makecell{6.55e-1 (N/A)\\\textbf{4/0/9}} & \makecell{6.55e-1 (N/A)\\\textbf{1/1/11}} & \makecell{6.55e-1 (N/A)\\\textbf{1/0/12}} & \makecell{6.55e-1 (N/A)\\\textbf{1/0/12}} \\
EMNH & \makecell{1.02e+0 (N/A)\\\textbf{4/7/2}} & \makecell{1.02e+0 (N/A)\\\textbf{7/4/2}} & \makecell{1.02e+0 (N/A)\\\textbf{7/2/4}} & \makecell{1.02e+0 (N/A)\\\textbf{4/7/2}} & \makecell{1.02e+0 (N/A)\\\textbf{4/7/2}} \\
CNH & \makecell{9.53e-1 (N/A)\\\textbf{3/2/8}} & \makecell{9.53e-1 (N/A)\\\textbf{6/2/5}} & \makecell{9.53e-1 (N/A)\\\textbf{4/2/7}} & \makecell{9.53e-1 (N/A)\\\textbf{3/2/8}} & \makecell{9.53e-1 (N/A)\\\textbf{3/2/8}} \\
WE-CA & \makecell{1.01e+0 (N/A)\\\textbf{4/5/4}} & \makecell{1.01e+0 (N/A)\\\textbf{7/3/3}} & \makecell{1.01e+0 (N/A)\\\textbf{7/1/5}} & \makecell{1.01e+0 (N/A)\\\textbf{4/6/3}} & \makecell{1.01e+0 (N/A)\\\textbf{4/6/3}} \\
\midrule
PMOCO-Aug & \makecell{8.82e-1 (N/A)\\\textbf{2/0/11}} & \makecell{8.82e-1 (N/A)\\\textbf{5/0/8}} & \makecell{8.82e-1 (N/A)\\\textbf{2/3/8}} & \makecell{8.82e-1 (N/A)\\\textbf{2/0/11}} & \makecell{8.82e-1 (N/A)\\\textbf{2/0/11}} \\
EMNH-Aug & \makecell{1.08e+0 (N/A)\\\textbf{11/2/0}} & \makecell{1.08e+0 (N/A)\\\textbf{12/1/0}} & \makecell{1.08e+0 (N/A)\\\textbf{10/3/0}} & \makecell{1.08e+0 (N/A)\\\textbf{12/1/0}} & \makecell{1.08e+0 (N/A)\\\textbf{12/1/0}} \\
CNH-Aug & \makecell{1.05e+0 (N/A)\\\textbf{6/5/2}} & \makecell{1.05e+0 (N/A)\\\textbf{9/2/2}} & \makecell{1.05e+0 (N/A)\\\textbf{8/3/2}} & \makecell{1.05e+0 (N/A)\\\textbf{7/4/2}} & \makecell{1.05e+0 (N/A)\\\textbf{6/5/2}} \\
WE-CA-Aug & \makecell{1.07e+0 (N/A)\\\textbf{11/2/0}} & \makecell{1.07e+0 (N/A)\\\textbf{12/1/0}} & \makecell{1.07e+0 (N/A)\\\textbf{10/3/0}} & \makecell{1.07e+0 (N/A)\\\textbf{11/2/0}} & \makecell{1.07e+0 (N/A)\\\textbf{12/1/0}} \\
\bottomrule
\end{tabular}
\caption{Results on MOCVRP-50 with the penalty coefficient fixed for all five search heuristics. Main is the setting of the main paper; in the other columns, $\omega$ is fixed at the given multiple of $\omega_0$. HV (mean and SD) over 20 instances, where the search heuristics use 20 independent runs per instance; SD is not applicable (N/A) to the NCO methods, which do not depend on the setting. $\uparrow$ and $\downarrow$ mark a significantly higher and lower HV than with the main setting (Wilcoxon signed-rank test on the median runs of the 20 instances, with Holm's correction, at the 0.05 level). Bold numbers count the comparisons in which the algorithm is statistically better/equal/worse (b/e/w), by the Wilcoxon signed-rank test with Holm correction over the 91 pairs of the 14 methods in each column.}
\label{tab:supp_pen50}
\end{table*}

\begin{table*}[!t]
\centering
\scriptsize
\setlength{\tabcolsep}{3pt}
\begin{tabular}{l|ccccc}
\toprule
\textbf{Method} & Main & $0.01\,\omega_0$ & $0.1\,\omega_0$ & $\omega_0$ & $10\,\omega_0$ \\
\midrule
Random & \makecell{0.00e+0 (0.00e+0)\\\textbf{0/0/13}} & \makecell{0.00e+0 (0.00e+0)\\\textbf{0/3/10}} & \makecell{0.00e+0 (0.00e+0)\\\textbf{0/0/13}} & \makecell{0.00e+0 (0.00e+0)\\\textbf{0/0/13}} & \makecell{0.00e+0 (0.00e+0)\\\textbf{0/0/13}} \\
\midrule
NSGA-II & \makecell{3.96e-1 (6.82e-2)\\\textbf{3/2/8}} & \makecell{5.08e-2 (3.24e-2)$\downarrow$\\\textbf{0/4/9}} & \makecell{3.89e-1 (7.51e-2)\\\textbf{4/2/7}} & \makecell{4.07e-1 (6.66e-2)\\\textbf{3/3/7}} & \makecell{3.95e-1 (6.74e-2)\\\textbf{3/2/8}} \\
MOEA/D & \makecell{4.33e-1 (5.80e-2)\\\textbf{6/0/7}} & \makecell{1.01e-3 (3.84e-3)$\downarrow$\\\textbf{0/3/10}} & \makecell{2.78e-1 (8.91e-2)$\downarrow$\\\textbf{2/2/9}} & \makecell{4.33e-1 (6.69e-2)\\\textbf{5/1/7}} & \makecell{4.34e-1 (5.84e-2)\\\textbf{6/0/7}} \\
SMS-EMOA & \makecell{3.98e-1 (6.87e-2)\\\textbf{3/2/8}} & \makecell{5.55e-2 (3.94e-2)$\downarrow$\\\textbf{0/3/10}} & \makecell{3.77e-1 (7.98e-2)\\\textbf{4/2/7}} & \makecell{3.90e-1 (7.15e-2)\\\textbf{3/2/8}} & \makecell{3.97e-1 (6.78e-2)\\\textbf{3/2/8}} \\
SEMO & \makecell{5.38e-1 (4.44e-2)\\\textbf{7/1/5}} & \makecell{4.18e-1 (6.41e-2)$\downarrow$\\\textbf{6/1/6}} & \makecell{5.09e-1 (4.44e-2)$\downarrow$\\\textbf{7/1/5}} & \makecell{4.74e-1 (4.38e-2)$\downarrow$\\\textbf{7/1/5}} & \makecell{4.75e-1 (4.40e-2)$\downarrow$\\\textbf{7/0/6}} \\
PPLS/D-C & \makecell{1.32e-1 (5.10e-2)\\\textbf{1/1/11}} & \makecell{1.20e-1 (4.78e-2)\\\textbf{3/1/9}} & \makecell{1.16e-1 (4.33e-2)$\downarrow$\\\textbf{1/0/12}} & \makecell{1.22e-1 (4.78e-2)\\\textbf{1/0/12}} & \makecell{1.23e-1 (4.98e-2)\\\textbf{1/0/12}} \\
\midrule
PMOCO & \makecell{2.27e-1 (N/A)\\\textbf{1/1/11}} & \makecell{2.27e-1 (N/A)\\\textbf{5/0/8}} & \makecell{2.27e-1 (N/A)\\\textbf{2/1/10}} & \makecell{2.27e-1 (N/A)\\\textbf{2/0/11}} & \makecell{2.27e-1 (N/A)\\\textbf{2/0/11}} \\
EMNH & \makecell{6.01e-1 (N/A)\\\textbf{9/2/2}} & \makecell{6.01e-1 (N/A)\\\textbf{9/2/2}} & \makecell{6.01e-1 (N/A)\\\textbf{9/2/2}} & \makecell{6.01e-1 (N/A)\\\textbf{9/2/2}} & \makecell{6.01e-1 (N/A)\\\textbf{9/2/2}} \\
CNH & \makecell{5.34e-1 (N/A)\\\textbf{7/1/5}} & \makecell{5.34e-1 (N/A)\\\textbf{8/0/5}} & \makecell{5.34e-1 (N/A)\\\textbf{7/1/5}} & \makecell{5.34e-1 (N/A)\\\textbf{7/1/5}} & \makecell{5.34e-1 (N/A)\\\textbf{8/0/5}} \\
WE-CA & \makecell{5.89e-1 (N/A)\\\textbf{9/2/2}} & \makecell{5.89e-1 (N/A)\\\textbf{9/2/2}} & \makecell{5.89e-1 (N/A)\\\textbf{9/2/2}} & \makecell{5.89e-1 (N/A)\\\textbf{9/2/2}} & \makecell{5.89e-1 (N/A)\\\textbf{9/2/2}} \\
\midrule
PMOCO-Aug & \makecell{3.39e-1 (N/A)\\\textbf{3/2/8}} & \makecell{3.39e-1 (N/A)\\\textbf{6/1/6}} & \makecell{3.39e-1 (N/A)\\\textbf{3/3/7}} & \makecell{3.39e-1 (N/A)\\\textbf{3/2/8}} & \makecell{3.39e-1 (N/A)\\\textbf{3/2/8}} \\
EMNH-Aug & \makecell{6.51e-1 (N/A)\\\textbf{13/0/0}} & \makecell{6.51e-1 (N/A)\\\textbf{13/0/0}} & \makecell{6.51e-1 (N/A)\\\textbf{13/0/0}} & \makecell{6.51e-1 (N/A)\\\textbf{13/0/0}} & \makecell{6.51e-1 (N/A)\\\textbf{13/0/0}} \\
CNH-Aug & \makecell{5.99e-1 (N/A)\\\textbf{9/2/2}} & \makecell{5.99e-1 (N/A)\\\textbf{9/2/2}} & \makecell{5.99e-1 (N/A)\\\textbf{9/2/2}} & \makecell{5.99e-1 (N/A)\\\textbf{9/2/2}} & \makecell{5.99e-1 (N/A)\\\textbf{9/2/2}} \\
WE-CA-Aug & \makecell{6.42e-1 (N/A)\\\textbf{12/0/1}} & \makecell{6.42e-1 (N/A)\\\textbf{12/0/1}} & \makecell{6.42e-1 (N/A)\\\textbf{12/0/1}} & \makecell{6.42e-1 (N/A)\\\textbf{12/0/1}} & \makecell{6.42e-1 (N/A)\\\textbf{12/0/1}} \\
\bottomrule
\end{tabular}
\caption{Results on MOCVRP-100 with the penalty coefficient fixed for all five search heuristics.}
\label{tab:supp_pen100}
\end{table*}

\begin{itemize}
    \item Only one search heuristic becomes significantly better with a fixed coefficient: PPLS/D-C with $0.1\,\omega_0$ on MOCVRP-50.
    \item With $0.01\,\omega_0$, the penalty is too weak: over 99\% of the solutions evaluated by the three MOEAs are infeasible, and their HV drops sharply on both test sets.
    \item With $\omega_0$ and $10\,\omega_0$, the HV of the three MOEAs does not change significantly, whereas SEMO becomes significantly worse on both test sets.
    \item The NCO methods that outperform all five search heuristics with the main setting still outperform them with every fixed coefficient. The one case less favourable to NCO is MOCVRP-50 with $0.1\,\omega_0$, where SEMO and PPLS/D-C outperform every NCO method without augmentation.
\end{itemize}

\clearpage

\section{Anytime Performance}
\label{sec:supp_anytime}

This section shows how the HV of the search heuristics changes with the number of function evaluations (FEs). The constructive NCO methods produce solutions directly, without an explicit search, so their HV is fixed (the dashed lines in the figures). In all figures, the search heuristics start below the best NCO method on every test set.

\subsection{In-distribution Test Sets}
\begin{figure}[!htbp]
  \centering
  \includegraphics[width=\linewidth]{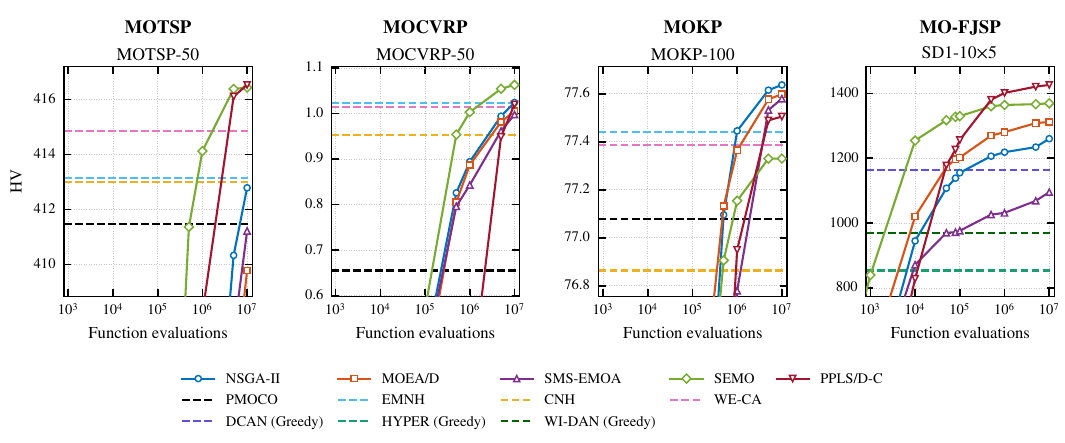}
  \caption{HV of the search heuristics over the number of function evaluations (FEs) on the in-distribution test set of the smaller training size of each problem. For each search heuristic and instance, we take the run with the median final HV of 20 runs and average over the instances. The dashed lines are the HV of the NCO methods, averaged over the instances, without augmentation on routing and with greedy construction on MO-FJSP.}
  \label{fig:supp_traj_small}
\end{figure}

\begin{figure}[!t]
  \centering
  \includegraphics[width=\linewidth]{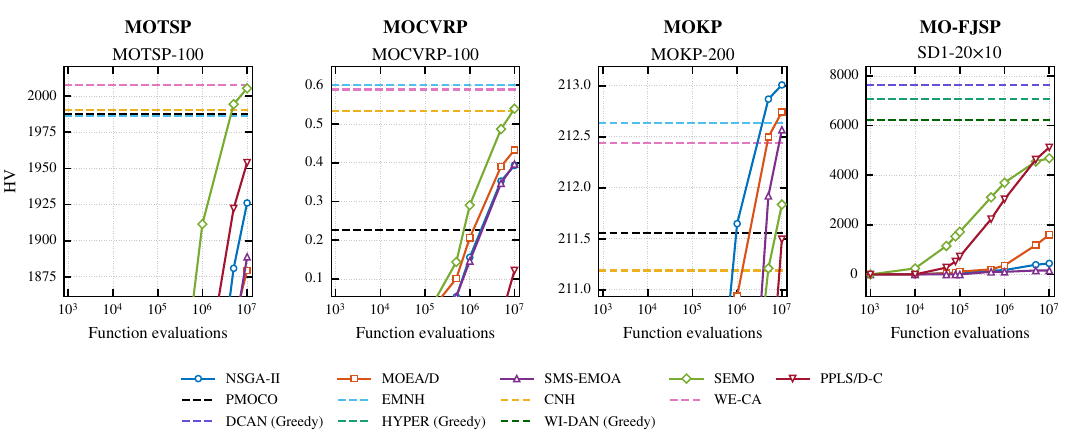}
  \caption{HV of the search heuristics over the number of FEs on the in-distribution test set of the larger training size of each problem. }
  \label{fig:supp_traj_large}
\end{figure}
Figures~\ref{fig:supp_traj_small} and~\ref{fig:supp_traj_large} show the results on the in-distribution test sets of the smaller and the larger training size of each problem, respectively. Figure~1 of the main paper shows four of these eight test sets.
    
\begin{itemize}
    \item On the smaller training size, the best search heuristics catch up with NCO without augmentation on all four problems within $10^7$ FEs.
    \item On the larger training size, the best NCO method stays ahead up to $10^7$ FEs on routing and scheduling. On MOTSP-100, however, its lead is small, and SEMO is still improving at $10^7$ FEs. On knapsack, NSGA-II and MOEA/D surpass the best NCO method.

    \item The ranking of the search heuristics also changes during the search. For example, PPLS/D-C starts slowly but has a higher HV than SEMO at the end of the budget on both scheduling test sets.
\end{itemize}

\subsection{Cross-size Test Sets}

\begin{figure}[!t]
  \centering
  \includegraphics[width=\linewidth]{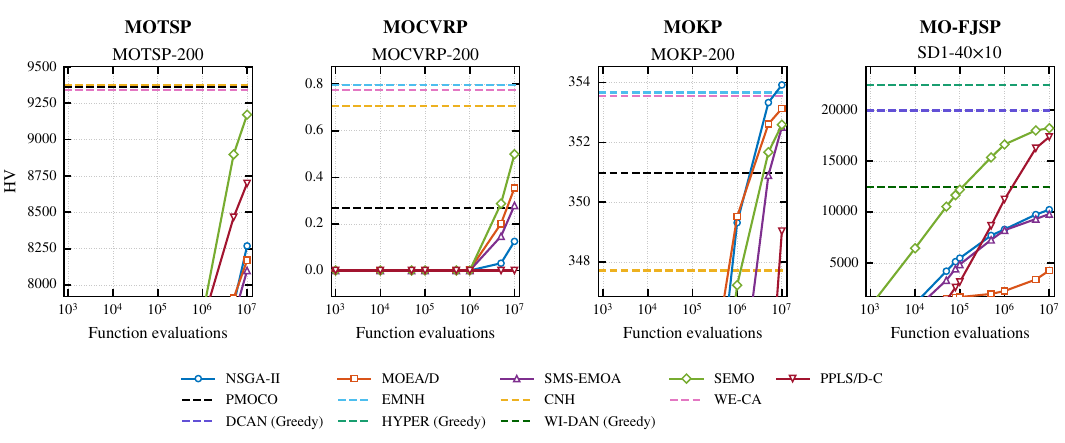}
  \caption{HV of the search heuristics over the number of FEs on the cross-size test set of twice the training size of each problem. MOKP-200 uses the capacity $c = n/4$. }
  \label{fig:supp_traj_cs}
\end{figure}

Figure~\ref{fig:supp_traj_cs} shows the results on the cross-size test sets of twice the training size, i.e., MOTSP-200, MOCVRP-200, MOKP-200 and SD1-40$\times$10. On routing and scheduling, the best NCO method stays ahead up to $10^7$ FEs. On knapsack, NSGA-II is the only search heuristic that ends above the best NCO method.

\begin{figure}[!t]
  \centering
  \includegraphics[width=\linewidth]{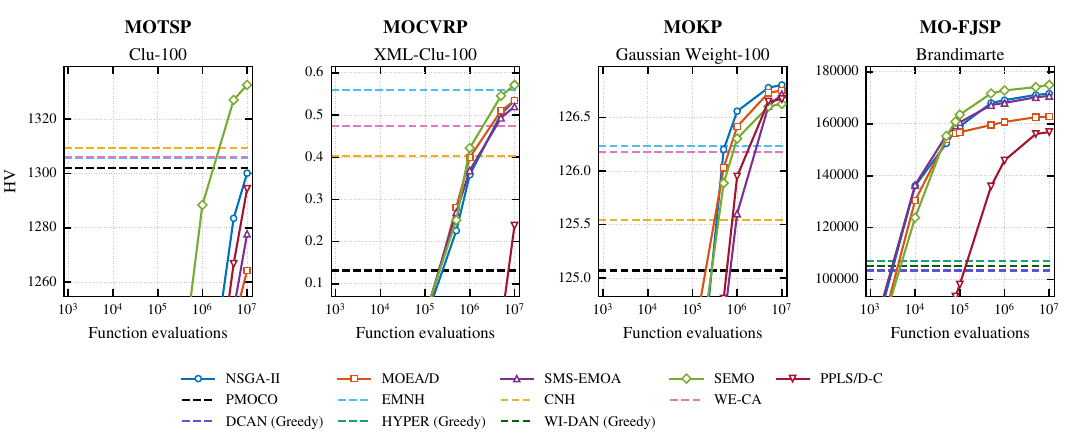}
  \caption{HV of the search heuristics over the number of FEs on one cross-distribution test set of each problem. }
  \label{fig:supp_traj_cd}
\end{figure}
\subsection{Cross-distribution Test Sets}

Figure~\ref{fig:supp_traj_cd} shows the results on one cross-distribution test set of each problem, i.e., Clu-100, XML-Clu-100, Gaussian Weight-100 and the Brandimarte benchmark~\cite{brandimarte1993routing}. On Clu-100 and XML-Clu-100, SEMO ends above the best NCO method. On Gaussian Weight-100 and Brandimarte, all five search heuristics do so.

\section{Duplicate Solutions of the NCO Methods}
\label{sec:supp_dup}

The constructive NCO methods build all their solutions directly without an explicit search. The NCO methods can produce solutions that are the same in the objective space.
These solutions are not removed when calculating their HV, as in multi-objective NCO~\cite{lin2022pareto,chen2023efficient,chen2025rethinking,fan2024conditional,fan2025preference}, since they do not change the HV. Tables~\ref{tab:supp_dup} and~\ref{tab:supp_dup_fjsp} report how many solutions each NCO method constructs and how many of them are distinct (averaged over the instances), for routing and knapsack and for MO-FJSP, respectively.
\begin{itemize}
    \item On knapsack, at most a third of the solutions constructed by any NCO method are distinct on every test set, e.g., only 551 to 1,135 of the 10,100 solutions on MOKP-100.
    \item On routing, the number of distinct solutions differs widely between methods. For example, on MOCVRP-100 without augmentation, 9,827 of the 10,100 solutions of EMNH are distinct, but only 194 of those of PMOCO. These counts are over all 101 preferences: duplicates are rare among the rollouts of one preference on routing (Section VIII-C of the paper), so most of PMOCO's duplicates come from different preferences.
    \item On MO-FJSP, duplicates are most frequent on the smallest test set, SD1-10$\times$5, where, e.g., only 8 of the 101 solutions of WI-DAN-G have distinct objective vectors.
\end{itemize}

\begin{table}[!t]
\centering
\small
\setlength{\tabcolsep}{6pt}
\begin{tabular}{l|r|rrrr}
\toprule
\textbf{Test set} & \textbf{Total} & \textbf{PMOCO} & \textbf{EMNH} & \textbf{CNH} & \textbf{WE-CA} \\
\midrule
\multicolumn{6}{l}{\textit{MOTSP, without augmentation}} \\
MOTSP-50 & 5,050 & 2,688 & 4,782 & 2,436 & 2,385 \\
MOTSP-100 & 10,100 & 8,484 & 10,063 & 7,513 & 8,782 \\
MOTSP-150 & 15,150 & 14,541 & 15,140 & 12,321 & 14,685 \\
MOTSP-200 & 20,200 & 20,035 & 20,197 & 17,420 & 20,090 \\
MOTSP-500 & 50,500 & 50,500 & 50,500 & 50,457 & 50,500 \\
Kro-100 & 10,100 & 8,689 & 10,077 & 7,815 & 9,315 \\
Clu-100 & 10,100 & 9,133 & 10,088 & 8,322 & 9,477 \\
\midrule
\multicolumn{6}{l}{\textit{MOTSP, with augmentation}} \\
MOTSP-50 & 323,200 & 158,024 & 260,501 & 127,592 & 107,943 \\
MOTSP-100 & 646,400 & 538,214 & 643,863 & 506,603 & 541,888 \\
MOTSP-150 & 969,600 & 929,595 & 968,980 & 855,270 & 939,506 \\
MOTSP-200 & 1,292,800 & 1,282,112 & 1,292,622 & 1,217,968 & 1,285,610 \\
MOTSP-500 & 3,232,000 & 3,231,996 & 3,232,000 & 3,231,777 & 3,232,000 \\
Kro-100 & 646,400 & 559,877 & 644,737 & 550,058 & 598,774 \\
Clu-100 & 646,400 & 584,510 & 645,559 & 577,548 & 608,038 \\
\midrule
\multicolumn{6}{l}{\textit{MOCVRP, without augmentation}} \\
MOCVRP-50 & 5,050 & 859 & 4,248 & 890 & 922 \\
MOCVRP-100 & 10,100 & 194 & 9,827 & 1,558 & 2,485 \\
MOCVRP-150 & 15,150 & 348 & 14,889 & 2,659 & 5,285 \\
MOCVRP-200 & 20,200 & 644 & 19,994 & 4,018 & 9,659 \\
MOCVRP-500 & 50,500 & 6,128 & 50,327 & 22,127 & 49,576 \\
XML-Rand-100 & 10,100 & 164 & 9,757 & 1,519 & 2,312 \\
XML-Clu-100 & 10,100 & 213 & 9,863 & 1,921 & 3,905 \\
\midrule
\multicolumn{6}{l}{\textit{MOCVRP, with augmentation}} \\
MOCVRP-50 & 40,400 & 6,815 & 33,571 & 7,616 & 7,324 \\
MOCVRP-100 & 80,800 & 1,410 & 78,619 & 13,681 & 19,315 \\
MOCVRP-150 & 121,200 & 2,885 & 119,080 & 24,609 & 42,339 \\
MOCVRP-200 & 161,600 & 5,462 & 159,838 & 38,661 & 77,418 \\
MOCVRP-500 & 404,000 & 48,110 & 402,475 & 258,707 & 397,551 \\
XML-Rand-100 & 80,800 & 1,319 & 77,675 & 13,134 & 18,732 \\
XML-Clu-100 & 80,800 & 1,648 & 79,058 & 17,932 & 33,424 \\
\midrule
\multicolumn{6}{l}{\textit{MOKP}} \\
MOKP-100 & 10,100 & 687 & 1,135 & 551 & 803 \\
MOKP-200 & 20,200 & 2,455 & 6,109 & 2,013 & 4,651 \\
MOKP-150 ($c=n/4$) & 15,150 & 1,297 & 2,596 & 882 & 1,908 \\
MOKP-200 ($c=n/4$) & 20,200 & 1,901 & 4,426 & 1,278 & 3,265 \\
MOKP-500 ($c=n/4$) & 50,500 & 7,076 & 16,303 & 15,564 & 14,267 \\
Gaussian Value-100 & 10,100 & 513 & 580 & 404 & 409 \\
Gaussian Weight-100 & 10,100 & 1,077 & 1,858 & 1,052 & 1,443 \\
\bottomrule
\end{tabular}
\caption{Number of solutions that each NCO method constructs per instance and number of distinct ones among them on routing and knapsack, averaged over the 20 instances of each test set. With augmentation, each instance is solved 64 times on MOTSP and 8 times on MOCVRP~\cite{lin2022pareto,chen2025rethinking}.}
\label{tab:supp_dup}
\end{table}

\begin{table}[!t]
\centering
\small
\setlength{\tabcolsep}{6pt}
\begin{tabular}{l|r|rrr}
\toprule
\textbf{Test set} & \textbf{Total} & \textbf{DCAN} & \textbf{HYPER} & \textbf{WI-DAN} \\
\midrule
\multicolumn{5}{l}{\textit{Greedy (-G)}} \\
SD1-10$\times$5 & 101 & 19 & 67 & 8 \\
SD1-20$\times$10 & 101 & 76 & 96 & 77 \\
SD1-30$\times$10 & 101 & 91 & 99 & 88 \\
SD1-40$\times$10 & 101 & 94 & 99 & 92 \\
SD2-20$\times$10 & 101 & 64 & 91 & 56 \\
Brandimarte & 101 & 44 & 82 & 37 \\
\midrule
\multicolumn{5}{l}{\textit{Sampling (-S)}} \\
SD1-10$\times$5 & 1,010 & 321 & 593 & 335 \\
SD1-20$\times$10 & 1,010 & 726 & 871 & 746 \\
SD1-30$\times$10 & 1,010 & 658 & 861 & 618 \\
SD1-40$\times$10 & 1,010 & 679 & 857 & 599 \\
SD2-20$\times$10 & 1,010 & 1,006 & 1,008 & 1,007 \\
Brandimarte & 1,010 & 554 & 856 & 577 \\
\bottomrule
\end{tabular}
\caption{Number of solutions that each NCO method constructs per instance and number of distinct solutions in objective space among them on MO-FJSP, averaged over the instances of each test set (and over the 20 runs for Sampling).}
\label{tab:supp_dup_fjsp}
\end{table}

\clearpage
\section{$p$-Values of the Statistical Tests}
\label{sec:supp_pvalues}

This section reports the $p$-values of the statistical tests behind Tables~I--IX of the paper. On each instance, a stochastic method is represented by the HV of its median run (the 10th smallest HV of its 20 runs), and a deterministic NCO model by its single HV. On each test set, the Friedman test first checks whether the methods differ at all. Each pair of methods is then compared by the two-sided Wilcoxon signed-rank test, paired by instance, and the $p$-values of all pairs on the test set are adjusted by Holm's method. The signed-rank test leaves out the instances on which the two methods have the same HV, and its $p$-value is computed from the exact distribution of the test statistic. With 20 instances, the smallest possible $p$-value is thus $2/2^{20} \approx 1.9\times10^{-6}$ (with the 15 instances of Brandimarte, $2/2^{15} \approx 6.1\times10^{-5}$).

Table~\ref{tab:supp_friedman} reports the Friedman test on each test set: the methods differ significantly on all 27 test sets. Tables~\ref{tab:supp_p_1}--\ref{tab:supp_p_27} report the $p$-value of every pair of methods on each test set, before and after Holm's correction. A pair differs significantly if its corrected $p$-value is below 0.05; these significant differences give the b/e/w counts in Tables~I--IX of the paper.

\begin{table}[!t]
\centering
\small
\begin{tabular}{llrrrr}
\toprule
\textbf{Table} & \textbf{Test set} & \textbf{Methods} & \textbf{Instances} & \textbf{$\chi^2_F$} & \textbf{$p$} \\
\midrule
I & MOTSP-50 & 14 & 20 & 251.1 & $3.8\times10^{-46}$ \\
 & MOTSP-100 & 14 & 20 & 254.1 & $8.9\times10^{-47}$ \\
 & MOCVRP-50 & 14 & 20 & 207.7 & $3.5\times10^{-37}$ \\
 & MOCVRP-100 & 14 & 20 & 248.9 & $1.1\times10^{-45}$ \\
\midrule
II & MOKP-100 & 10 & 20 & 166.0 & $4.1\times10^{-31}$ \\
 & MOKP-200 & 10 & 20 & 164.5 & $8.5\times10^{-31}$ \\
\midrule
III & SD1-10$\times$5 & 12 & 20 & 176.2 & $6.3\times10^{-32}$ \\
 & SD1-20$\times$10 & 12 & 20 & 214.9 & $5.9\times10^{-40}$ \\
\midrule
IV & MOTSP-150 & 14 & 20 & 257.9 & $1.4\times10^{-47}$ \\
 & MOTSP-200 & 14 & 20 & 258.0 & $1.4\times10^{-47}$ \\
 & MOTSP-500 & 14 & 20 & 259.0 & $8.5\times10^{-48}$ \\
 & MOCVRP-150 & 14 & 20 & 251.4 & $3.2\times10^{-46}$ \\
 & MOCVRP-200 & 14 & 20 & 249.7 & $7.3\times10^{-46}$ \\
 & MOCVRP-500 & 14 & 20 & 240.5 & $6.0\times10^{-44}$ \\
\midrule
V & MOKP-150 ($c=n/4$) & 10 & 20 & 162.5 & $2.2\times10^{-30}$ \\
 & MOKP-200 ($c=n/4$) & 10 & 20 & 168.7 & $1.2\times10^{-31}$ \\
 & MOKP-500 ($c=n/4$) & 10 & 20 & 173.6 & $1.1\times10^{-32}$ \\
\midrule
VI & SD1-30$\times$10 & 12 & 20 & 216.7 & $2.5\times10^{-40}$ \\
 & SD1-40$\times$10 & 12 & 20 & 216.6 & $2.6\times10^{-40}$ \\
\midrule
VII & Kro-100 & 14 & 20 & 258.2 & $1.3\times10^{-47}$ \\
 & Clu-100 & 14 & 20 & 240.9 & $5.0\times10^{-44}$ \\
 & XML-Rand-100 & 14 & 20 & 241.9 & $3.1\times10^{-44}$ \\
 & XML-Clu-100 & 14 & 20 & 214.7 & $1.3\times10^{-38}$ \\
\midrule
VIII & Gaussian Value-100 & 10 & 20 & 166.0 & $4.2\times10^{-31}$ \\
 & Gaussian Weight-100 & 10 & 20 & 171.9 & $2.5\times10^{-32}$ \\
\midrule
IX & SD2-20$\times$10 & 12 & 20 & 206.2 & $3.8\times10^{-38}$ \\
 & Brandimarte & 12 & 15 & 130.2 & $1.6\times10^{-22}$ \\
\bottomrule
\end{tabular}
\caption{Friedman test on each test set of Tables~I--IX of the paper ($\chi^2_F$ is the test statistic, and its $p$-value is computed from the $\chi^2$ distribution with $k-1$ degrees of freedom, where $k$ is the number of methods).}
\label{tab:supp_friedman}
\end{table}

\begin{table}[!t]
\centering
\scriptsize
\setlength{\tabcolsep}{2.2pt}
\resizebox{\textwidth}{!}{%
\begin{tabular}{lrrrrrrrrrrrrrr}
\toprule
 & \textbf{1} & \textbf{2} & \textbf{3} & \textbf{4} & \textbf{5} & \textbf{6} & \textbf{7} & \textbf{8} & \textbf{9} & \textbf{10} & \textbf{11} & \textbf{12} & \textbf{13} & \textbf{14} \\
\midrule
1~Random & -- & \textbf{1.7e-4} & \textbf{1.7e-4} & \textbf{1.7e-4} & \textbf{1.7e-4} & \textbf{1.7e-4} & \textbf{1.7e-4} & \textbf{1.7e-4} & \textbf{1.7e-4} & \textbf{1.7e-4} & \textbf{1.7e-4} & \textbf{1.7e-4} & \textbf{1.7e-4} & \textbf{1.7e-4} \\
2~NSGA-II & 1.9e-6 & -- & \textbf{1.7e-4} & \textbf{1.7e-4} & \textbf{1.7e-4} & \textbf{1.7e-4} & \textbf{3.5e-4} & 0.53 & 1.00 & \textbf{1.7e-4} & \textbf{1.7e-4} & \textbf{1.7e-4} & \textbf{1.7e-4} & \textbf{1.7e-4} \\
3~MOEA/D & 1.9e-6 & 1.9e-6 & -- & \textbf{4.3e-4} & \textbf{1.7e-4} & \textbf{1.7e-4} & \textbf{2.0e-4} & \textbf{1.7e-4} & \textbf{1.7e-4} & \textbf{1.7e-4} & \textbf{1.7e-4} & \textbf{1.7e-4} & \textbf{1.7e-4} & \textbf{1.7e-4} \\
4~SMS-EMOA & 1.9e-6 & 5.7e-6 & 3.6e-5 & -- & \textbf{1.7e-4} & \textbf{1.7e-4} & 1.00 & \textbf{1.7e-4} & \textbf{1.7e-4} & \textbf{1.7e-4} & \textbf{1.7e-4} & \textbf{1.7e-4} & \textbf{1.7e-4} & \textbf{1.7e-4} \\
5~SEMO & 1.9e-6 & 1.9e-6 & 1.9e-6 & 1.9e-6 & -- & 1.00 & \textbf{1.7e-4} & \textbf{1.7e-4} & \textbf{1.7e-4} & \textbf{1.7e-4} & \textbf{9.4e-4} & \textbf{2.0e-4} & \textbf{8.2e-4} & \textbf{1.7e-4} \\
6~PPLS/D-C & 1.9e-6 & 1.9e-6 & 1.9e-6 & 1.9e-6 & 0.65 & -- & \textbf{1.7e-4} & \textbf{1.7e-4} & \textbf{1.7e-4} & \textbf{1.7e-4} & \textbf{5.2e-4} & \textbf{1.7e-4} & \textbf{1.7e-4} & \textbf{1.7e-4} \\
7~PMOCO & 1.9e-6 & 2.7e-5 & 1.3e-5 & 0.41 & 1.9e-6 & 1.9e-6 & -- & \textbf{1.7e-4} & \textbf{1.7e-4} & \textbf{1.7e-4} & \textbf{1.7e-4} & \textbf{1.7e-4} & \textbf{1.7e-4} & \textbf{1.7e-4} \\
\bottomrule
\end{tabular}
}
\caption{$p$-values of the pairwise comparisons on MOTSP-50 (Table~I of the paper). Above the diagonal: after Holm's correction, in bold if below 0.05. Below the diagonal: before the correction.}
\label{tab:supp_p_1}
\end{table}

\begin{table}[!t]
\centering
\scriptsize
\setlength{\tabcolsep}{2.2pt}
\resizebox{\textwidth}{!}{%
\begin{tabular}{lrrrrrrrrrrrrrr}
\toprule
 & \textbf{1} & \textbf{2} & \textbf{3} & \textbf{4} & \textbf{5} & \textbf{6} & \textbf{7} & \textbf{8} & \textbf{9} & \textbf{10} & \textbf{11} & \textbf{12} & \textbf{13} & \textbf{14} \\
\midrule
1~Random & -- & \textbf{1.7e-4} & \textbf{1.7e-4} & \textbf{1.7e-4} & \textbf{1.7e-4} & \textbf{1.7e-4} & \textbf{1.7e-4} & \textbf{1.7e-4} & \textbf{1.7e-4} & \textbf{1.7e-4} & \textbf{1.7e-4} & \textbf{1.7e-4} & \textbf{1.7e-4} & \textbf{1.7e-4} \\
2~NSGA-II & 1.9e-6 & -- & \textbf{1.7e-4} & \textbf{1.7e-4} & \textbf{1.7e-4} & \textbf{1.7e-4} & \textbf{1.7e-4} & \textbf{1.7e-4} & \textbf{1.7e-4} & \textbf{1.7e-4} & \textbf{1.7e-4} & \textbf{1.7e-4} & \textbf{1.7e-4} & \textbf{1.7e-4} \\
3~MOEA/D & 1.9e-6 & 1.9e-6 & -- & \textbf{5.7e-4} & \textbf{1.7e-4} & \textbf{1.7e-4} & \textbf{1.7e-4} & \textbf{1.7e-4} & \textbf{1.7e-4} & \textbf{1.7e-4} & \textbf{1.7e-4} & \textbf{1.7e-4} & \textbf{1.7e-4} & \textbf{1.7e-4} \\
4~SMS-EMOA & 1.9e-6 & 1.9e-6 & 6.3e-5 & -- & \textbf{1.7e-4} & \textbf{1.7e-4} & \textbf{1.7e-4} & \textbf{1.7e-4} & \textbf{1.7e-4} & \textbf{1.7e-4} & \textbf{1.7e-4} & \textbf{1.7e-4} & \textbf{1.7e-4} & \textbf{1.7e-4} \\
5~SEMO & 1.9e-6 & 1.9e-6 & 1.9e-6 & 1.9e-6 & -- & \textbf{1.7e-4} & \textbf{1.7e-4} & \textbf{1.7e-4} & \textbf{1.7e-4} & \textbf{0.0017} & \textbf{0.0041} & 0.33 & \textbf{1.7e-4} & \textbf{1.7e-4} \\
6~PPLS/D-C & 1.9e-6 & 1.9e-6 & 1.9e-6 & 1.9e-6 & 1.9e-6 & -- & \textbf{1.7e-4} & \textbf{1.7e-4} & \textbf{1.7e-4} & \textbf{1.7e-4} & \textbf{1.7e-4} & \textbf{1.7e-4} & \textbf{1.7e-4} & \textbf{1.7e-4} \\
7~PMOCO & 1.9e-6 & 1.9e-6 & 1.9e-6 & 1.9e-6 & 1.9e-6 & 1.9e-6 & -- & 0.53 & 0.0566 & \textbf{1.7e-4} & \textbf{1.7e-4} & \textbf{1.7e-4} & \textbf{1.7e-4} & \textbf{1.7e-4} \\
\bottomrule
\end{tabular}
}
\caption{$p$-values of the pairwise comparisons on MOTSP-100 (Table~I of the paper). Above the diagonal: after Holm's correction, in bold if below 0.05. Below the diagonal: before the correction.}
\label{tab:supp_p_2}
\end{table}

\begin{table}[!t]
\centering
\scriptsize
\setlength{\tabcolsep}{2.2pt}
\resizebox{\textwidth}{!}{%
\begin{tabular}{lrrrrrrrrrrrrrr}
\toprule
 & \textbf{1} & \textbf{2} & \textbf{3} & \textbf{4} & \textbf{5} & \textbf{6} & \textbf{7} & \textbf{8} & \textbf{9} & \textbf{10} & \textbf{11} & \textbf{12} & \textbf{13} & \textbf{14} \\
\midrule
1~Random & -- & \textbf{1.7e-4} & \textbf{1.7e-4} & \textbf{1.7e-4} & \textbf{1.7e-4} & \textbf{1.7e-4} & \textbf{1.7e-4} & \textbf{1.7e-4} & \textbf{1.7e-4} & \textbf{1.7e-4} & \textbf{1.7e-4} & \textbf{1.7e-4} & \textbf{1.7e-4} & \textbf{1.7e-4} \\
2~NSGA-II & 1.9e-6 & -- & 0.39 & \textbf{0.0023} & 0.0516 & 1.00 & \textbf{1.7e-4} & 1.00 & \textbf{0.0054} & 1.00 & \textbf{4.2e-4} & \textbf{1.9e-4} & 0.20 & \textbf{0.0118} \\
3~MOEA/D & 1.9e-6 & 0.0215 & -- & 1.00 & \textbf{0.0170} & 1.00 & \textbf{1.7e-4} & 1.00 & 0.0725 & 1.00 & \textbf{0.0011} & \textbf{1.7e-4} & 0.0725 & \textbf{0.0014} \\
4~SMS-EMOA & 1.9e-6 & 6.3e-5 & 0.12 & -- & \textbf{0.0048} & 1.00 & \textbf{1.7e-4} & 0.64 & 0.21 & 1.00 & \textbf{0.0014} & \textbf{1.7e-4} & \textbf{0.0048} & \textbf{1.9e-4} \\
5~SEMO & 1.9e-6 & 0.0020 & 5.9e-4 & 1.3e-4 & -- & \textbf{0.0054} & \textbf{1.7e-4} & 0.0678 & \textbf{2.7e-4} & \textbf{0.0018} & \textbf{1.7e-4} & 0.0678 & 0.26 & 1.00 \\
6~PPLS/D-C & 1.9e-6 & 0.57 & 0.16 & 0.0826 & 1.7e-4 & -- & \textbf{1.7e-4} & 1.00 & \textbf{0.0048} & 1.00 & \textbf{1.7e-4} & \textbf{0.0048} & 1.00 & \textbf{0.0285} \\
7~PMOCO & 1.9e-6 & 1.9e-6 & 1.9e-6 & 1.9e-6 & 1.9e-6 & 1.9e-6 & -- & \textbf{1.7e-4} & \textbf{1.7e-4} & \textbf{1.7e-4} & \textbf{1.7e-4} & \textbf{1.7e-4} & \textbf{1.7e-4} & \textbf{1.7e-4} \\
\bottomrule
\end{tabular}
}
\caption{$p$-values of the pairwise comparisons on MOCVRP-50 (Table~I of the paper). Above the diagonal: after Holm's correction, in bold if below 0.05. Below the diagonal: before the correction.}
\label{tab:supp_p_3}
\end{table}

\begin{table}[!t]
\centering
\scriptsize
\setlength{\tabcolsep}{2.2pt}
\resizebox{\textwidth}{!}{%
\begin{tabular}{lrrrrrrrrrrrrrr}
\toprule
 & \textbf{1} & \textbf{2} & \textbf{3} & \textbf{4} & \textbf{5} & \textbf{6} & \textbf{7} & \textbf{8} & \textbf{9} & \textbf{10} & \textbf{11} & \textbf{12} & \textbf{13} & \textbf{14} \\
\midrule
1~Random & -- & \textbf{1.7e-4} & \textbf{1.7e-4} & \textbf{1.7e-4} & \textbf{1.7e-4} & \textbf{1.7e-4} & \textbf{1.7e-4} & \textbf{1.7e-4} & \textbf{1.7e-4} & \textbf{1.7e-4} & \textbf{1.7e-4} & \textbf{1.7e-4} & \textbf{1.7e-4} & \textbf{1.7e-4} \\
2~NSGA-II & 1.9e-6 & -- & \textbf{0.0011} & 1.00 & \textbf{1.7e-4} & \textbf{1.7e-4} & \textbf{6.7e-4} & \textbf{1.7e-4} & \textbf{1.8e-4} & \textbf{1.7e-4} & 0.20 & \textbf{1.7e-4} & \textbf{1.7e-4} & \textbf{1.7e-4} \\
3~MOEA/D & 1.9e-6 & 8.2e-5 & -- & \textbf{0.0152} & \textbf{1.7e-4} & \textbf{1.7e-4} & \textbf{3.2e-4} & \textbf{1.7e-4} & \textbf{1.7e-4} & \textbf{1.7e-4} & \textbf{0.0143} & \textbf{1.7e-4} & \textbf{1.7e-4} & \textbf{1.7e-4} \\
4~SMS-EMOA & 1.9e-6 & 0.99 & 0.0017 & -- & \textbf{1.7e-4} & \textbf{1.7e-4} & \textbf{0.0112} & \textbf{1.7e-4} & \textbf{1.8e-4} & \textbf{1.7e-4} & 0.29 & \textbf{1.7e-4} & \textbf{1.7e-4} & \textbf{1.7e-4} \\
5~SEMO & 1.9e-6 & 1.9e-6 & 1.9e-6 & 1.9e-6 & -- & \textbf{1.7e-4} & \textbf{1.7e-4} & \textbf{1.7e-4} & 1.00 & \textbf{1.7e-4} & \textbf{1.7e-4} & \textbf{1.7e-4} & \textbf{3.2e-4} & \textbf{1.7e-4} \\
6~PPLS/D-C & 1.9e-6 & 1.9e-6 & 1.9e-6 & 1.9e-6 & 1.9e-6 & -- & 0.0511 & \textbf{1.7e-4} & \textbf{1.7e-4} & \textbf{1.7e-4} & \textbf{1.7e-4} & \textbf{1.7e-4} & \textbf{1.7e-4} & \textbf{1.7e-4} \\
7~PMOCO & 7.6e-6 & 4.8e-5 & 1.9e-5 & 0.0010 & 1.9e-6 & 0.0064 & -- & \textbf{1.7e-4} & \textbf{1.7e-4} & \textbf{1.7e-4} & \textbf{1.7e-4} & \textbf{1.7e-4} & \textbf{1.7e-4} & \textbf{1.7e-4} \\
\bottomrule
\end{tabular}
}
\caption{$p$-values of the pairwise comparisons on MOCVRP-100 (Table~I of the paper). Above the diagonal: after Holm's correction, in bold if below 0.05. Below the diagonal: before the correction.}
\label{tab:supp_p_4}
\end{table}

\begin{table}[!t]
\centering
\scriptsize
\setlength{\tabcolsep}{2.2pt}
\begin{tabular}{lrrrrrrrrrr}
\toprule
 & \textbf{1} & \textbf{2} & \textbf{3} & \textbf{4} & \textbf{5} & \textbf{6} & \textbf{7} & \textbf{8} & \textbf{9} & \textbf{10} \\
\midrule
1~Random & -- & \textbf{8.6e-5} & \textbf{8.6e-5} & \textbf{8.6e-5} & \textbf{8.6e-5} & \textbf{8.6e-5} & \textbf{8.6e-5} & \textbf{8.6e-5} & \textbf{8.6e-5} & \textbf{8.6e-5} \\
2~NSGA-II & 1.9e-6 & -- & \textbf{2.0e-4} & \textbf{2.0e-4} & \textbf{8.6e-5} & \textbf{8.6e-5} & \textbf{8.6e-5} & \textbf{8.6e-5} & \textbf{8.6e-5} & \textbf{8.6e-5} \\
3~MOEA/D & 1.9e-6 & 1.5e-5 & -- & \textbf{0.0105} & \textbf{8.6e-5} & \textbf{0.0024} & \textbf{8.6e-5} & \textbf{8.6e-5} & \textbf{8.6e-5} & \textbf{8.6e-5} \\
4~SMS-EMOA & 1.9e-6 & 1.5e-5 & 0.0026 & -- & \textbf{8.6e-5} & \textbf{0.0034} & \textbf{8.6e-5} & \textbf{8.6e-5} & \textbf{8.6e-5} & \textbf{8.6e-5} \\
5~SEMO & 1.9e-6 & 1.9e-6 & 3.8e-6 & 3.8e-6 & -- & \textbf{8.6e-5} & \textbf{0.0072} & 0.21 & \textbf{6.3e-4} & 0.62 \\
6~PPLS/D-C & 1.9e-6 & 1.9e-6 & 2.6e-4 & 4.8e-4 & 1.9e-6 & -- & \textbf{8.6e-5} & 0.0719 & \textbf{8.6e-5} & \textbf{5.2e-4} \\
7~PMOCO & 1.9e-6 & 1.9e-6 & 1.9e-6 & 1.9e-6 & 0.0014 & 1.9e-6 & -- & \textbf{8.6e-5} & \textbf{0.0026} & \textbf{8.6e-5} \\
8~EMNH & 1.9e-6 & 1.9e-6 & 3.8e-6 & 3.8e-6 & 0.11 & 0.0240 & 1.9e-6 & -- & \textbf{8.6e-5} & \textbf{0.0035} \\
9~CNH & 1.9e-6 & 1.9e-6 & 1.9e-6 & 1.9e-6 & 6.3e-5 & 1.9e-6 & 3.2e-4 & 1.9e-6 & -- & \textbf{8.6e-5} \\
10~WE-CA & 1.9e-6 & 1.9e-6 & 1.9e-6 & 1.9e-6 & 0.62 & 4.8e-5 & 1.9e-6 & 5.9e-4 & 1.9e-6 & -- \\
\bottomrule
\end{tabular}
\caption{$p$-values of the pairwise comparisons on MOKP-100 (Table~II of the paper). Above the diagonal: after Holm's correction, in bold if below 0.05. Below the diagonal: before the correction.}
\label{tab:supp_p_5}
\end{table}

\begin{table}[!t]
\centering
\scriptsize
\setlength{\tabcolsep}{2.2pt}
\begin{tabular}{lrrrrrrrrrr}
\toprule
 & \textbf{1} & \textbf{2} & \textbf{3} & \textbf{4} & \textbf{5} & \textbf{6} & \textbf{7} & \textbf{8} & \textbf{9} & \textbf{10} \\
\midrule
1~Random & -- & \textbf{8.6e-5} & \textbf{8.6e-5} & \textbf{8.6e-5} & \textbf{8.6e-5} & \textbf{8.6e-5} & \textbf{8.6e-5} & \textbf{8.6e-5} & \textbf{8.6e-5} & \textbf{8.6e-5} \\
2~NSGA-II & 1.9e-6 & -- & \textbf{8.6e-5} & \textbf{8.6e-5} & \textbf{8.6e-5} & \textbf{8.6e-5} & \textbf{8.6e-5} & \textbf{8.6e-5} & \textbf{8.6e-5} & \textbf{8.6e-5} \\
3~MOEA/D & 1.9e-6 & 1.9e-6 & -- & \textbf{4.0e-4} & \textbf{8.6e-5} & \textbf{8.6e-5} & \textbf{8.6e-5} & 0.22 & \textbf{8.6e-5} & \textbf{1.6e-4} \\
4~SMS-EMOA & 1.9e-6 & 1.9e-6 & 3.6e-5 & -- & \textbf{1.2e-4} & \textbf{8.6e-5} & \textbf{8.6e-5} & 1.00 & \textbf{8.6e-5} & 0.22 \\
5~SEMO & 1.9e-6 & 1.9e-6 & 1.9e-6 & 9.5e-6 & -- & 0.0725 & 0.22 & \textbf{8.6e-5} & \textbf{0.0081} & \textbf{4.8e-4} \\
6~PPLS/D-C & 1.9e-6 & 1.9e-6 & 1.9e-6 & 1.9e-6 & 0.0121 & -- & 1.00 & \textbf{8.6e-5} & 0.0660 & \textbf{8.6e-5} \\
7~PMOCO & 1.9e-6 & 1.9e-6 & 1.9e-6 & 3.8e-6 & 0.0441 & 0.60 & -- & \textbf{8.6e-5} & \textbf{0.0053} & \textbf{8.6e-5} \\
8~EMNH & 1.9e-6 & 1.9e-6 & 0.0484 & 0.52 & 1.9e-6 & 1.9e-6 & 1.9e-6 & -- & \textbf{8.6e-5} & \textbf{8.6e-5} \\
9~CNH & 1.9e-6 & 1.9e-6 & 1.9e-6 & 1.9e-6 & 0.0010 & 0.0094 & 5.9e-4 & 1.9e-6 & -- & \textbf{8.6e-5} \\
10~WE-CA & 1.9e-6 & 1.9e-6 & 1.3e-5 & 0.0532 & 4.8e-5 & 3.8e-6 & 3.8e-6 & 3.8e-6 & 1.9e-6 & -- \\
\bottomrule
\end{tabular}
\caption{$p$-values of the pairwise comparisons on MOKP-200 (Table~II of the paper). Above the diagonal: after Holm's correction, in bold if below 0.05. Below the diagonal: before the correction.}
\label{tab:supp_p_6}
\end{table}

\begin{table}[!t]
\centering
\scriptsize
\setlength{\tabcolsep}{2.2pt}
\begin{tabular}{lrrrrrrrrrrrr}
\toprule
 & \textbf{1} & \textbf{2} & \textbf{3} & \textbf{4} & \textbf{5} & \textbf{6} & \textbf{7} & \textbf{8} & \textbf{9} & \textbf{10} & \textbf{11} & \textbf{12} \\
\midrule
1~Random & -- & \textbf{1.3e-4} & \textbf{1.3e-4} & \textbf{1.4e-4} & \textbf{1.3e-4} & \textbf{1.3e-4} & \textbf{1.3e-4} & 0.27 & \textbf{0.0338} & \textbf{1.3e-4} & \textbf{6.9e-4} & \textbf{1.3e-4} \\
2~NSGA-II & 1.9e-6 & -- & 0.0635 & \textbf{1.3e-4} & \textbf{1.3e-4} & \textbf{1.3e-4} & 0.86 & \textbf{0.0087} & \textbf{1.3e-4} & \textbf{0.0048} & 0.43 & 0.81 \\
3~MOEA/D & 1.9e-6 & 0.0033 & -- & \textbf{1.3e-4} & \textbf{4.0e-4} & \textbf{1.4e-4} & 0.0875 & \textbf{5.1e-4} & \textbf{1.3e-4} & 0.34 & 0.18 & 1.00 \\
4~SMS-EMOA & 3.8e-6 & 1.9e-6 & 1.9e-6 & -- & \textbf{1.3e-4} & \textbf{1.3e-4} & 0.64 & 0.81 & 0.32 & \textbf{1.3e-4} & 1.00 & \textbf{3.1e-4} \\
5~SEMO & 1.9e-6 & 1.9e-6 & 1.3e-5 & 1.9e-6 & -- & \textbf{0.0032} & \textbf{3.1e-4} & \textbf{1.3e-4} & \textbf{1.3e-4} & 0.95 & \textbf{0.0101} & 0.53 \\
6~PPLS/D-C & 1.9e-6 & 1.9e-6 & 3.8e-6 & 1.9e-6 & 1.3e-4 & -- & \textbf{1.3e-4} & \textbf{1.3e-4} & \textbf{1.3e-4} & 1.00 & \textbf{1.3e-4} & \textbf{1.3e-4} \\
7~DCAN-G & 1.9e-6 & 0.14 & 0.0049 & 0.0624 & 9.5e-6 & 1.9e-6 & -- & \textbf{3.1e-4} & \textbf{1.9e-4} & \textbf{1.3e-4} & 0.64 & \textbf{4.0e-4} \\
\bottomrule
\end{tabular}
\caption{$p$-values of the pairwise comparisons on SD1-10$\times$5 (Table~III of the paper). Above the diagonal: after Holm's correction, in bold if below 0.05. Below the diagonal: before the correction.}
\label{tab:supp_p_7}
\end{table}

\begin{table}[!t]
\centering
\scriptsize
\setlength{\tabcolsep}{2.2pt}
\begin{tabular}{lrrrrrrrrrrrr}
\toprule
 & \textbf{1} & \textbf{2} & \textbf{3} & \textbf{4} & \textbf{5} & \textbf{6} & \textbf{7} & \textbf{8} & \textbf{9} & \textbf{10} & \textbf{11} & \textbf{12} \\
\midrule
1~Random & -- & 0.0938 & \textbf{1.3e-4} & 1.00 & \textbf{1.3e-4} & \textbf{1.3e-4} & \textbf{1.3e-4} & \textbf{1.3e-4} & \textbf{1.3e-4} & \textbf{1.3e-4} & \textbf{1.3e-4} & \textbf{1.3e-4} \\
2~NSGA-II & 0.0156 & -- & \textbf{1.3e-4} & 0.0938 & \textbf{1.3e-4} & \textbf{1.3e-4} & \textbf{1.3e-4} & \textbf{1.3e-4} & \textbf{1.3e-4} & \textbf{1.3e-4} & \textbf{1.3e-4} & \textbf{1.3e-4} \\
3~MOEA/D & 7.6e-6 & 7.6e-6 & -- & \textbf{1.3e-4} & \textbf{1.3e-4} & \textbf{1.3e-4} & \textbf{1.3e-4} & \textbf{1.3e-4} & \textbf{1.3e-4} & \textbf{1.3e-4} & \textbf{1.3e-4} & \textbf{1.3e-4} \\
4~SMS-EMOA & 0.50 & 0.0156 & 7.6e-6 & -- & \textbf{1.3e-4} & \textbf{1.3e-4} & \textbf{1.3e-4} & \textbf{1.3e-4} & \textbf{1.3e-4} & \textbf{1.3e-4} & \textbf{1.3e-4} & \textbf{1.3e-4} \\
5~SEMO & 1.9e-6 & 1.9e-6 & 1.9e-6 & 1.9e-6 & -- & \textbf{0.0041} & \textbf{1.3e-4} & \textbf{1.3e-4} & \textbf{1.3e-4} & \textbf{1.3e-4} & \textbf{1.3e-4} & \textbf{1.3e-4} \\
6~PPLS/D-C & 1.9e-6 & 1.9e-6 & 1.9e-6 & 1.9e-6 & 5.9e-4 & -- & \textbf{1.3e-4} & \textbf{1.3e-4} & \textbf{1.3e-4} & \textbf{1.3e-4} & \textbf{1.3e-4} & \textbf{1.3e-4} \\
7~DCAN-G & 1.9e-6 & 1.9e-6 & 1.9e-6 & 1.9e-6 & 1.9e-6 & 1.9e-6 & -- & \textbf{2.9e-4} & \textbf{1.3e-4} & \textbf{1.3e-4} & 1.00 & 1.00 \\
\bottomrule
\end{tabular}
\caption{$p$-values of the pairwise comparisons on SD1-20$\times$10 (Table~III of the paper). Above the diagonal: after Holm's correction, in bold if below 0.05. Below the diagonal: before the correction.}
\label{tab:supp_p_8}
\end{table}

\begin{table}[!t]
\centering
\scriptsize
\setlength{\tabcolsep}{2.2pt}
\resizebox{\textwidth}{!}{%
\begin{tabular}{lrrrrrrrrrrrrrr}
\toprule
 & \textbf{1} & \textbf{2} & \textbf{3} & \textbf{4} & \textbf{5} & \textbf{6} & \textbf{7} & \textbf{8} & \textbf{9} & \textbf{10} & \textbf{11} & \textbf{12} & \textbf{13} & \textbf{14} \\
\midrule
1~Random & -- & \textbf{1.7e-4} & \textbf{1.7e-4} & \textbf{1.7e-4} & \textbf{1.7e-4} & \textbf{1.7e-4} & \textbf{1.7e-4} & \textbf{1.7e-4} & \textbf{1.7e-4} & \textbf{1.7e-4} & \textbf{1.7e-4} & \textbf{1.7e-4} & \textbf{1.7e-4} & \textbf{1.7e-4} \\
2~NSGA-II & 1.9e-6 & -- & \textbf{1.7e-4} & \textbf{1.7e-4} & \textbf{1.7e-4} & \textbf{1.7e-4} & \textbf{1.7e-4} & \textbf{1.7e-4} & \textbf{1.7e-4} & \textbf{1.7e-4} & \textbf{1.7e-4} & \textbf{1.7e-4} & \textbf{1.7e-4} & \textbf{1.7e-4} \\
3~MOEA/D & 1.9e-6 & 1.9e-6 & -- & 0.20 & \textbf{1.7e-4} & \textbf{1.7e-4} & \textbf{1.7e-4} & \textbf{1.7e-4} & \textbf{1.7e-4} & \textbf{1.7e-4} & \textbf{1.7e-4} & \textbf{1.7e-4} & \textbf{1.7e-4} & \textbf{1.7e-4} \\
4~SMS-EMOA & 1.9e-6 & 1.9e-6 & 0.20 & -- & \textbf{1.7e-4} & \textbf{1.7e-4} & \textbf{1.7e-4} & \textbf{1.7e-4} & \textbf{1.7e-4} & \textbf{1.7e-4} & \textbf{1.7e-4} & \textbf{1.7e-4} & \textbf{1.7e-4} & \textbf{1.7e-4} \\
5~SEMO & 1.9e-6 & 1.9e-6 & 1.9e-6 & 1.9e-6 & -- & \textbf{1.7e-4} & \textbf{1.7e-4} & 0.0725 & \textbf{1.7e-4} & \textbf{1.7e-4} & \textbf{1.7e-4} & \textbf{1.7e-4} & \textbf{1.7e-4} & \textbf{1.7e-4} \\
6~PPLS/D-C & 1.9e-6 & 1.9e-6 & 1.9e-6 & 1.9e-6 & 1.9e-6 & -- & \textbf{1.7e-4} & \textbf{1.7e-4} & \textbf{1.7e-4} & \textbf{1.7e-4} & \textbf{1.7e-4} & \textbf{1.7e-4} & \textbf{1.7e-4} & \textbf{1.7e-4} \\
7~PMOCO & 1.9e-6 & 1.9e-6 & 1.9e-6 & 1.9e-6 & 1.9e-6 & 1.9e-6 & -- & \textbf{1.7e-4} & \textbf{1.7e-4} & \textbf{1.7e-4} & \textbf{1.7e-4} & \textbf{1.7e-4} & \textbf{1.7e-4} & \textbf{1.7e-4} \\
\bottomrule
\end{tabular}
}
\caption{$p$-values of the pairwise comparisons on MOTSP-150 (Table~IV of the paper). Above the diagonal: after Holm's correction, in bold if below 0.05. Below the diagonal: before the correction.}
\label{tab:supp_p_9}
\end{table}

\begin{table}[!t]
\centering
\scriptsize
\setlength{\tabcolsep}{2.2pt}
\resizebox{\textwidth}{!}{%
\begin{tabular}{lrrrrrrrrrrrrrr}
\toprule
 & \textbf{1} & \textbf{2} & \textbf{3} & \textbf{4} & \textbf{5} & \textbf{6} & \textbf{7} & \textbf{8} & \textbf{9} & \textbf{10} & \textbf{11} & \textbf{12} & \textbf{13} & \textbf{14} \\
\midrule
1~Random & -- & \textbf{1.7e-4} & \textbf{1.7e-4} & \textbf{1.7e-4} & \textbf{1.7e-4} & \textbf{1.7e-4} & \textbf{1.7e-4} & \textbf{1.7e-4} & \textbf{1.7e-4} & \textbf{1.7e-4} & \textbf{1.7e-4} & \textbf{1.7e-4} & \textbf{1.7e-4} & \textbf{1.7e-4} \\
2~NSGA-II & 1.9e-6 & -- & \textbf{1.7e-4} & \textbf{1.7e-4} & \textbf{1.7e-4} & \textbf{1.7e-4} & \textbf{1.7e-4} & \textbf{1.7e-4} & \textbf{1.7e-4} & \textbf{1.7e-4} & \textbf{1.7e-4} & \textbf{1.7e-4} & \textbf{1.7e-4} & \textbf{1.7e-4} \\
3~MOEA/D & 1.9e-6 & 1.9e-6 & -- & \textbf{1.7e-4} & \textbf{1.7e-4} & \textbf{1.7e-4} & \textbf{1.7e-4} & \textbf{1.7e-4} & \textbf{1.7e-4} & \textbf{1.7e-4} & \textbf{1.7e-4} & \textbf{1.7e-4} & \textbf{1.7e-4} & \textbf{1.7e-4} \\
4~SMS-EMOA & 1.9e-6 & 1.9e-6 & 3.8e-6 & -- & \textbf{1.7e-4} & \textbf{1.7e-4} & \textbf{1.7e-4} & \textbf{1.7e-4} & \textbf{1.7e-4} & \textbf{1.7e-4} & \textbf{1.7e-4} & \textbf{1.7e-4} & \textbf{1.7e-4} & \textbf{1.7e-4} \\
5~SEMO & 1.9e-6 & 1.9e-6 & 1.9e-6 & 1.9e-6 & -- & \textbf{1.7e-4} & \textbf{1.7e-4} & \textbf{1.7e-4} & \textbf{1.7e-4} & \textbf{1.7e-4} & \textbf{1.7e-4} & \textbf{1.7e-4} & \textbf{1.7e-4} & \textbf{1.7e-4} \\
6~PPLS/D-C & 1.9e-6 & 1.9e-6 & 1.9e-6 & 1.9e-6 & 1.9e-6 & -- & \textbf{1.7e-4} & \textbf{1.7e-4} & \textbf{1.7e-4} & \textbf{1.7e-4} & \textbf{1.7e-4} & \textbf{1.7e-4} & \textbf{1.7e-4} & \textbf{1.7e-4} \\
7~PMOCO & 1.9e-6 & 1.9e-6 & 1.9e-6 & 1.9e-6 & 1.9e-6 & 1.9e-6 & -- & \textbf{1.7e-4} & \textbf{0.0014} & \textbf{1.7e-4} & \textbf{1.7e-4} & \textbf{1.7e-4} & \textbf{1.7e-4} & \textbf{1.7e-4} \\
\bottomrule
\end{tabular}
}
\caption{$p$-values of the pairwise comparisons on MOTSP-200 (Table~IV of the paper). Above the diagonal: after Holm's correction, in bold if below 0.05. Below the diagonal: before the correction.}
\label{tab:supp_p_10}
\end{table}

\begin{table}[!t]
\centering
\scriptsize
\setlength{\tabcolsep}{2.2pt}
\resizebox{\textwidth}{!}{%
\begin{tabular}{lrrrrrrrrrrrrrr}
\toprule
 & \textbf{1} & \textbf{2} & \textbf{3} & \textbf{4} & \textbf{5} & \textbf{6} & \textbf{7} & \textbf{8} & \textbf{9} & \textbf{10} & \textbf{11} & \textbf{12} & \textbf{13} & \textbf{14} \\
\midrule
1~Random & -- & \textbf{1.7e-4} & \textbf{1.7e-4} & \textbf{1.7e-4} & \textbf{1.7e-4} & \textbf{1.7e-4} & \textbf{1.7e-4} & \textbf{1.7e-4} & \textbf{1.7e-4} & \textbf{1.7e-4} & \textbf{1.7e-4} & \textbf{1.7e-4} & \textbf{1.7e-4} & \textbf{1.7e-4} \\
2~NSGA-II & 1.9e-6 & -- & \textbf{1.7e-4} & \textbf{1.7e-4} & \textbf{1.7e-4} & \textbf{1.7e-4} & \textbf{1.7e-4} & \textbf{1.7e-4} & \textbf{1.7e-4} & \textbf{1.7e-4} & \textbf{1.7e-4} & \textbf{1.7e-4} & \textbf{1.7e-4} & \textbf{1.7e-4} \\
3~MOEA/D & 1.9e-6 & 1.9e-6 & -- & \textbf{1.7e-4} & \textbf{1.7e-4} & \textbf{1.7e-4} & \textbf{1.7e-4} & \textbf{1.7e-4} & \textbf{1.7e-4} & \textbf{1.7e-4} & \textbf{1.7e-4} & \textbf{1.7e-4} & \textbf{1.7e-4} & \textbf{1.7e-4} \\
4~SMS-EMOA & 1.9e-6 & 1.9e-6 & 1.9e-6 & -- & \textbf{1.7e-4} & \textbf{1.7e-4} & \textbf{1.7e-4} & \textbf{1.7e-4} & \textbf{1.7e-4} & \textbf{1.7e-4} & \textbf{1.7e-4} & \textbf{1.7e-4} & \textbf{1.7e-4} & \textbf{1.7e-4} \\
5~SEMO & 1.9e-6 & 1.9e-6 & 1.9e-6 & 1.9e-6 & -- & \textbf{1.7e-4} & \textbf{1.7e-4} & \textbf{1.7e-4} & \textbf{1.7e-4} & \textbf{1.7e-4} & \textbf{1.7e-4} & \textbf{1.7e-4} & \textbf{1.7e-4} & \textbf{1.7e-4} \\
6~PPLS/D-C & 1.9e-6 & 1.9e-6 & 1.9e-6 & 1.9e-6 & 1.9e-6 & -- & \textbf{1.7e-4} & \textbf{1.7e-4} & \textbf{1.7e-4} & \textbf{1.7e-4} & \textbf{1.7e-4} & \textbf{1.7e-4} & \textbf{1.7e-4} & \textbf{1.7e-4} \\
7~PMOCO & 1.9e-6 & 1.9e-6 & 1.9e-6 & 1.9e-6 & 1.9e-6 & 1.9e-6 & -- & 0.39 & \textbf{1.7e-4} & \textbf{1.7e-4} & \textbf{1.7e-4} & \textbf{1.7e-4} & \textbf{1.7e-4} & \textbf{1.7e-4} \\
\bottomrule
\end{tabular}
}
\caption{$p$-values of the pairwise comparisons on MOTSP-500 (Table~IV of the paper). Above the diagonal: after Holm's correction, in bold if below 0.05. Below the diagonal: before the correction.}
\label{tab:supp_p_11}
\end{table}

\begin{table}[!t]
\centering
\scriptsize
\setlength{\tabcolsep}{2.2pt}
\resizebox{\textwidth}{!}{%
\begin{tabular}{lrrrrrrrrrrrrrr}
\toprule
 & \textbf{1} & \textbf{2} & \textbf{3} & \textbf{4} & \textbf{5} & \textbf{6} & \textbf{7} & \textbf{8} & \textbf{9} & \textbf{10} & \textbf{11} & \textbf{12} & \textbf{13} & \textbf{14} \\
\midrule
1~Random & -- & \textbf{1.7e-4} & \textbf{1.7e-4} & \textbf{1.7e-4} & \textbf{1.7e-4} & 1.00 & \textbf{2.1e-4} & \textbf{1.7e-4} & \textbf{1.7e-4} & \textbf{1.7e-4} & \textbf{1.7e-4} & \textbf{1.7e-4} & \textbf{1.7e-4} & \textbf{1.7e-4} \\
2~NSGA-II & 1.9e-6 & -- & \textbf{1.7e-4} & \textbf{5.2e-4} & \textbf{1.7e-4} & \textbf{1.7e-4} & 1.00 & \textbf{1.7e-4} & \textbf{1.7e-4} & \textbf{1.7e-4} & \textbf{0.0389} & \textbf{1.7e-4} & \textbf{1.7e-4} & \textbf{1.7e-4} \\
3~MOEA/D & 1.9e-6 & 1.9e-6 & -- & \textbf{2.3e-4} & \textbf{1.7e-4} & \textbf{1.7e-4} & \textbf{1.7e-4} & \textbf{1.7e-4} & \textbf{1.7e-4} & \textbf{1.7e-4} & 1.00 & \textbf{1.7e-4} & \textbf{1.7e-4} & \textbf{1.7e-4} \\
4~SMS-EMOA & 1.9e-6 & 4.8e-5 & 1.9e-5 & -- & \textbf{1.7e-4} & \textbf{1.7e-4} & 0.12 & \textbf{1.7e-4} & \textbf{1.7e-4} & \textbf{1.7e-4} & 0.54 & \textbf{1.7e-4} & \textbf{1.7e-4} & \textbf{1.7e-4} \\
5~SEMO & 1.9e-6 & 1.9e-6 & 1.9e-6 & 1.9e-6 & -- & \textbf{1.7e-4} & \textbf{1.7e-4} & \textbf{1.7e-4} & \textbf{1.7e-4} & \textbf{1.7e-4} & \textbf{2.0e-4} & \textbf{1.7e-4} & \textbf{1.7e-4} & \textbf{1.7e-4} \\
6~PPLS/D-C & 1.00 & 1.9e-6 & 1.9e-6 & 1.9e-6 & 1.9e-6 & -- & \textbf{2.1e-4} & \textbf{1.7e-4} & \textbf{1.7e-4} & \textbf{1.7e-4} & \textbf{1.7e-4} & \textbf{1.7e-4} & \textbf{1.7e-4} & \textbf{1.7e-4} \\
7~PMOCO & 1.5e-5 & 0.41 & 1.9e-6 & 0.0172 & 1.9e-6 & 1.5e-5 & -- & \textbf{1.7e-4} & \textbf{1.7e-4} & \textbf{1.7e-4} & \textbf{1.7e-4} & \textbf{1.7e-4} & \textbf{1.7e-4} & \textbf{1.7e-4} \\
\bottomrule
\end{tabular}
}
\caption{$p$-values of the pairwise comparisons on MOCVRP-150 (Table~IV of the paper). Above the diagonal: after Holm's correction, in bold if below 0.05. Below the diagonal: before the correction.}
\label{tab:supp_p_12}
\end{table}

\begin{table}[!t]
\centering
\scriptsize
\setlength{\tabcolsep}{2.2pt}
\resizebox{\textwidth}{!}{%
\begin{tabular}{lrrrrrrrrrrrrrr}
\toprule
 & \textbf{1} & \textbf{2} & \textbf{3} & \textbf{4} & \textbf{5} & \textbf{6} & \textbf{7} & \textbf{8} & \textbf{9} & \textbf{10} & \textbf{11} & \textbf{12} & \textbf{13} & \textbf{14} \\
\midrule
1~Random & -- & \textbf{0.0017} & \textbf{1.7e-4} & \textbf{1.7e-4} & \textbf{1.7e-4} & 1.00 & \textbf{2.6e-4} & \textbf{1.7e-4} & \textbf{1.7e-4} & \textbf{1.7e-4} & \textbf{1.7e-4} & \textbf{1.7e-4} & \textbf{1.7e-4} & \textbf{1.7e-4} \\
2~NSGA-II & 1.2e-4 & -- & \textbf{1.7e-4} & \textbf{1.7e-4} & \textbf{1.7e-4} & \textbf{0.0017} & 0.0582 & \textbf{1.7e-4} & \textbf{1.7e-4} & \textbf{1.7e-4} & \textbf{1.7e-4} & \textbf{1.7e-4} & \textbf{1.7e-4} & \textbf{1.7e-4} \\
3~MOEA/D & 1.9e-6 & 1.9e-6 & -- & \textbf{0.0078} & \textbf{1.7e-4} & \textbf{1.7e-4} & \textbf{0.0338} & \textbf{1.7e-4} & \textbf{1.7e-4} & \textbf{1.7e-4} & \textbf{0.0244} & \textbf{1.7e-4} & \textbf{1.7e-4} & \textbf{1.7e-4} \\
4~SMS-EMOA & 1.9e-6 & 1.9e-6 & 7.1e-4 & -- & \textbf{1.7e-4} & \textbf{1.7e-4} & 1.00 & \textbf{1.7e-4} & \textbf{1.7e-4} & \textbf{1.7e-4} & \textbf{0.0031} & \textbf{1.7e-4} & \textbf{1.7e-4} & \textbf{1.7e-4} \\
5~SEMO & 1.9e-6 & 1.9e-6 & 1.9e-6 & 1.9e-6 & -- & \textbf{1.7e-4} & \textbf{1.7e-4} & \textbf{1.7e-4} & \textbf{1.7e-4} & \textbf{1.7e-4} & 1.00 & \textbf{1.7e-4} & \textbf{1.7e-4} & \textbf{1.7e-4} \\
6~PPLS/D-C & 1.00 & 1.2e-4 & 1.9e-6 & 1.9e-6 & 1.9e-6 & -- & \textbf{2.6e-4} & \textbf{1.7e-4} & \textbf{1.7e-4} & \textbf{1.7e-4} & \textbf{1.7e-4} & \textbf{1.7e-4} & \textbf{1.7e-4} & \textbf{1.7e-4} \\
7~PMOCO & 1.5e-5 & 0.0083 & 0.0042 & 0.78 & 3.8e-6 & 1.5e-5 & -- & \textbf{1.7e-4} & \textbf{1.7e-4} & \textbf{1.7e-4} & \textbf{1.7e-4} & \textbf{1.7e-4} & \textbf{1.7e-4} & \textbf{1.7e-4} \\
\bottomrule
\end{tabular}
}
\caption{$p$-values of the pairwise comparisons on MOCVRP-200 (Table~IV of the paper). Above the diagonal: after Holm's correction, in bold if below 0.05. Below the diagonal: before the correction.}
\label{tab:supp_p_13}
\end{table}

\begin{table}[!t]
\centering
\scriptsize
\setlength{\tabcolsep}{2.2pt}
\resizebox{\textwidth}{!}{%
\begin{tabular}{lrrrrrrrrrrrrrr}
\toprule
 & \textbf{1} & \textbf{2} & \textbf{3} & \textbf{4} & \textbf{5} & \textbf{6} & \textbf{7} & \textbf{8} & \textbf{9} & \textbf{10} & \textbf{11} & \textbf{12} & \textbf{13} & \textbf{14} \\
\midrule
1~Random & -- & 1.00 & 0.0742 & 0.56 & 0.20 & 1.00 & \textbf{1.7e-4} & \textbf{1.7e-4} & \textbf{1.7e-4} & \textbf{0.0234} & \textbf{1.7e-4} & \textbf{1.7e-4} & \textbf{1.7e-4} & \textbf{5.0e-4} \\
2~NSGA-II & 1.00 & -- & 0.0742 & 0.56 & 0.20 & 1.00 & \textbf{1.7e-4} & \textbf{1.7e-4} & \textbf{1.7e-4} & \textbf{0.0234} & \textbf{1.7e-4} & \textbf{1.7e-4} & \textbf{1.7e-4} & \textbf{5.0e-4} \\
3~MOEA/D & 0.0039 & 0.0039 & -- & 0.64 & 0.12 & 0.0742 & \textbf{1.7e-4} & \textbf{1.7e-4} & \textbf{1.7e-4} & 0.30 & \textbf{1.7e-4} & \textbf{1.7e-4} & \textbf{1.7e-4} & \textbf{0.0131} \\
4~SMS-EMOA & 0.0625 & 0.0625 & 0.13 & -- & 1.00 & 0.56 & \textbf{2.0e-4} & \textbf{1.7e-4} & \textbf{1.7e-4} & 0.12 & \textbf{1.7e-4} & \textbf{1.7e-4} & \textbf{1.7e-4} & \textbf{0.0026} \\
5~SEMO & 0.0156 & 0.0156 & 0.0078 & 0.69 & -- & 0.20 & \textbf{1.7e-4} & \textbf{1.7e-4} & \textbf{1.7e-4} & 0.0641 & \textbf{1.7e-4} & \textbf{1.7e-4} & \textbf{1.7e-4} & \textbf{0.0011} \\
6~PPLS/D-C & 1.00 & 1.00 & 0.0039 & 0.0625 & 0.0156 & -- & \textbf{1.7e-4} & \textbf{1.7e-4} & \textbf{1.7e-4} & \textbf{0.0234} & \textbf{1.7e-4} & \textbf{1.7e-4} & \textbf{1.7e-4} & \textbf{5.0e-4} \\
7~PMOCO & 1.9e-6 & 1.9e-6 & 1.9e-6 & 5.7e-6 & 1.9e-6 & 1.9e-6 & -- & \textbf{1.7e-4} & \textbf{1.7e-4} & \textbf{0.0103} & \textbf{1.7e-4} & \textbf{1.7e-4} & \textbf{1.7e-4} & 0.58 \\
\bottomrule
\end{tabular}
}
\caption{$p$-values of the pairwise comparisons on MOCVRP-500 (Table~IV of the paper). Above the diagonal: after Holm's correction, in bold if below 0.05. Below the diagonal: before the correction.}
\label{tab:supp_p_14}
\end{table}

\begin{table}[!t]
\centering
\scriptsize
\setlength{\tabcolsep}{2.2pt}
\begin{tabular}{lrrrrrrrrrr}
\toprule
 & \textbf{1} & \textbf{2} & \textbf{3} & \textbf{4} & \textbf{5} & \textbf{6} & \textbf{7} & \textbf{8} & \textbf{9} & \textbf{10} \\
\midrule
1~Random & -- & \textbf{8.6e-5} & \textbf{8.6e-5} & \textbf{8.6e-5} & \textbf{8.6e-5} & \textbf{8.6e-5} & \textbf{8.6e-5} & \textbf{8.6e-5} & \textbf{8.6e-5} & \textbf{8.6e-5} \\
2~NSGA-II & 1.9e-6 & -- & \textbf{8.6e-5} & \textbf{8.6e-5} & \textbf{8.6e-5} & \textbf{8.6e-5} & \textbf{8.6e-5} & \textbf{8.6e-5} & \textbf{8.6e-5} & \textbf{8.6e-5} \\
3~MOEA/D & 1.9e-6 & 1.9e-6 & -- & \textbf{8.6e-5} & \textbf{8.6e-5} & \textbf{8.6e-5} & \textbf{8.6e-5} & \textbf{0.0183} & \textbf{8.6e-5} & \textbf{8.6e-5} \\
4~SMS-EMOA & 1.9e-6 & 1.9e-6 & 1.9e-6 & -- & \textbf{0.0015} & \textbf{2.7e-4} & \textbf{8.6e-5} & 1.00 & \textbf{8.6e-5} & 1.00 \\
5~SEMO & 1.9e-6 & 1.9e-6 & 1.9e-6 & 1.7e-4 & -- & 1.00 & \textbf{0.0119} & \textbf{0.0015} & \textbf{8.6e-5} & \textbf{0.0183} \\
6~PPLS/D-C & 1.9e-6 & 1.9e-6 & 1.9e-6 & 2.7e-5 & 0.73 & -- & \textbf{8.6e-5} & \textbf{1.1e-4} & \textbf{8.6e-5} & \textbf{0.0015} \\
7~PMOCO & 1.9e-6 & 1.9e-6 & 1.9e-6 & 1.9e-6 & 0.0020 & 1.9e-6 & -- & \textbf{8.6e-5} & \textbf{8.6e-5} & \textbf{8.6e-5} \\
8~EMNH & 1.9e-6 & 3.8e-6 & 0.0037 & 0.43 & 1.7e-4 & 9.5e-6 & 1.9e-6 & -- & \textbf{8.6e-5} & \textbf{1.1e-4} \\
9~CNH & 1.9e-6 & 1.9e-6 & 1.9e-6 & 1.9e-6 & 3.8e-6 & 1.9e-6 & 1.9e-6 & 1.9e-6 & -- & \textbf{8.6e-5} \\
10~WE-CA & 1.9e-6 & 1.9e-6 & 3.8e-6 & 0.62 & 0.0037 & 2.1e-4 & 1.9e-6 & 9.5e-6 & 1.9e-6 & -- \\
\bottomrule
\end{tabular}
\caption{$p$-values of the pairwise comparisons on MOKP-150 ($c=n/4$) (Table~V of the paper). Above the diagonal: after Holm's correction, in bold if below 0.05. Below the diagonal: before the correction.}
\label{tab:supp_p_15}
\end{table}

\begin{table}[!t]
\centering
\scriptsize
\setlength{\tabcolsep}{2.2pt}
\begin{tabular}{lrrrrrrrrrr}
\toprule
 & \textbf{1} & \textbf{2} & \textbf{3} & \textbf{4} & \textbf{5} & \textbf{6} & \textbf{7} & \textbf{8} & \textbf{9} & \textbf{10} \\
\midrule
1~Random & -- & \textbf{8.6e-5} & \textbf{8.6e-5} & \textbf{8.6e-5} & \textbf{8.6e-5} & \textbf{8.6e-5} & \textbf{8.6e-5} & \textbf{8.6e-5} & \textbf{8.6e-5} & \textbf{8.6e-5} \\
2~NSGA-II & 1.9e-6 & -- & \textbf{8.6e-5} & \textbf{8.6e-5} & \textbf{8.6e-5} & \textbf{8.6e-5} & \textbf{8.6e-5} & \textbf{4.9e-4} & \textbf{8.6e-5} & \textbf{9.5e-5} \\
3~MOEA/D & 1.9e-6 & 1.9e-6 & -- & \textbf{8.6e-5} & \textbf{0.0321} & \textbf{8.6e-5} & \textbf{8.6e-5} & \textbf{0.0060} & \textbf{8.6e-5} & \textbf{0.0321} \\
4~SMS-EMOA & 1.9e-6 & 1.9e-6 & 1.9e-6 & -- & 0.70 & \textbf{8.6e-5} & \textbf{8.6e-5} & \textbf{8.6e-5} & \textbf{8.6e-5} & \textbf{8.6e-5} \\
5~SEMO & 1.9e-6 & 1.9e-6 & 0.0136 & 0.70 & -- & \textbf{8.6e-5} & \textbf{2.1e-4} & \textbf{8.6e-5} & \textbf{8.6e-5} & \textbf{2.1e-4} \\
6~PPLS/D-C & 1.9e-6 & 1.9e-6 & 1.9e-6 & 1.9e-6 & 1.9e-6 & -- & \textbf{8.6e-5} & \textbf{8.6e-5} & \textbf{1.2e-4} & \textbf{8.6e-5} \\
7~PMOCO & 1.9e-6 & 1.9e-6 & 3.8e-6 & 5.7e-6 & 2.7e-5 & 1.9e-6 & -- & \textbf{8.6e-5} & \textbf{8.6e-5} & \textbf{8.6e-5} \\
8~EMNH & 1.9e-6 & 8.2e-5 & 0.0012 & 1.9e-6 & 1.9e-6 & 1.9e-6 & 1.9e-6 & -- & \textbf{8.6e-5} & \textbf{0.0126} \\
9~CNH & 1.9e-6 & 1.9e-6 & 1.9e-6 & 1.9e-6 & 1.9e-6 & 1.3e-5 & 1.9e-6 & 1.9e-6 & -- & \textbf{8.6e-5} \\
10~WE-CA & 1.9e-6 & 9.5e-6 & 0.0107 & 1.9e-6 & 2.7e-5 & 1.9e-6 & 1.9e-6 & 0.0032 & 1.9e-6 & -- \\
\bottomrule
\end{tabular}
\caption{$p$-values of the pairwise comparisons on MOKP-200 ($c=n/4$) (Table~V of the paper). Above the diagonal: after Holm's correction, in bold if below 0.05. Below the diagonal: before the correction.}
\label{tab:supp_p_16}
\end{table}

\begin{table}[!t]
\centering
\scriptsize
\setlength{\tabcolsep}{2.2pt}
\begin{tabular}{lrrrrrrrrrr}
\toprule
 & \textbf{1} & \textbf{2} & \textbf{3} & \textbf{4} & \textbf{5} & \textbf{6} & \textbf{7} & \textbf{8} & \textbf{9} & \textbf{10} \\
\midrule
1~Random & -- & \textbf{8.6e-5} & \textbf{8.6e-5} & \textbf{8.6e-5} & \textbf{8.6e-5} & \textbf{8.6e-5} & \textbf{8.6e-5} & \textbf{8.6e-5} & \textbf{8.6e-5} & \textbf{8.6e-5} \\
2~NSGA-II & 1.9e-6 & -- & \textbf{8.6e-5} & \textbf{8.6e-5} & \textbf{8.6e-5} & \textbf{8.6e-5} & \textbf{8.6e-5} & \textbf{8.6e-5} & \textbf{8.6e-5} & \textbf{8.6e-5} \\
3~MOEA/D & 1.9e-6 & 1.9e-6 & -- & \textbf{8.6e-5} & \textbf{6.3e-4} & \textbf{8.6e-5} & 0.43 & \textbf{8.6e-5} & \textbf{8.6e-5} & \textbf{8.6e-5} \\
4~SMS-EMOA & 1.9e-6 & 1.9e-6 & 1.9e-6 & -- & \textbf{8.6e-5} & \textbf{8.6e-5} & \textbf{8.6e-5} & \textbf{8.6e-5} & \textbf{8.6e-5} & \textbf{8.6e-5} \\
5~SEMO & 1.9e-6 & 1.9e-6 & 1.0e-4 & 1.9e-6 & -- & \textbf{8.6e-5} & \textbf{0.0093} & \textbf{8.6e-5} & \textbf{8.6e-5} & \textbf{8.6e-5} \\
6~PPLS/D-C & 1.9e-6 & 1.9e-6 & 1.9e-6 & 1.9e-6 & 1.9e-6 & -- & \textbf{8.6e-5} & \textbf{8.6e-5} & \textbf{6.7e-4} & 0.17 \\
7~PMOCO & 1.9e-6 & 1.9e-6 & 0.43 & 1.9e-6 & 0.0023 & 1.9e-6 & -- & \textbf{8.6e-5} & \textbf{8.6e-5} & \textbf{8.6e-5} \\
8~EMNH & 1.9e-6 & 1.9e-6 & 1.9e-6 & 1.9e-6 & 1.9e-6 & 1.9e-6 & 1.9e-6 & -- & \textbf{8.6e-5} & \textbf{8.6e-5} \\
9~CNH & 1.9e-6 & 1.9e-6 & 1.9e-6 & 1.9e-6 & 1.9e-6 & 1.3e-4 & 1.9e-6 & 1.9e-6 & -- & 0.29 \\
10~WE-CA & 1.9e-6 & 1.9e-6 & 1.9e-6 & 1.9e-6 & 1.9e-6 & 0.0583 & 1.9e-6 & 1.9e-6 & 0.14 & -- \\
\bottomrule
\end{tabular}
\caption{$p$-values of the pairwise comparisons on MOKP-500 ($c=n/4$) (Table~V of the paper). Above the diagonal: after Holm's correction, in bold if below 0.05. Below the diagonal: before the correction.}
\label{tab:supp_p_17}
\end{table}

\begin{table}[!t]
\centering
\scriptsize
\setlength{\tabcolsep}{2.2pt}
\begin{tabular}{lrrrrrrrrrrrr}
\toprule
 & \textbf{1} & \textbf{2} & \textbf{3} & \textbf{4} & \textbf{5} & \textbf{6} & \textbf{7} & \textbf{8} & \textbf{9} & \textbf{10} & \textbf{11} & \textbf{12} \\
\midrule
1~Random & -- & \textbf{1.3e-4} & \textbf{1.3e-4} & \textbf{1.3e-4} & \textbf{1.3e-4} & \textbf{1.3e-4} & \textbf{1.3e-4} & \textbf{1.3e-4} & \textbf{1.3e-4} & \textbf{1.3e-4} & \textbf{1.3e-4} & \textbf{1.3e-4} \\
2~NSGA-II & 1.9e-6 & -- & \textbf{1.3e-4} & \textbf{1.3e-4} & \textbf{1.3e-4} & \textbf{1.3e-4} & \textbf{1.3e-4} & \textbf{1.3e-4} & \textbf{1.3e-4} & \textbf{1.3e-4} & \textbf{1.3e-4} & \textbf{1.3e-4} \\
3~MOEA/D & 1.9e-6 & 3.8e-6 & -- & 0.76 & \textbf{1.3e-4} & \textbf{1.3e-4} & \textbf{1.3e-4} & \textbf{1.3e-4} & \textbf{1.3e-4} & \textbf{1.3e-4} & \textbf{1.3e-4} & \textbf{1.3e-4} \\
4~SMS-EMOA & 7.6e-6 & 9.5e-6 & 0.76 & -- & \textbf{1.3e-4} & \textbf{1.3e-4} & \textbf{1.3e-4} & \textbf{1.3e-4} & \textbf{1.3e-4} & \textbf{1.3e-4} & \textbf{1.3e-4} & \textbf{1.3e-4} \\
5~SEMO & 1.9e-6 & 1.9e-6 & 1.9e-6 & 1.9e-6 & -- & 0.0515 & \textbf{1.3e-4} & \textbf{1.3e-4} & \textbf{1.3e-4} & \textbf{1.3e-4} & \textbf{1.3e-4} & \textbf{1.3e-4} \\
6~PPLS/D-C & 1.9e-6 & 1.9e-6 & 1.9e-6 & 1.9e-6 & 0.0172 & -- & \textbf{1.3e-4} & \textbf{1.3e-4} & \textbf{1.3e-4} & \textbf{1.3e-4} & \textbf{1.3e-4} & \textbf{1.6e-4} \\
7~DCAN-G & 1.9e-6 & 1.9e-6 & 1.9e-6 & 1.9e-6 & 1.9e-6 & 1.9e-6 & -- & \textbf{1.8e-4} & \textbf{1.3e-4} & \textbf{1.3e-4} & \textbf{1.3e-4} & \textbf{1.3e-4} \\
\bottomrule
\end{tabular}
\caption{$p$-values of the pairwise comparisons on SD1-30$\times$10 (Table~VI of the paper). Above the diagonal: after Holm's correction, in bold if below 0.05. Below the diagonal: before the correction.}
\label{tab:supp_p_18}
\end{table}

\begin{table}[!t]
\centering
\scriptsize
\setlength{\tabcolsep}{2.2pt}
\begin{tabular}{lrrrrrrrrrrrr}
\toprule
 & \textbf{1} & \textbf{2} & \textbf{3} & \textbf{4} & \textbf{5} & \textbf{6} & \textbf{7} & \textbf{8} & \textbf{9} & \textbf{10} & \textbf{11} & \textbf{12} \\
\midrule
1~Random & -- & \textbf{1.3e-4} & \textbf{1.3e-4} & \textbf{1.3e-4} & \textbf{1.3e-4} & \textbf{1.3e-4} & \textbf{1.3e-4} & \textbf{1.3e-4} & \textbf{1.3e-4} & \textbf{1.3e-4} & \textbf{1.3e-4} & \textbf{1.3e-4} \\
2~NSGA-II & 1.9e-6 & -- & \textbf{1.3e-4} & 0.21 & \textbf{1.3e-4} & \textbf{1.3e-4} & \textbf{1.3e-4} & \textbf{1.3e-4} & \textbf{1.3e-4} & \textbf{1.3e-4} & \textbf{1.3e-4} & \textbf{1.3e-4} \\
3~MOEA/D & 1.9e-6 & 1.9e-6 & -- & \textbf{1.3e-4} & \textbf{1.3e-4} & \textbf{1.3e-4} & \textbf{1.3e-4} & \textbf{1.3e-4} & \textbf{1.3e-4} & \textbf{1.3e-4} & \textbf{1.3e-4} & \textbf{1.3e-4} \\
4~SMS-EMOA & 1.9e-6 & 0.11 & 1.9e-6 & -- & \textbf{1.3e-4} & \textbf{1.3e-4} & \textbf{1.3e-4} & \textbf{1.3e-4} & \textbf{1.3e-4} & \textbf{1.3e-4} & \textbf{1.3e-4} & \textbf{1.3e-4} \\
5~SEMO & 1.9e-6 & 1.9e-6 & 1.9e-6 & 1.9e-6 & -- & \textbf{0.0026} & \textbf{1.3e-4} & \textbf{1.3e-4} & \textbf{1.3e-4} & \textbf{1.3e-4} & \textbf{1.3e-4} & \textbf{1.3e-4} \\
6~PPLS/D-C & 1.9e-6 & 1.9e-6 & 1.9e-6 & 1.9e-6 & 8.5e-4 & -- & \textbf{1.3e-4} & \textbf{1.3e-4} & \textbf{1.3e-4} & \textbf{1.3e-4} & \textbf{1.3e-4} & \textbf{0.0019} \\
7~DCAN-G & 1.9e-6 & 1.9e-6 & 1.9e-6 & 1.9e-6 & 3.8e-6 & 1.9e-6 & -- & \textbf{1.3e-4} & \textbf{1.3e-4} & \textbf{1.3e-4} & \textbf{1.3e-4} & \textbf{1.3e-4} \\
\bottomrule
\end{tabular}
\caption{$p$-values of the pairwise comparisons on SD1-40$\times$10 (Table~VI of the paper). Above the diagonal: after Holm's correction, in bold if below 0.05. Below the diagonal: before the correction.}
\label{tab:supp_p_19}
\end{table}

\begin{table}[!t]
\centering
\scriptsize
\setlength{\tabcolsep}{2.2pt}
\resizebox{\textwidth}{!}{%
\begin{tabular}{lrrrrrrrrrrrrrr}
\toprule
 & \textbf{1} & \textbf{2} & \textbf{3} & \textbf{4} & \textbf{5} & \textbf{6} & \textbf{7} & \textbf{8} & \textbf{9} & \textbf{10} & \textbf{11} & \textbf{12} & \textbf{13} & \textbf{14} \\
\midrule
1~Random & -- & \textbf{1.7e-4} & \textbf{1.7e-4} & \textbf{1.7e-4} & \textbf{1.7e-4} & \textbf{1.7e-4} & \textbf{1.7e-4} & \textbf{1.7e-4} & \textbf{1.7e-4} & \textbf{1.7e-4} & \textbf{1.7e-4} & \textbf{1.7e-4} & \textbf{1.7e-4} & \textbf{1.7e-4} \\
2~NSGA-II & 1.9e-6 & -- & \textbf{1.7e-4} & \textbf{1.7e-4} & \textbf{1.7e-4} & \textbf{1.7e-4} & \textbf{1.7e-4} & \textbf{1.7e-4} & \textbf{1.7e-4} & \textbf{1.7e-4} & \textbf{1.7e-4} & \textbf{1.7e-4} & \textbf{1.7e-4} & \textbf{1.7e-4} \\
3~MOEA/D & 1.9e-6 & 1.9e-6 & -- & \textbf{1.7e-4} & \textbf{1.7e-4} & \textbf{1.7e-4} & \textbf{1.7e-4} & \textbf{1.7e-4} & \textbf{1.7e-4} & \textbf{1.7e-4} & \textbf{1.7e-4} & \textbf{1.7e-4} & \textbf{1.7e-4} & \textbf{1.7e-4} \\
4~SMS-EMOA & 1.9e-6 & 1.9e-6 & 1.9e-6 & -- & \textbf{1.7e-4} & \textbf{1.7e-4} & \textbf{1.7e-4} & \textbf{1.7e-4} & \textbf{1.7e-4} & \textbf{1.7e-4} & \textbf{1.7e-4} & \textbf{1.7e-4} & \textbf{1.7e-4} & \textbf{1.7e-4} \\
5~SEMO & 1.9e-6 & 1.9e-6 & 1.9e-6 & 1.9e-6 & -- & \textbf{1.7e-4} & \textbf{1.7e-4} & \textbf{1.7e-4} & \textbf{1.7e-4} & \textbf{1.7e-4} & \textbf{1.7e-4} & \textbf{1.7e-4} & \textbf{1.7e-4} & \textbf{1.7e-4} \\
6~PPLS/D-C & 1.9e-6 & 1.9e-6 & 1.9e-6 & 1.9e-6 & 1.9e-6 & -- & \textbf{2.5e-4} & \textbf{1.7e-4} & \textbf{1.7e-4} & \textbf{1.7e-4} & \textbf{1.7e-4} & \textbf{1.7e-4} & \textbf{1.7e-4} & \textbf{1.7e-4} \\
7~PMOCO & 1.9e-6 & 1.9e-6 & 1.9e-6 & 1.9e-6 & 1.9e-6 & 6.3e-5 & -- & \textbf{1.7e-4} & \textbf{1.7e-4} & \textbf{1.7e-4} & \textbf{1.7e-4} & \textbf{1.7e-4} & \textbf{1.7e-4} & \textbf{1.7e-4} \\
\bottomrule
\end{tabular}
}
\caption{$p$-values of the pairwise comparisons on Kro-100 (Table~VII of the paper). Above the diagonal: after Holm's correction, in bold if below 0.05. Below the diagonal: before the correction.}
\label{tab:supp_p_20}
\end{table}

\begin{table}[!t]
\centering
\scriptsize
\setlength{\tabcolsep}{2.2pt}
\resizebox{\textwidth}{!}{%
\begin{tabular}{lrrrrrrrrrrrrrr}
\toprule
 & \textbf{1} & \textbf{2} & \textbf{3} & \textbf{4} & \textbf{5} & \textbf{6} & \textbf{7} & \textbf{8} & \textbf{9} & \textbf{10} & \textbf{11} & \textbf{12} & \textbf{13} & \textbf{14} \\
\midrule
1~Random & -- & \textbf{1.7e-4} & \textbf{1.7e-4} & \textbf{1.7e-4} & \textbf{1.7e-4} & \textbf{1.7e-4} & \textbf{1.7e-4} & \textbf{1.7e-4} & \textbf{1.7e-4} & \textbf{1.7e-4} & \textbf{1.7e-4} & \textbf{1.7e-4} & \textbf{1.7e-4} & \textbf{1.7e-4} \\
2~NSGA-II & 1.9e-6 & -- & \textbf{1.7e-4} & \textbf{1.7e-4} & \textbf{1.7e-4} & \textbf{0.0347} & 1.00 & 0.15 & \textbf{0.0019} & 0.95 & \textbf{1.7e-4} & \textbf{1.7e-4} & \textbf{1.7e-4} & \textbf{1.7e-4} \\
3~MOEA/D & 1.9e-6 & 1.9e-6 & -- & \textbf{1.7e-4} & \textbf{1.7e-4} & \textbf{1.7e-4} & \textbf{1.7e-4} & \textbf{1.7e-4} & \textbf{1.7e-4} & \textbf{1.7e-4} & \textbf{1.7e-4} & \textbf{1.7e-4} & \textbf{1.7e-4} & \textbf{1.7e-4} \\
4~SMS-EMOA & 1.9e-6 & 1.9e-6 & 1.9e-6 & -- & \textbf{1.7e-4} & \textbf{0.0012} & \textbf{1.7e-4} & \textbf{1.7e-4} & \textbf{1.7e-4} & \textbf{0.0021} & \textbf{1.7e-4} & \textbf{1.7e-4} & \textbf{1.7e-4} & \textbf{1.7e-4} \\
5~SEMO & 1.9e-6 & 1.9e-6 & 1.9e-6 & 1.9e-6 & -- & \textbf{1.7e-4} & \textbf{1.7e-4} & \textbf{1.7e-4} & \textbf{1.7e-4} & \textbf{1.7e-4} & \textbf{1.7e-4} & \textbf{1.7e-4} & \textbf{1.7e-4} & \textbf{0.0076} \\
6~PPLS/D-C & 1.9e-6 & 0.0032 & 3.8e-6 & 6.3e-5 & 1.9e-6 & -- & \textbf{0.0068} & \textbf{1.7e-4} & \textbf{1.7e-4} & 0.14 & \textbf{1.7e-4} & \textbf{1.7e-4} & \textbf{1.7e-4} & \textbf{1.7e-4} \\
7~PMOCO & 1.9e-6 & 0.41 & 1.9e-6 & 1.9e-6 & 1.9e-6 & 4.8e-4 & -- & \textbf{0.0486} & \textbf{1.7e-4} & 0.95 & \textbf{1.7e-4} & \textbf{1.7e-4} & \textbf{1.7e-4} & \textbf{1.7e-4} \\
\bottomrule
\end{tabular}
}
\caption{$p$-values of the pairwise comparisons on Clu-100 (Table~VII of the paper). Above the diagonal: after Holm's correction, in bold if below 0.05. Below the diagonal: before the correction.}
\label{tab:supp_p_21}
\end{table}

\begin{table}[!t]
\centering
\scriptsize
\setlength{\tabcolsep}{2.2pt}
\resizebox{\textwidth}{!}{%
\begin{tabular}{lrrrrrrrrrrrrrr}
\toprule
 & \textbf{1} & \textbf{2} & \textbf{3} & \textbf{4} & \textbf{5} & \textbf{6} & \textbf{7} & \textbf{8} & \textbf{9} & \textbf{10} & \textbf{11} & \textbf{12} & \textbf{13} & \textbf{14} \\
\midrule
1~Random & -- & \textbf{1.7e-4} & \textbf{1.7e-4} & \textbf{1.7e-4} & \textbf{1.7e-4} & \textbf{1.7e-4} & \textbf{1.7e-4} & \textbf{1.7e-4} & \textbf{1.7e-4} & \textbf{1.7e-4} & \textbf{1.7e-4} & \textbf{1.7e-4} & \textbf{1.7e-4} & \textbf{1.7e-4} \\
2~NSGA-II & 1.9e-6 & -- & \textbf{0.0302} & \textbf{1.7e-4} & \textbf{1.7e-4} & \textbf{1.7e-4} & \textbf{1.7e-4} & \textbf{2.5e-4} & 0.88 & 0.0558 & \textbf{1.7e-4} & \textbf{1.7e-4} & \textbf{1.9e-4} & \textbf{1.7e-4} \\
3~MOEA/D & 1.9e-6 & 0.0023 & -- & 1.00 & \textbf{1.7e-4} & \textbf{1.7e-4} & \textbf{1.7e-4} & \textbf{1.7e-4} & 1.00 & \textbf{1.7e-4} & \textbf{1.7e-4} & \textbf{1.7e-4} & \textbf{1.7e-4} & \textbf{1.7e-4} \\
4~SMS-EMOA & 1.9e-6 & 3.8e-6 & 0.39 & -- & \textbf{1.7e-4} & \textbf{1.7e-4} & \textbf{1.7e-4} & \textbf{1.7e-4} & 1.00 & \textbf{0.0031} & \textbf{1.7e-4} & \textbf{1.7e-4} & \textbf{1.7e-4} & \textbf{1.7e-4} \\
5~SEMO & 1.9e-6 & 1.9e-6 & 1.9e-6 & 1.9e-6 & -- & \textbf{1.7e-4} & \textbf{1.7e-4} & 1.00 & \textbf{2.5e-4} & 1.00 & \textbf{1.7e-4} & \textbf{1.7e-4} & 1.00 & \textbf{3.2e-4} \\
6~PPLS/D-C & 1.9e-6 & 1.9e-6 & 1.9e-6 & 1.9e-6 & 1.9e-6 & -- & 1.00 & \textbf{1.7e-4} & \textbf{1.7e-4} & \textbf{1.7e-4} & \textbf{0.0099} & \textbf{1.7e-4} & \textbf{1.7e-4} & \textbf{1.7e-4} \\
7~PMOCO & 7.6e-6 & 1.9e-6 & 1.9e-6 & 1.9e-6 & 1.9e-6 & 0.22 & -- & \textbf{1.7e-4} & \textbf{1.7e-4} & \textbf{1.7e-4} & \textbf{1.7e-4} & \textbf{1.7e-4} & \textbf{1.7e-4} & \textbf{1.7e-4} \\
\bottomrule
\end{tabular}
}
\caption{$p$-values of the pairwise comparisons on XML-Rand-100 (Table~VII of the paper). Above the diagonal: after Holm's correction, in bold if below 0.05. Below the diagonal: before the correction.}
\label{tab:supp_p_22}
\end{table}

\begin{table}[!t]
\centering
\scriptsize
\setlength{\tabcolsep}{2.2pt}
\resizebox{\textwidth}{!}{%
\begin{tabular}{lrrrrrrrrrrrrrr}
\toprule
 & \textbf{1} & \textbf{2} & \textbf{3} & \textbf{4} & \textbf{5} & \textbf{6} & \textbf{7} & \textbf{8} & \textbf{9} & \textbf{10} & \textbf{11} & \textbf{12} & \textbf{13} & \textbf{14} \\
\midrule
1~Random & -- & \textbf{1.7e-4} & \textbf{1.7e-4} & \textbf{1.7e-4} & \textbf{1.7e-4} & \textbf{1.7e-4} & \textbf{0.0021} & \textbf{1.7e-4} & \textbf{1.7e-4} & \textbf{3.3e-4} & \textbf{3.3e-4} & \textbf{1.7e-4} & \textbf{1.7e-4} & \textbf{1.9e-4} \\
2~NSGA-II & 1.9e-6 & -- & 1.00 & 0.0877 & \textbf{0.0013} & \textbf{1.7e-4} & \textbf{1.7e-4} & 0.64 & \textbf{2.5e-4} & 0.33 & \textbf{1.7e-4} & \textbf{1.7e-4} & 1.00 & 1.00 \\
3~MOEA/D & 1.9e-6 & 0.96 & -- & 0.83 & \textbf{5.2e-4} & \textbf{1.7e-4} & \textbf{1.7e-4} & 0.62 & \textbf{1.7e-4} & 0.17 & \textbf{1.7e-4} & \textbf{1.7e-4} & 1.00 & 1.00 \\
4~SMS-EMOA & 1.9e-6 & 0.0037 & 0.0637 & -- & \textbf{1.9e-4} & \textbf{1.7e-4} & \textbf{1.7e-4} & 0.0971 & \textbf{3.8e-4} & 0.99 & \textbf{1.7e-4} & \textbf{1.7e-4} & 1.00 & 1.00 \\
5~SEMO & 1.9e-6 & 3.6e-5 & 1.3e-5 & 3.8e-6 & -- & \textbf{1.7e-4} & \textbf{1.7e-4} & 1.00 & \textbf{1.7e-4} & \textbf{0.0078} & \textbf{1.7e-4} & \textbf{0.0103} & 0.0971 & 1.00 \\
6~PPLS/D-C & 1.9e-6 & 1.9e-6 & 1.9e-6 & 1.9e-6 & 1.9e-6 & -- & 0.31 & \textbf{1.7e-4} & \textbf{0.0052} & \textbf{0.0093} & 1.00 & \textbf{1.7e-4} & \textbf{1.7e-4} & \textbf{9.9e-4} \\
7~PMOCO & 6.1e-5 & 1.9e-6 & 1.9e-6 & 1.9e-6 & 1.9e-6 & 0.0153 & -- & \textbf{1.7e-4} & \textbf{1.7e-4} & \textbf{3.3e-4} & \textbf{5.8e-4} & \textbf{1.7e-4} & \textbf{1.7e-4} & \textbf{1.9e-4} \\
\bottomrule
\end{tabular}
}
\caption{$p$-values of the pairwise comparisons on XML-Clu-100 (Table~VII of the paper). Above the diagonal: after Holm's correction, in bold if below 0.05. Below the diagonal: before the correction.}
\label{tab:supp_p_23}
\end{table}

\begin{table}[!t]
\centering
\scriptsize
\setlength{\tabcolsep}{2.2pt}
\begin{tabular}{lrrrrrrrrrr}
\toprule
 & \textbf{1} & \textbf{2} & \textbf{3} & \textbf{4} & \textbf{5} & \textbf{6} & \textbf{7} & \textbf{8} & \textbf{9} & \textbf{10} \\
\midrule
1~Random & -- & \textbf{8.6e-5} & \textbf{8.6e-5} & \textbf{8.6e-5} & \textbf{8.6e-5} & \textbf{8.6e-5} & \textbf{8.6e-5} & \textbf{8.6e-5} & \textbf{8.6e-5} & \textbf{8.6e-5} \\
2~NSGA-II & 1.9e-6 & -- & \textbf{3.4e-4} & \textbf{3.4e-4} & \textbf{8.6e-5} & \textbf{3.2e-4} & \textbf{8.6e-5} & \textbf{8.6e-5} & \textbf{8.6e-5} & \textbf{8.6e-5} \\
3~MOEA/D & 1.9e-6 & 3.1e-5 & -- & 0.42 & \textbf{8.6e-5} & \textbf{0.0186} & \textbf{8.6e-5} & \textbf{8.6e-5} & \textbf{8.6e-5} & \textbf{8.6e-5} \\
4~SMS-EMOA & 1.9e-6 & 3.1e-5 & 0.12 & -- & \textbf{8.6e-5} & 0.27 & \textbf{8.6e-5} & \textbf{8.6e-5} & \textbf{8.6e-5} & \textbf{8.6e-5} \\
5~SEMO & 1.9e-6 & 1.9e-6 & 1.9e-6 & 1.9e-6 & -- & \textbf{8.6e-5} & \textbf{1.4e-4} & 0.42 & \textbf{2.5e-4} & 0.95 \\
6~PPLS/D-C & 1.9e-6 & 2.7e-5 & 0.0023 & 0.0546 & 3.8e-6 & -- & \textbf{8.6e-5} & 0.22 & \textbf{8.6e-5} & 0.0660 \\
7~PMOCO & 1.9e-6 & 1.9e-6 & 1.9e-6 & 1.9e-6 & 9.5e-6 & 3.8e-6 & -- & \textbf{8.6e-5} & 0.95 & \textbf{1.4e-4} \\
8~EMNH & 1.9e-6 & 1.9e-6 & 1.9e-6 & 1.9e-6 & 0.11 & 0.0362 & 1.9e-6 & -- & \textbf{8.6e-5} & \textbf{0.0053} \\
9~CNH & 1.9e-6 & 1.9e-6 & 1.9e-6 & 1.9e-6 & 1.9e-5 & 1.9e-6 & 0.47 & 1.9e-6 & -- & \textbf{8.6e-5} \\
10~WE-CA & 1.9e-6 & 1.9e-6 & 1.9e-6 & 1.9e-6 & 0.90 & 0.0094 & 9.5e-6 & 5.9e-4 & 1.9e-6 & -- \\
\bottomrule
\end{tabular}
\caption{$p$-values of the pairwise comparisons on Gaussian Value-100 (Table~VIII of the paper). Above the diagonal: after Holm's correction, in bold if below 0.05. Below the diagonal: before the correction.}
\label{tab:supp_p_24}
\end{table}

\begin{table}[!t]
\centering
\scriptsize
\setlength{\tabcolsep}{2.2pt}
\begin{tabular}{lrrrrrrrrrr}
\toprule
 & \textbf{1} & \textbf{2} & \textbf{3} & \textbf{4} & \textbf{5} & \textbf{6} & \textbf{7} & \textbf{8} & \textbf{9} & \textbf{10} \\
\midrule
1~Random & -- & \textbf{8.6e-5} & \textbf{8.6e-5} & \textbf{8.6e-5} & \textbf{8.6e-5} & \textbf{8.6e-5} & \textbf{8.6e-5} & \textbf{8.6e-5} & \textbf{8.6e-5} & \textbf{8.6e-5} \\
2~NSGA-II & 1.9e-6 & -- & \textbf{4.3e-4} & \textbf{3.6e-4} & \textbf{8.6e-5} & \textbf{8.6e-5} & \textbf{8.6e-5} & \textbf{8.6e-5} & \textbf{8.6e-5} & \textbf{8.6e-5} \\
3~MOEA/D & 1.9e-6 & 4.8e-5 & -- & \textbf{0.0292} & \textbf{0.0021} & \textbf{0.0041} & \textbf{8.6e-5} & \textbf{8.6e-5} & \textbf{8.6e-5} & \textbf{8.6e-5} \\
4~SMS-EMOA & 1.9e-6 & 3.6e-5 & 0.0073 & -- & \textbf{0.0042} & \textbf{0.0292} & \textbf{8.6e-5} & \textbf{8.6e-5} & \textbf{8.6e-5} & \textbf{8.6e-5} \\
5~SEMO & 1.9e-6 & 1.9e-6 & 2.6e-4 & 7.1e-4 & -- & 0.19 & \textbf{8.6e-5} & \textbf{8.6e-5} & \textbf{8.6e-5} & \textbf{8.6e-5} \\
6~PPLS/D-C & 1.9e-6 & 1.9e-6 & 5.9e-4 & 0.0094 & 0.0973 & -- & \textbf{8.6e-5} & \textbf{8.6e-5} & \textbf{8.6e-5} & \textbf{8.6e-5} \\
7~PMOCO & 1.9e-6 & 1.9e-6 & 1.9e-6 & 1.9e-6 & 1.9e-6 & 1.9e-6 & -- & \textbf{8.6e-5} & \textbf{0.0042} & \textbf{8.6e-5} \\
8~EMNH & 1.9e-6 & 1.9e-6 & 1.9e-6 & 1.9e-6 & 1.9e-6 & 1.9e-6 & 1.9e-6 & -- & \textbf{8.6e-5} & 0.25 \\
9~CNH & 1.9e-6 & 1.9e-6 & 1.9e-6 & 1.9e-6 & 1.9e-6 & 1.9e-6 & 7.1e-4 & 1.9e-6 & -- & \textbf{8.6e-5} \\
10~WE-CA & 1.9e-6 & 1.9e-6 & 1.9e-6 & 1.9e-6 & 1.9e-6 & 1.9e-6 & 1.9e-6 & 0.25 & 1.9e-6 & -- \\
\bottomrule
\end{tabular}
\caption{$p$-values of the pairwise comparisons on Gaussian Weight-100 (Table~VIII of the paper). Above the diagonal: after Holm's correction, in bold if below 0.05. Below the diagonal: before the correction.}
\label{tab:supp_p_25}
\end{table}

\begin{table}[!t]
\centering
\scriptsize
\setlength{\tabcolsep}{2.2pt}
\begin{tabular}{lrrrrrrrrrrrr}
\toprule
 & \textbf{1} & \textbf{2} & \textbf{3} & \textbf{4} & \textbf{5} & \textbf{6} & \textbf{7} & \textbf{8} & \textbf{9} & \textbf{10} & \textbf{11} & \textbf{12} \\
\midrule
1~Random & -- & \textbf{1.3e-4} & \textbf{1.3e-4} & \textbf{1.3e-4} & \textbf{1.3e-4} & \textbf{1.3e-4} & \textbf{1.3e-4} & \textbf{1.3e-4} & \textbf{1.3e-4} & \textbf{1.3e-4} & \textbf{1.3e-4} & \textbf{1.3e-4} \\
2~NSGA-II & 1.9e-6 & -- & \textbf{1.3e-4} & 1.00 & \textbf{1.3e-4} & 1.00 & \textbf{1.3e-4} & \textbf{4.8e-4} & \textbf{1.3e-4} & 1.00 & \textbf{1.3e-4} & \textbf{1.3e-4} \\
3~MOEA/D & 1.9e-6 & 1.9e-6 & -- & \textbf{1.3e-4} & \textbf{1.3e-4} & \textbf{1.3e-4} & \textbf{1.3e-4} & \textbf{1.3e-4} & \textbf{1.3e-4} & \textbf{1.3e-4} & \textbf{1.3e-4} & \textbf{1.3e-4} \\
4~SMS-EMOA & 1.9e-6 & 0.99 & 1.9e-6 & -- & \textbf{1.3e-4} & 1.00 & \textbf{1.3e-4} & \textbf{4.0e-4} & \textbf{1.3e-4} & 1.00 & \textbf{1.3e-4} & \textbf{1.3e-4} \\
5~SEMO & 1.9e-6 & 1.9e-6 & 1.9e-6 & 1.9e-6 & -- & \textbf{1.3e-4} & \textbf{1.3e-4} & 1.00 & \textbf{1.3e-4} & \textbf{1.3e-4} & 0.15 & \textbf{1.3e-4} \\
6~PPLS/D-C & 1.9e-6 & 0.73 & 1.9e-6 & 0.57 & 1.9e-6 & -- & \textbf{1.3e-4} & \textbf{1.3e-4} & \textbf{1.3e-4} & 0.35 & \textbf{1.3e-4} & \textbf{1.3e-4} \\
7~DCAN-G & 1.9e-6 & 1.9e-6 & 9.5e-6 & 1.9e-6 & 1.9e-6 & 1.9e-6 & -- & \textbf{1.3e-4} & \textbf{1.3e-4} & \textbf{1.3e-4} & \textbf{1.3e-4} & 1.00 \\
\bottomrule
\end{tabular}
\caption{$p$-values of the pairwise comparisons on SD2-20$\times$10 (Table~IX of the paper). Above the diagonal: after Holm's correction, in bold if below 0.05. Below the diagonal: before the correction.}
\label{tab:supp_p_26}
\end{table}

\begin{table}[!t]
\centering
\scriptsize
\setlength{\tabcolsep}{2.2pt}
\begin{tabular}{lrrrrrrrrrrrr}
\toprule
 & \textbf{1} & \textbf{2} & \textbf{3} & \textbf{4} & \textbf{5} & \textbf{6} & \textbf{7} & \textbf{8} & \textbf{9} & \textbf{10} & \textbf{11} & \textbf{12} \\
\midrule
1~Random & -- & \textbf{0.0040} & \textbf{0.0040} & \textbf{0.0040} & \textbf{0.0040} & \textbf{0.0040} & 0.50 & 0.27 & 0.72 & 0.23 & \textbf{0.0330} & 0.15 \\
2~NSGA-II & 6.1e-5 & -- & \textbf{0.0410} & \textbf{0.0381} & 1.00 & \textbf{0.0070} & \textbf{0.0040} & \textbf{0.0040} & \textbf{0.0040} & \textbf{0.0040} & \textbf{0.0054} & \textbf{0.0040} \\
3~MOEA/D & 6.1e-5 & 0.0017 & -- & 0.53 & 0.39 & 0.53 & \textbf{0.0040} & \textbf{0.0070} & \textbf{0.0040} & \textbf{0.0095} & 0.0854 & \textbf{0.0124} \\
4~SMS-EMOA & 6.1e-5 & 0.0015 & 0.0479 & -- & 1.00 & \textbf{0.0095} & \textbf{0.0040} & \textbf{0.0040} & \textbf{0.0040} & \textbf{0.0040} & \textbf{0.0054} & \textbf{0.0054} \\
5~SEMO & 6.1e-5 & 0.63 & 0.0302 & 0.25 & -- & 0.0854 & \textbf{0.0040} & \textbf{0.0040} & \textbf{0.0040} & \textbf{0.0054} & \textbf{0.0463} & \textbf{0.0054} \\
6~PPLS/D-C & 6.1e-5 & 1.8e-4 & 0.0479 & 3.1e-4 & 0.0043 & -- & \textbf{0.0040} & \textbf{0.0040} & \textbf{0.0040} & \textbf{0.0054} & 0.0551 & \textbf{0.0070} \\
7~DCAN-G & 0.0419 & 6.1e-5 & 6.1e-5 & 6.1e-5 & 6.1e-5 & 6.1e-5 & -- & 0.32 & 1.00 & \textbf{0.0085} & \textbf{0.0205} & \textbf{0.0085} \\
8~HYPER-G & 0.0166 & 6.1e-5 & 1.8e-4 & 6.1e-5 & 6.1e-5 & 6.1e-5 & 0.0215 & -- & 1.00 & 0.53 & \textbf{0.0330} & 0.37 \\
9~WI-DAN-G & 0.0906 & 6.1e-5 & 6.1e-5 & 6.1e-5 & 6.1e-5 & 6.1e-5 & 0.79 & 0.22 & -- & 0.0537 & \textbf{0.0085} & \textbf{0.0085} \\
10~DCAN-S & 0.0134 & 6.1e-5 & 3.1e-4 & 6.1e-5 & 1.2e-4 & 1.2e-4 & 2.4e-4 & 0.0479 & 0.0024 & -- & 1.00 & 1.00 \\
11~HYPER-S & 0.0012 & 1.2e-4 & 0.0043 & 1.2e-4 & 0.0020 & 0.0026 & 7.3e-4 & 0.0012 & 2.4e-4 & 0.15 & -- & 1.00 \\
12~WI-DAN-S & 0.0085 & 6.1e-5 & 4.3e-4 & 1.2e-4 & 1.2e-4 & 1.8e-4 & 2.4e-4 & 0.0266 & 2.4e-4 & 0.89 & 0.17 & -- \\
\bottomrule
\end{tabular}
\caption{$p$-values of the pairwise comparisons on Brandimarte (Table~IX of the paper). Above the diagonal: after Holm's correction, in bold if below 0.05. Below the diagonal: before the correction.}
\label{tab:supp_p_27}
\end{table}

\clearpage
\bibliographystyle{IEEEtran}
\bibliography{reference}

%% file: content.tex
\section{Introduction}

\IEEEPARstart{M}{ulti-objective} combinatorial optimisation problems (MOCOPs) are a class of optimisation problems in which decision variables are discrete in a finite search space, requiring the simultaneous optimisation of multiple conflicting objectives \cite{ehrgott2005multicriteria}. MOCOPs arise in many fields, such as software engineering~\cite{chen2023weights}, cloud computing~\cite{zhu2016evolutionary}, aerospace~\cite{jia2026self}, prompt engineering~\cite{resendiz2025mopo}, and machine learning~\cite{lu2023neural, jiao2023survey, wang2024mednas}. 

Unlike single-objective combinatorial optimisation problems, where the goal is to identify a single optimal solution, in MOCOPs the aim is to find a set of Pareto optimal solutions that represent the best possible trade-offs among conflicting objectives. However, it is in general computationally intractable to find all the exact Pareto optimal solutions for a MOCOP. As a result, heuristic methods that approximate the Pareto front have become the predominant approach for solving MOCOPs in practice. 

Traditional search-based heuristics, particularly multi-objective evolutionary algorithms (MOEAs) and local search methods, are widely adopted for solving MOCOPs. Population-based MOEAs remain mainstream, while recent empirical studies have shown that local search heuristics can be competitive and even outperform MOEAs on certain MOCOPs~\cite{li2024empirical,phan2023pareto}. Although these two paradigms differ in their search behaviours, both rely on exploration of the search space through iterative updates and replacements of candidate solutions. Therefore, these methods have a relatively interpretable and transparent optimisation process by using explicit (neighbourhood) moves, operators, and selection mechanisms. Notably, search-based heuristics do not require training on problem-specific data and can be applied to various MOCOPs.

In recent years, neural combinatorial optimisation (NCO), an emerging learning-based paradigm~\cite{bengio2021machine}, has received increasing attention due to its strong performance on MOCOPs~\cite{chen2023neural, chen2023efficient, chen2025rethinking, fan2024conditional, lin2022pareto, fan2025preference}. 
Unlike traditional heuristics, NCO aims to automatically learn heuristics without manually designed rules~\cite{mazyavkina2021reinforcement}. 
An NCO model, once trained, can solve multiple instances in parallel on GPUs with fast inference~\cite{i2024applicability}.
Early NCO methods~\cite{bello2016neural}, such as the Pointer Network~\cite{vinyals2015pointer}, relied on LSTMs to sequentially construct solutions for single-objective problems. These ideas were later extended to MOCOPs~\cite{li2020deep, wu2019modrl, zhang2021modrl, zhang2022meta}. With the success of the Transformer architecture~\cite{vaswani2017attention} in natural language processing, Transformer-based models have become increasingly prevalent in neural multi-objective combinatorial optimisation~\cite{lin2022pareto, wang2023multiobjective, chen2025rethinking}. Currently, the predominant NCO approach for MOCOPs is the constructive paradigm~\cite{ye2025solving}, in which a learned policy builds solutions incrementally~\cite{lin2022pareto, wang2023multiobjective, chen2023neural, chen2025rethinking, fan2024conditional}.

NCO and traditional general-purpose heuristics (MOEAs and local search methods) represent two major approaches to tackling MOCOPs. NCO is a new paradigm that has attracted significant attention, 
whereas traditional heuristics have long been the go-to solution for complex multi-objective problems. This naturally raises the following question: 
\begin{itemize}
    \item How do NCO methods compare with traditional heuristics in terms of solution quality for MOCOPs?
\end{itemize}

Despite the rapid development of NCO research, most  comprehensive comparative studies have focussed on single-objective problems (e.g., in~\cite{liu2023good, i2024applicability, garmendia2022neural}). 
To our knowledge, these studies consider only permutation problems, and their baselines include specialised solvers that reach or nearly reach the optimum, which are usually not available for MOCOPs.
In the literature of multi-objective NCO~\cite{li2020deep, zhang2021modrl, lin2022pareto, chen2023neural, fan2024conditional, chen2025rethinking}, some comparisons between NCO and MOEAs have been conducted to validate the performance of the proposed NCO methods. However, these studies usually benchmark against ``classical'' MOEAs, such as NSGA-II~\cite{deb2002fast} and MOEA/D~\cite{zhang2007moead}, which have been shown to underperform on MOCOPs \cite{jaszkiewicz2004computational,phan2023pareto,li2024empirical}. Indeed, MOCOPs differ fundamentally from continuous problems \cite{li2025combinatorial,Li2023}. MOEAs that are widely and successfully applied to continuous problems can be readily outperformed by simple local search heuristics (e.g., SEMO~\cite{laumanns2004running}) when applied to MOCOPs \cite{phan2023pareto,li2024empirical}.

Generalisation is another important but underexplored issue. NCO methods are trained on randomly generated problem instances and evaluated either on the same distribution or on few public benchmark instances~\cite{reinelt1991tsplib}. This raises concerns about their robustness under distribution shift. Studies have shown that NCO performance can degrade under out-of-distribution settings for single-objective problems~\cite{joshi2022learning,wang2025distance}. However, such generalisation studies are lacking in the context of multi-objective NCO. In particular, one may be curious how the generalisation ability of NCO compares with general-purpose traditional heuristics, which are typically distribution-agnostic and applicable across different benchmark instance distributions.

These gaps further break down the previous question into three more specific ones:
\begin{itemize}
    \item \textit{In-distribution performance}: How do NCO methods compare with traditional heuristics on problem instances whose sizes and distributions are the same as the training data?
    \item \textit{Cross-size generalisation}: How do NCO methods generalise to problem instances larger than the training data, compared with traditional heuristics?
    \item \textit{Cross-distribution generalisation}: How robust are NCO methods when evaluated on problem instances from different distributions, compared with traditional heuristics?
\end{itemize}

In this paper, we attempt to answer these questions through a comprehensive comparison between state-of-the-art neural heuristics and traditional heuristics for MOCOPs. 
We consider five representative traditional search heuristics (NSGA-II~\cite{deb2002fast}, MOEA/D~\cite{zhang2007moead}, SMS-EMOA~\cite{Beume2007}, PPLS/D-C~\cite{shi2022improving} and SEMO~\cite{laumanns2004running}) and four NCO heuristics (PMOCO~\cite{lin2022pareto}, CNH~\cite{fan2024conditional}, WE-CA~\cite{chen2025rethinking} and EMNH~\cite{chen2023efficient}). The reasons for considering them will be detailed in Section III.
In addition, random sampling is included as a baseline for reference. 
These methods are evaluated on three well-known MOCOPs that are widely used in NCO: the multi-objective 0/1 knapsack problem (MOKP)~\cite{ulungu1994multi}, the multi-objective travelling salesman problem (MOTSP)~\cite{ribeiro2002study}, and the multi-objective capacitated vehicle routing problem (MOCVRP)~\cite{lacomme2006genetic}. 
We also consider the multi-objective flexible job shop scheduling problem (MO-FJSP)~\cite{dauzere2024flexible}, on which the five search heuristics are compared with three NCO heuristics designed for this problem (DCAN, HYPER and WI-DAN)~\cite{smit2026neural}.

The rest of the paper is organised as follows. Section II gives the preliminaries. Section III reviews the traditional and neural heuristics investigated. Section IV describes the experimental design. Sections V–VII present the results, and Sections VIII and IX summarise and conclude the paper. The supplementary material (Sections S1–S11) gives further analyses and results.

\section{Preliminary}

Formally, a minimisation MOCOP with $n$ decision variables and $m$ objective functions can be stated as follows:
\begin{equation}
\min_{\mathbf{x} \in \Omega} \;\; \mathbf{f}(\mathbf{x}) = (f_1(\mathbf{x}), \dots, f_m(\mathbf{x})),
\end{equation}
where $\mathbf{x}$ denotes a solution vector in a discrete, finite decision space $\Omega$, and $\mathbf{f}: \Omega \to \mathbb{R}^m$ maps $\mathbf{x}$ to an objective vector $\mathbf{z} = (z_1, \dots, z_m)$. The image of the decision space under $\mathbf{f}$ constitutes the objective space $Z \subseteq \mathbb{R}^m$, which can be defined as follows:
\begin{equation}
Z = \{\mathbf{z} \in \mathbb{R}^m \mid \mathbf{z} = \mathbf{f}(\mathbf{x}),\ \mathbf{x} \in \Omega\}.
\end{equation}

The structure of $\Omega$ depends on the problem encoding. For binary-encoded MOCOPs, such as MOKP, the decision space is defined as $\Omega \subseteq \{0,1\}^n$. For permutation-encoded MOCOPs, such as MOTSP, the decision space 
$\Omega$ consists of all permutations of $n$ elements. 

Given two objective vectors $\mathbf{z}, \mathbf{z}' \in Z$, $\mathbf{z}$ is said to \textit{Pareto dominate} $\mathbf{z}'$ (denoted as $\mathbf{z} \prec \mathbf{z}'$) if and only if $z_i \leq z'_i$ for all $i \in \{1, \dots, m\}$ and $z_j < z'_j$ for at least one objective $j$. A solution $\mathbf{x}^* \in \Omega$ is \textit{Pareto optimal} if there exists no $\mathbf{x} \in \Omega$ such that $\mathbf{f}(\mathbf{x}) \prec \mathbf{f}(\mathbf{x}^*)$. The set of all such solutions can be stated as the \textit{Pareto Set} (PS). The image of the PS in the objective space is defined as the \textit{Pareto Front} (PF). As identifying the exact PF is generally NP-hard for MOCOPs \cite{figueira2017easy}, the goal of heuristic methods is to approximate the PF with a set of well-distributed and non-dominated solutions.

\section{Methods for MOCOPs}
In this section, we review existing traditional and neural heuristics for MOCOPs, and introduce the optimisation algorithms to be investigated in this work. For both, we first provide a brief historical overview, and then describe the algorithms.

\vspace{-2mm}

\subsection{Traditional Search Heuristics for MOCOPs}

The development of MOEAs for combinatorial optimisation began in 1996, when Murata et al. proposed one of the first MOEAs for a scheduling problem~\cite{murata1996multi}. 
Developed initially by Ishibuchi and Murata, and later by Jaszkiewicz, multi-objective genetic local search (MOGLS)~\cite{ishibuchi1998multi,jaszkiewicz2002genetic,jaszkiewicz2002performance} combines an evolutionary framework with local search.
Since the early 2000s, MOEAs have gradually developed into three classes: dominance-based, indicator-based, and decomposition-based methods~\cite{trivedi2016survey,li2024survey}. 
Dominance-based methods~\cite{Zitzler1999,deb2002fast,deb2014evolutionary,yang2013grid} compare solutions using the Pareto dominance relation -- it is conceptually simple and requires no domain-specific knowledge. 
Indicator-based methods~\cite{zitzler2004indicator,bader2011hype,Beume2007} assign fitness through a performance indicator, such as hypervolume~\cite{Zitzler1999}, which captures convergence and diversity simultaneously. 
Decomposition-based methods, represented by MOEA/D~\cite{zhang2007moead,li2009multiobjective,cheng2016reference}, decompose a multi-objective problem into a set of scalarised subproblems and optimise them collaboratively. This extends the earlier scalarisation idea in MOGLS. It scales well to many-objective problems and is naturally suited to parallelisation. 
More recent work on combinatorial optimisation has mostly built on the NSGA-II~\cite{deb2002fast} and MOEA/D~\cite{zhang2007moead} frameworks, with new problem-specific components, such as tailored encodings and variation operators, for particular problems~\cite{jozefowiez2008multi,yuan2015multiobjective}.

Similar to the development of MOEAs, the earliest local search research on MOCOPs dates back to the mid-1990s, when simulated annealing and tabu search were adapted to the multi-objective setting by optimising the scalarised single objectives~\cite{serafini1994sa, czyzak1998psa, ulungu1999mosa}. 
In 2004, Pareto Local Search (PLS) was proposed by \cite{paquete2004pls,angel2004dynasearch}. Unlike scalarisation methods, PLS uses the Pareto dominance relation to maintain and explore an archive of non-dominated solutions. It has become a representative framework for multi-objective LS.
Since PLS is sensitive to the quality of the initial archive and suffers from slow convergence and poor anytime behaviour~\cite{dubois2012pareto,lust2010twophase,dubois2015anytime,kang2024new}, subsequent research proceeded along two main directions. 
The first uses a two-phase approach: firstly, employing an effective scalarisation approach to generate a set of high-quality initial solutions, and secondly, applying PLS to spread them across the Pareto front~\cite{lust2010twophase, duboislacoste2011tppls}.
The second tries to make PLS itself better, for example, by improving its anytime performance~\cite{dubois2015anytime} or by using parallelisation and decomposition~\cite{shi2020pplsd}. Among these, PPLS/D-C~\cite{shi2022improving} is recently considered a state-of-the-art method and is commonly adopted as a baseline in experiments of NCO literature to evaluate the performance of the proposed neural method.
In addition, a recent study~\cite{liang2026random} suggests that the systematic exploration of PLS may be the reason for its slow performance, via comparing with a simple randomised-exploration local search.

\subsubsection{Search-based Heuristics Investigated}
We consider representative algorithms from each of two groups of search methods for MOCOPs: MOEAs and local search methods. For MOEAs, NSGA-II~\cite{deb2002fast}, MOEA/D~\cite{zhang2007moead} and SMS-EMOA~\cite{Beume2007} are considered, representing Pareto-based, decomposition-based and indicator-based approaches, respectively. 
They are applied to various MOCOPs and often considered as baselines for NCO~\cite{zhang2023drlmotsp}. Notably, MOEA/D's decomposition scheme has inspired many neural MOCO methods~\cite{lin2022pareto}.
For local search, SEMO~\cite{laumanns2004running} and PPLS/D-C~\cite{shi2022improving} are included. SEMO is one of the simplest randomised local search algorithms and has been shown to achieve competitive performance on a range of MOCOPs~\cite{li2024empirical,liang2026random}.
PPLS/D-C is a state-of-the-art systematic local search method that is also frequently used as a baseline in neural MOCO studies~\cite{chen2023neural}.
The algorithms are briefly described below.

\begin{itemize}
\item \textbf{NSGA-II}~\cite{deb2002fast} adopts non-dominated sorting and crowding distance to select solutions. Specifically, solutions are partitioned into non-dominated fronts, where a lower front rank indicates better Pareto dominance. For solutions within the same front, a larger crowding distance is preferred to maintain diversity.
\item \textbf{MOEA/D}~\cite{zhang2007moead} decomposes an MOCOP into multiple scalarised subproblems, each defined by a weight vector via an aggregation function. Neighbouring subproblems collaborate by sharing and recombining solutions within the neighbourhood.
\item \textbf{SMS-EMOA}~\cite{Beume2007} uses non-dominated sorting and the hypervolume indicator to select solutions. At each generation, one offspring is generated, and the solution that contributes the least hypervolume to the worst-ranked front is removed.
\item \textbf{SEMO}~\cite{laumanns2004running} maintains an archive of non-dominated solutions. At each iteration, one solution is selected at random to perform one randomised neighbourhood exploration.
\item \textbf{PPLS/D-C}~\cite{shi2022improving} decomposes the objective space into subregions, each maintaining a non-dominated archive that is searched in parallel by a Pareto local search process. New archived solutions are shared between neighbouring subregions.
\end{itemize}

It is worth mentioning that the final population of the three MOEAs does not necessarily reflect their overall search capability, as it may miss non-dominated solutions generated during the search, and may contain inferior solutions that are dominated by them~\cite{Li2024a,Tanabe2017,li2019quality}.
To enable a fair comparison, we employ an external archive to record all non-dominated solutions generated during the search for the three MOEAs. Thus, each search heuristic is evaluated by its archive at termination.

\vspace{-2mm}

\subsection{Neural Heuristics for MOCOPs}
\subsubsection{Brief History}
Learning-based NCO emerged in the mid-2010s in the context of single-objective combinatorial optimisation problems. An early representative is the Pointer Network~\cite{vinyals2015pointer}, an LSTM-based sequence-to-sequence model that learns to construct solutions sequentially.
Subsequently, reinforcement learning was introduced to effectively train such models without requiring expensive supervised labels~\cite{bello2016neural}. A milestone in NCO is the attention model (AM)~\cite{kool2018attention}, which replaced the LSTM backbone with a Transformer-based encoder-decoder architecture~\cite{vaswani2017attention}, significantly improving solution quality on routing problems. Following this, the policy optimisation with multiple optima (POMO)~\cite{kwon2020pomo} further exploits problem symmetries to condition the decoding process on multiple starting nodes, which enables a single policy to capture multiple optima. These single-objective neural constructive methods pave the way for subsequent neural multi-objective combinatorial optimisation.

Neural multi-objective combinatorial optimisation methods are primarily based on decomposition~\cite{zhang2007moead}. Conditioned on decomposed weight vectors, single or multiple policy networks are then trained to solve corresponding subproblems.

Early neural heuristics for MOCOPs employ a multi-model approach, in which separate policy networks are trained or fine-tuned for each subproblem. DRL-MOA~\cite{li2020deep} introduces a neighbourhood-based transfer strategy, initialising each submodel from a previously trained neighbouring one to exploit the similarity between adjacent decomposed subproblems. Subsequently, MODRL/D-AM~\cite{wu2019modrl} and MODRL/D-EL~\cite{zhang2021modrl} incorporate attention-based networks and evolutionary learning, respectively. More recently, by leveraging meta-learning, MDRL~\cite{zhang2022meta} and EMNH~\cite{chen2023efficient} train a meta model that can be fine-tuned in a small number of gradient steps to each scalarised subproblem.

In contrast, single-model approaches train a single policy network to approximate the entire Pareto front. PMOCO~\cite{lin2022pareto} introduces a hypernetwork conditioned on weight vectors to assign parameters to the decoder, while CNH~\cite{fan2024conditional} and WE-CA~\cite{chen2025rethinking} encode weight vectors directly into the problem representations. Notably, CNH can solve the same problem of varying sizes without retraining. NHDE~\cite{chen2023neural} introduces an indicator-enhanced objective to improve the solution diversity. More recently, POCCO~\cite{fan2025preference} proposes a plug-and-play framework for adaptive selection of model structures for subproblems.

\subsubsection{Neural Heuristics Investigated}

In this study, we consider four representative neural heuristics for MOCOPs. They include three single-model approaches, PMOCO~\cite{lin2022pareto}, CNH~\cite{fan2024conditional}, and WE-CA~\cite{chen2025rethinking}. PMOCO is a representative single-model approach that handles multiple preferences (i.e., weight vectors) through transfer learning with a hypernetwork \cite{ha2017hypernetworks}. 
CNH and WE-CA are currently considered state-of-the-art methods and have shown superior performance on various MOCOPs~\cite{fan2025preference, fan2024conditional,chen2025rethinking}.
In addition, EMNH~\cite{chen2023efficient} is considered as a representative multi-model approach. 

\begin{itemize}
\item \textbf{PMOCO} \cite{lin2022pareto} employs a preference-agnostic encoder to extract problem features, while a hypernetwork (i.e., a multilayer perceptron) generates decoder parameters conditioned on the preference vector.

\item \textbf{CNH}~\cite{fan2024conditional} treats the preference as a virtual node, and processes the preferences with nodes using self-attention and cross-attention mechanisms. It incorporates a size-aware decoder that explicitly embeds problem sizes, and is originally trained on instances of varying sizes.

\item \textbf{WE-CA}~\cite{chen2025rethinking} directly embeds weight vectors in the encoder through a conditional attention mechanism. It jointly updates both weight embeddings and node embeddings through a feature-wise affine transformation~\cite{perez2018film}, enabling more direct interaction between weight and instance information throughout the encoding process.

\item \textbf{EMNH}~\cite{chen2023efficient} adopts a meta-learning framework~\cite{zhang2022meta}. The method first trains a meta-model $\theta_{\text{meta}}$ that serves as an initialisation for all subproblems, then fine-tunes $\theta_{\text{meta}}$ into $N$ specialised sub-models $\{\theta_1, \ldots, \theta_N\}$, each corresponding to a specific weight vector.
\end{itemize}

The above four methods are designed for the routing and knapsack problems.
On MO-FJSP, we consider three NCO methods~\cite{smit2026neural}, i.e., DCAN, HYPER and WI-DAN.
They build on the dual attention network (DAN)~\cite{wang2024flexible}, an NCO method for the single-objective flexible job shop scheduling problem.
At each step, DAN chooses an operation and its machine, and the operation is added to the end of that machine's schedule.
The three multi-objective adaptations differ in where DAN is conditioned on the preference vector.
\begin{itemize}
    \item \textbf{DCAN}~\cite{smit2026neural} adds the preference vector as an additional node in the dual attention modules, so that the operation and machine features depend on the preference.
    \item \textbf{HYPER}~\cite{smit2026neural} adopts a hypernetwork, as in PMOCO~\cite{lin2022pareto}, to generate the parameters of the decision network from the preference vector.
    \item \textbf{WI-DAN}~\cite{smit2026neural} appends the preference vector to the input features of each operation and each machine.
\end{itemize}

All models are trained on randomly generated instances, following the practice in their original settings~\cite{lin2022pareto, fan2024conditional, chen2025rethinking, chen2023efficient, smit2026neural}, except that CNH is trained at a fixed size, like PMOCO, WE-CA and EMNH (detailed in Section~IV-C).
To make a fair comparison, each NCO method is evaluated by all the non-dominated solutions that it generates for all its preferences.

\section{Experimental Design}
In the previous section, we introduced the traditional heuristics and NCO methods considered. 
This section presents the research questions of this study, followed by a description of the problems considered and specific experimental settings. 

\vspace{-2mm}

\subsection{Research Questions}
This study investigates the following research questions:
\begin{itemize}
    \item \textit{RQ1: How do NCO methods compare with traditional heuristics on \textbf{in-distribution} problems?} 
\end{itemize}
This question aims to compare the solution quality of NCO methods with that of traditional heuristics for MOCOPs where NCO is trained and tested on problem instances with the same distribution. 

\begin{itemize}
    \item \textit{RQ2: How do NCO methods compare with traditional heuristics on \textbf{cross-size} problems?}
\end{itemize}
This question aims to evaluate the cross-size generalisation of NCO methods by comparing their solution quality with that of traditional heuristics, where NCO is trained on small instances but tested on larger ones.

\begin{itemize}
    \item \textit{RQ3: How do NCO methods compare with traditional heuristics on \textbf{cross-distribution} problems?}
\end{itemize}
This question aims to evaluate the cross-distribution generalisation of NCO methods by comparing their solution quality with that of search heuristics, where NCO is trained and tested on instances of the same size but from different distributions.

\vspace{-2mm}

\subsection{Optimisation Problems Considered}\label{MOCOPs}

We consider three multi-objective combinatorial optimisation problems, namely multi-objective 0/1-knapsack problem (MOKP)~\cite{bazgan2009solving}, multi-objective travelling salesman problem (MOTSP)~\cite{lust2010multiobjective}, and multi-objective capacitated vehicle routing problem (MOCVRP)~\cite{lacomme2006genetic}, which are the standard benchmarks used by most existing NCO methods~\cite{li2020deep,lin2022pareto,chen2025rethinking,fan2025preference,chen2023efficient,fan2024conditional,wu2019modrl,zhang2022meta} and thus enable a fair and direct comparison with prior work~\cite{lin2022pareto,chen2023efficient,chen2025rethinking,fan2024conditional}.
We also consider the multi-objective flexible job shop scheduling problem (MO-FJSP)~\cite{dauzere2024flexible}, which combines operation sequencing with machine assignment.

\subsubsection{Multi-Objective 0/1-Knapsack Problem (MOKP)}

The multi-objective 0/1-knapsack problem~\cite{ulungu1994multi} is a classical constrained MOCOP. The aim is to select a subset of items to maximise multiple objective values subject to a capacity constraint. Formally, given $n$ items, each with a weight and $m$ objective values, the problem can be defined as follows:
\begin{equation}
\begin{aligned}
    \max\; f_j(\mathbf{x}) = &\sum_{i=1}^{n} v_{ij} x_i, \quad j = 1, \ldots, m \\
    \text{subject to} \quad &\sum_{i=1}^{n} w_i x_i \leq c, \\
    \mathbf{x} = &(x_1, x_2, \ldots, x_n) \in \{0,1\}^n,
    \label{eq:mokp}
\end{aligned}
\end{equation}
where $v_{ij}$ denotes the value of item $i$ for objective $j$, $w_i$ denotes the weight of item $i$, and $c$ is the knapsack capacity. 
In our experiments, we consider the bi-objective case. 
For in-distribution evaluation, we consider two test sets with $n =100/200$, where item weights and values are uniformly sampled from $[0,1]$ and the capacity is $c = 25$, with which the NCO models are trained, following the practice in~\cite{lin2022pareto}. 
For cross-size generalisation, we consider three uniformly distributed test sets with $n=150/200/500$, and set $c = \frac{n}{4}$, matching the constraint tightness in training at $n = 100$.
For cross-distribution generalisation, we keep the problem size fixed ($n=100$) and draw item weights or values from a Gaussian instead of a uniform distribution. Although distribution shift is a recognised generalisation concern in NCO~\cite{manchanda2022generalization,i2024applicability}, prior work has largely focused on spatial distributions in routing problems rather than weight--value distributions in the knapsack~\cite{fan2024conditional,chen2025rethinking}. Here, we use two variants, Gaussian weights with uniform values and the reverse, to isolate the effect of shifting weights and values, given their asymmetric roles in the MOKP. Each test set has 20 instances.

\subsubsection{Multi-Objective Travelling Salesman Problem (MOTSP)}

The travelling salesman problem~\cite{ribeiro2002study} is a well-known permutation-based combinatorial optimisation problem, in which the aim is to find a minimum-cost Hamiltonian cycle that visits each city exactly once and returns to the starting node. In $m$-objective TSP, the aim is to simultaneously minimise $m$ travel costs over a complete route. Formally, given $n$ cities and $m$ objective values, the problem can be defined as follows:
\begin{equation}
\begin{aligned}
    \min\;  &  f_j(\mathbf{x}) =  C_{x_n, x_1}^j + \sum_{i=1}^{n-1} C_{x_i, x_{i+1}}^j, \quad j = 1, \ldots, m \\
            & \text{subject to}  \quad \mathbf{x} = (x_1, x_2, \ldots, x_n) \in S_n,
    \label{eq:motsp}
\end{aligned}
\end{equation}
where $x_i \in \{1, 2, \ldots, n\}$ denotes the index of the city visited at position $i$ of the tour, $C_{x_i, x_k}^j$ represents the travel cost between cities $x_i$ and $x_k$ for objective $j$, and $S_n$ is the set of all permutations of $\{1, 2, \ldots, n\}$. We focus on the 2D Euclidean bi-objective TSP, where each city is associated with two pairs of two-dimensional coordinates and costs are computed using Euclidean distances, following the standard setting adopted by neural heuristics~\cite{bello2016neural, kwon2020pomo, lin2022pareto}. 
For in-distribution evaluation, we consider two test sets with $n =50/100$, where all cities are uniformly sampled from $[0,1]^{2\times2}$. 
For cross-size generalisation, we consider three uniformly distributed test sets with $n = 150/200/500$. 
For cross-distribution generalisation, we consider two test sets of $n = 100$, i.e., Kro-100, based on the kro instances of TSPLIB~\cite{reinelt1991tsplib}, and Clu-100, with clustered cities as in~\cite{lust2010twophase}. Each test set has 20 instances.

\subsubsection{Multi-Objective Capacitated Vehicle Routing Problem (MOCVRP)}
\label{cvrp}

The capacitated vehicle routing problem (CVRP) extends the TSP by assigning each customer a demand and the vehicle a fixed capacity~\cite{golden2008vehicle}. Let $L=(V,E,C)$ be a network with node set $V=\{v_0,v_1,\ldots,v_n\}$, depot $v_0$, and symmetric cost matrix $C=(c_{ij})$ with $c_{ij}\ge 0$. Each customer $v_i$ has demand $q_i>0$ (with $q_0=0$), and a vehicle of capacity $Q$ serves all customers. A feasible solution partitions the customers into routes $\mathcal{R}=\{\mathcal{R}_1,\ldots,\mathcal{R}_R\}$, each beginning and ending at the depot, such that every customer is visited exactly once and no route's total demand exceeds $Q$. The bi-objective CVRP minimises the objective vector $\mathbf{f}=(f_1,f_2)$, comprising the total travel cost $f_1$ and the makespan $f_2$ (the cost of the longest route)~\cite{lacomme2006genetic}.
Following~\cite{kwon2020pomo}, edge costs are Euclidean distances and the capacity and demands are normalised so that $\hat{Q}=1$ and $\hat{q}_i=q_i/Q$. 
For in-distribution evaluation, we use two test sets of $n=50/100$, with coordinates drawn uniformly from $[0,1]^2$ and demands drawn uniformly from $\{1,\ldots,9\}$, matching the training distribution~\cite{lin2022pareto,chen2023efficient,fan2024conditional,chen2025rethinking}. Cross-size generalisation is assessed on three larger test sets ($n=150/200/500$) from the same distribution, and cross-distribution generalisation on two test sets of size $n = 100$, i.e., XML-Rand-100 and XML-Clu-100, taken from the XML100 dataset of CVRPLIB~\cite{queiroga2022}. Each test set has 20 instances.

\subsubsection{Multi-Objective Flexible Job Shop Scheduling Problem (MO-FJSP)}
\label{fjsp}
The flexible job shop scheduling problem (FJSP) extends the job shop scheduling problem by allowing each operation to be processed on one of several machines~\cite{dauzere2024flexible}. Given a set of jobs and machines, each job $J_i$ consists of a sequence of operations $O_{i1}, O_{i2}, \ldots$, which must be processed in this order. Each operation $O_{ij}$ is processed without interruption on one of its compatible machines, with a processing time that depends on the machine, and each machine processes at most one operation at a time. A solution $\mathbf{x}$ is a schedule, which assigns each operation to a compatible machine and orders the operations on each machine. The bi-objective FJSP minimises the makespan $f_1$, i.e., the completion time of the last operation, and the total cost $f_2$~\cite{smit2026neural}:
\[
    f_2(\mathbf{x}) = \sum_{i,j} \bigl(p_{\max} - p_{ij}(\mathbf{x})\bigr),
\]
where the sum is over all operations, $p_{ij}(\mathbf{x})$ is the processing time of $O_{ij}$ on its assigned machine, and $p_{\max}$ is the largest processing time in the instance. A shorter processing time thus means a higher cost, so the two objectives conflict.
Following~\cite{smit2026neural}, we use the synthetic instances of~\cite{song2023flexible}, denoted by SD1; e.g., SD1-10$\times$5 is the test set with 10 jobs and 5 machines. For in-distribution evaluation, we consider SD1-10$\times$5 and SD1-20$\times$10. Cross-size generalisation is evaluated on SD1-30$\times$10 and SD1-40$\times$10. For cross-distribution generalisation, we consider SD2-20$\times$10~\cite{wang2024flexible}, which has a different distribution of processing times, and the public Brandimarte benchmark~\cite{brandimarte1993routing}. Each test set has 20 instances, except the Brandimarte benchmark, which has 15 instances.

\vspace{-2mm}

\subsection{Algorithm Configurations}

The run times of the NCO methods are measured on one NVIDIA A100 GPU, and those of the search heuristics on one core of an Intel Xeon Platinum 8360Y CPU.

\subsubsection{For Traditional Heuristics}

Unless otherwise stated, parameter settings follow those reported in the original papers~\cite{deb2002fast,zhang2007moead,Beume2007,laumanns2004running,shi2022improving}.
The three MOEAs adopt a population size of $100$. MOEA/D employs the Tchebycheff scalarisation function~\cite{zhang2007moead}. PPLS/D-C is executed with $L=20$ parallel threads~\cite{shi2022improving}. 
Each run of the search heuristics, including random sampling, stops after $10^7$ function evaluations~\cite{li2024empirical,ren2026not,tang2026scalability}.

For each combinatorial problem, common search operators of MOEAs are adopted~\cite{li2024empirical,liang2026random,vidal2022hybrid}. 
For MOKP, the three MOEAs employ uniform crossover and two-bit flip mutation~\cite{eiben2015introduction}, both with a rate of 1.0.
Although MOTSP and MOCVRP are both permutation-based problems, their solution representations differ. 
MOTSP adopts an order-based permutation representation, for which order crossover and 2-opt mutation (i.e., exchanging two edges in the tour)~\cite{eiben2015introduction} are employed.
For MOCVRP, solutions are encoded using a depot-free permutation of all customers and decoded into feasible routes via a split procedure~\cite{prins2004simple}. Recombination is performed using order crossover and 2-opt mutation~\cite{prins2004simple,baker2003genetic}. 
For both MOTSP and MOCVRP, the crossover rate is set to $1.0$ and the mutation rate is set to $0.05$, following common settings in permutation-based problems \cite{li2024empirical}.
For MO-FJSP, solutions are encoded using a machine-selection vector and an operation-sequence vector~\cite{zhang2011effective}, and decoded into feasible schedules via active decoding~\cite{yuan2015multiobjective}. Recombination is performed using uniform crossover on the former and the precedence preserving order-based crossover (POX)~\cite{zhang2011effective} on the latter, followed by a machine reassignment and an insertion mutation~\cite{yuan2015multiobjective}. The crossover and mutation rates are set to $1.0$.

Considering the two local search heuristics SEMO and PPLS/D-C, for MOKP we use two-bit flip as flipping a single bit usually leads to either improvement or deterioration across all objectives, hence not a suitable operator \cite{li2024empirical,tang2026scalability}. For MOTSP, the 2-opt operator is employed. 
For MOCVRP, five neighbourhood operators are uniformly randomly employed: intra-route 2-opt, intra-route cross, inter-route Or-opt, inter-route 2-opt, and inter-route relocate~\cite{braysy2005vehicle}.
Regarding constraint handling for MOCVRP, the three MOEAs always generate feasible solutions, since the split procedure never lets a route exceed the capacity~\cite{prins2004simple}, while the two local search methods use a penalty-based strategy to handle capacity violations~\cite{gendreau1994tabu,vidal2012hybrid,vidal2022hybrid}. 
Concretely, let $v = \sum_{r=1}^{R} \max\!\left(0,\, \sum_{v_i \in \mathcal{R}_r} \hat{q_i} - \hat{Q}\right)$ denote the total amount by which the route demands exceed the vehicle capacity $\hat{Q}$. If $v>0$, the two objectives are then penalised as $f_1 \leftarrow f_1 + \omega v$ and $f_2 \leftarrow f_2 + \omega v$, where $\omega$ is a penalty coefficient adapted during the search, as in hybrid genetic search (HGS)~\cite{vidal2022hybrid}. For MO-FJSP, machine reassignment and insertion are employed, with insertion restricted to critical operations, i.e., those on a longest path of the schedule~\cite{yuan2015multiobjective}.

\subsubsection{For Neural Heuristics}
Unless otherwise stated, we adhere to the specific training protocols used in the original papers~\cite{lin2022pareto, fan2024conditional, chen2023efficient, chen2025rethinking,smit2026neural}. For MOKP, MOTSP and MOCVRP, the NCO models are trained over 200 epochs, with each epoch containing 100,000 randomly sampled instances. The batch size is set to 64. 
For MO-FJSP, DCAN, HYPER and WI-DAN are trained with the default settings of~\cite{smit2026neural}, on SD1 instances. At inference, all NCO methods use $101$ uniformly distributed preference vectors. For each preference, the three methods for MO-FJSP either construct one solution greedily (denoted by -G) or sample ten solutions (denoted by -S).

It is worth mentioning that CNH~\cite{fan2024conditional} is originally trained on a mixed dataset comprising instances of different problem sizes. To make the cross-size comparison homogeneous, we re-train CNH at a fixed size (e.g., separate models for $n = 50$ and $n = 100$), like the other three methods (PMOCO, WE-CA, EMNH), and keep its other settings unchanged.
For EMNH, fine-tuning is inherent to its meta-learning paradigm, as the trained meta-model relies on it to derive the submodels; this phase uses only in-distribution instances, after which the submodels are frozen. All training instances follow the training distribution, while test instances in the cross-size and cross-distribution evaluations lie outside it. No model is updated during evaluation, ensuring a fair comparison across methods.

\vspace{-3.8mm}

\subsection{Evaluation Framework}

\subsubsection{Quality Indicator}

Hypervolume (HV)~\cite{Zitzler1999} is used as the primary quality indicator for evaluating the performance of multi-objective combinatorial optimisation methods. HV measures the volume of the objective space formed by a solution set and a reference point, and therefore provides a comprehensive assessment of convergence, spread, uniformity, and cardinality \cite{li2019quality}.

A critical issue in HV computation is the reference point selection. Solutions lying outside the hyper-rectangle defined by the reference point contribute zero HV value. In the NCO literature (e.g., in~\cite{fan2024conditional, chen2023efficient, chen2025rethinking}), reference points are typically specified \emph{a priori}. Moreover, even for the same problem setting, different studies use different reference points. For example, on TSP-100, some methods use $(65,65)$ as the reference point, such as EMNH~\cite{chen2023efficient}, WE-CA~\cite{chen2025rethinking} and POCCO~\cite{fan2025preference}, whereas CNH~\cite{fan2024conditional} adopts $(60,60)$. Different HV settings can affect the results significantly \cite{ishibuchi2018specify,li2019quality}.

For traditional heuristics, a common practice is to set the reference point slightly worse (e.g., $\times 1.1$) than the nadir point of the Pareto front \cite{ishibuchi2018specify}. When the exact Pareto front is unknown, the nadir point is typically approximated using the set of all non-dominated solutions generated by all algorithms under all experimental settings. In this paper, we follow this practice and determine the reference point of each instance based on all non-dominated solutions generated by all algorithms (including NCO methods) under all experimental settings. Specifically, for an $m$-objective problem, the reference point $\mathbf{r} = (r_1, \dots, r_m)$ is defined as~\cite{li2020evaluate}:
\begin{equation}
r_i =
\begin{cases}
\max_i + \dfrac{\max_i - \min_i}{10}, & \text{for minimisation problems},\\
\min_i - \dfrac{\max_i - \min_i}{10}, & \text{for maximisation problems},
\end{cases}
\label{eq:hv_reference_point}
\end{equation}
where $\max_i$ and $\min_i$ denote the maximum and minimum values of the non-dominated set on the $i$-th objective. 
HV values are therefore comparable only between methods on the same instance.

\subsubsection{In-distribution Evaluation}
The in-distribution evaluation assesses the relative performance of NCO methods and traditional search-based heuristics on problem instances that follow the same data distribution as that used for training the NCO models. We trained two common models for PMOCO, CNH, WE-CA, and EMNH with problem size $n=50$, $n=100$ for routing problems and $n=100$, $n=200$ for MOKP, following the practice in~\cite{lin2022pareto, chen2025rethinking, fan2024conditional,chen2023efficient}. During inference, we evaluate these models on the corresponding test sets (detailed in Section~\ref{MOCOPs}). 
On MO-FJSP, the models trained with 10 jobs and 5 machines and with 20 jobs and 10 machines are evaluated on SD1-10$\times$5 and SD1-20$\times$10, respectively.
Notably, EMNH employs a two-stage hierarchical fine-tuning approach during inference: first builds a tree of intermediate models, then fine-tunes from the nearest intermediate model to each preference. Consequently, after fine-tuning, all sub-models are frozen and subsequently employed for evaluation.

\subsubsection{Cross-size Generalisation}
A key challenge for NCO methods is zero-shot generalisation to problem instances larger than those encountered during training~\cite{wang2025distance,luo2025boosting}. In this scenario, we use the models trained on instances of problem size $n=100$ and evaluate them on three larger test sets. On MO-FJSP, the models trained with 20 jobs and 10 machines are evaluated on SD1-30$\times$10 and SD1-40$\times$10. To isolate the effect of problem size, all test instances are drawn from the same uniformly random distribution as the training data, differing only in the number of decision variables.

\subsubsection{Cross-distribution Generalisation}
Although the existing multi-objective NCO literature has examined generalisation across problem sizes~\cite{fan2024conditional,chen2025rethinking,fan2025preference}, generalisation across distributions remains largely underexplored.
Across all four problems, cross-distribution generalisation is assessed at a fixed problem size ($n=100$ on knapsack and routing, 20$\times$10 on MO-FJSP), so that any performance change reflects distribution shift rather than a change in scale. For each problem, we evaluate on two test sets of instances drawn from a distribution that differs from the training distribution.

For MOTSP, NCO models are trained on instances uniformly sampled from $[0,1]^{2\times2}$. 
We consider Kro-100 of TSPLIB~\cite{reinelt1991tsplib}, which is widely used to assess generalisation in NCO~\cite{lin2022pareto,fan2024conditional,chen2023efficient}, together with Clu-100~\cite{lust2010multiobjective}, whose node coordinates form random clusters in the plane.

For MOCVRP, following the practice in~\cite{lin2022pareto}, models are trained on instances uniformly sampled from $[0,1]^2$, with customer demands drawn uniformly from $\{1,2,\dots,9\}$, and then normalised. 
We consider the XML-Rand-100 and XML-Clu-100, taken from the XML100 dataset of CVRPLIB~\cite{queiroga2022}, which differ from the training data in demand and in both demand and coordinates, respectively. Notably, XML-Clu-100 exhibits a clustered node structure.

For MOKP, NCO models are trained on instances with uniformly sampled weights and values, and evaluated on instances in which either the weights or the values follow a Gaussian distribution  $N(0.5, 0.125^2)$ truncated to $(0, 1)$, i.e., a draw outside this interval is redrawn.

For MO-FJSP, NCO models are trained on instances in which an operation takes a similar time on all its compatible machines, namely within 20\% of a value drawn uniformly from $\{1, \ldots, 20\}$. We consider SD2-20$\times$10~\cite{wang2024flexible}, where every processing time is drawn independently from $\{1, \ldots, 99\}$, and the Brandimarte benchmark~\cite{brandimarte1993routing}, where the processing times of each instance are drawn uniformly from its own range.

\begin{table*}[!t]
\centering
\caption{In-distribution results on routing problems. HV (mean and SD) of fourteen methods, together with their statistical comparisons and run times, on the four routing test sets, each with 20 instances. For neural heuristics, SD is not applicable (N/A) and the NCO models are trained on in-distribution data; ``-Aug'' denotes instance augmentation. The numbers in bold below each result indicate the numbers of the comparisons in which the method performs statistically better, equally or worse than its competitor, and Total sums them over the four test sets. Time is the total wall-clock time to solve a test set once.}
\label{tab:routing_in_distribution}
\footnotesize
\setlength{\tabcolsep}{2pt}
\scalebox{0.8}{
\begin{tabular}{l|cc|cc|cc|cc|c}
\toprule
\textbf{Method} & \multicolumn{2}{c|}{\textbf{MOTSP-50}} & \multicolumn{2}{c|}{\textbf{MOTSP-100}} & \multicolumn{2}{c|}{\textbf{MOCVRP-50}} & \multicolumn{2}{c|}{\textbf{MOCVRP-100}} & \textbf{Total} \\
 & HV  & Time & HV & Time & HV & Time & HV & Time & b/e/w \\
\midrule
Random & \makecell{8.15e+1 (2.49e+0) \\ \textbf{0/0/13}} & 3.15m & \makecell{2.03e+2 (5.47e+0) \\ \textbf{0/0/13}} & 6.44m & \makecell{0.00e+0 (0.00e+0) \\ \textbf{0/0/13}} & 9.83m & \makecell{0.00e+0 (0.00e+0) \\ \textbf{0/0/13}} & 22.2m & \textbf{0/0/52} \\
\midrule
NSGA-II & \makecell{4.13e+2 (1.77e+0) \\ \textbf{4/2/7}} & 3.24m & \makecell{1.93e+3 (1.25e+1) \\ \textbf{3/0/10}} & 4.30m & \makecell{1.02e+0 (4.14e-2) \\ \textbf{5/6/2}} & 7.64m & \makecell{3.96e-1 (6.82e-2) \\ \textbf{3/2/8}} & 15.1m & \textbf{15/10/27} \\
MOEA/D & \makecell{4.10e+2 (2.50e+0) \\ \textbf{1/0/12}} & 2.49m & \makecell{1.88e+3 (1.72e+1) \\ \textbf{1/0/12}} & 3.22m & \makecell{1.00e+0 (5.90e-2) \\ \textbf{3/7/3}} & 5.95m & \makecell{4.33e-1 (5.80e-2) \\ \textbf{6/0/7}} & 12.4m & \textbf{11/7/34} \\
SMS-EMOA & \makecell{4.11e+2 (2.13e+0) \\ \textbf{2/1/10}} & 3.04m & \makecell{1.89e+3 (1.54e+1) \\ \textbf{2/0/11}} & 3.58m & \makecell{1.00e+0 (5.24e-2) \\ \textbf{3/5/5}} & 9.04m & \makecell{3.98e-1 (6.87e-2) \\ \textbf{3/2/8}} & 15.9m & \textbf{10/8/34} \\
SEMO & \makecell{4.16e+2 (1.10e+0) \\ \textbf{8/1/4}} & 1.03m & \makecell{2.01e+3 (3.94e+0) \\ \textbf{8/1/4}} & 1.56m & \makecell{1.06e+0 (2.86e-2) \\ \textbf{8/5/0}} & 2.78m & \makecell{5.38e-1 (4.44e-2) \\ \textbf{7/1/5}} & 3.90m & \textbf{31/8/13} \\
PPLS/D-C & \makecell{4.16e+2 (1.14e+0) \\ \textbf{8/1/4}} & 56.4s & \makecell{1.95e+3 (6.59e+0) \\ \textbf{4/0/9}} & 1.24m & \makecell{1.02e+0 (3.36e-2) \\ \textbf{4/6/3}} & 2.31m & \makecell{1.32e-1 (5.10e-2) \\ \textbf{1/1/11}} & 2.77m & \textbf{17/8/27} \\
\midrule
PMOCO & \makecell{4.11e+2 (N/A) \\ \textbf{2/1/10}} & 3.41s & \makecell{1.99e+3 (N/A) \\ \textbf{5/2/6}} & 5.02s & \makecell{6.55e-1 (N/A) \\ \textbf{1/0/12}} & 4.81s & \makecell{2.27e-1 (N/A) \\ \textbf{1/1/11}} & 8.40s & \textbf{9/4/39} \\
EMNH & \makecell{4.13e+2 (N/A) \\ \textbf{4/2/7}} & 3.84s & \makecell{1.99e+3 (N/A) \\ \textbf{5/1/7}} & 7.18s & \makecell{1.02e+0 (N/A) \\ \textbf{4/7/2}} & 5.55s & \makecell{6.01e-1 (N/A) \\ \textbf{9/2/2}} & 9.70s & \textbf{22/12/18} \\
CNH & \makecell{4.13e+2 (N/A) \\ \textbf{4/2/7}} & 3.99s & \makecell{1.99e+3 (N/A) \\ \textbf{6/1/6}} & 6.33s & \makecell{9.53e-1 (N/A) \\ \textbf{3/2/8}} & 5.99s & \makecell{5.34e-1 (N/A) \\ \textbf{7/1/5}} & 9.89s & \textbf{20/6/26} \\
WE-CA & \makecell{4.15e+2 (N/A) \\ \textbf{7/0/6}} & 3.11s & \makecell{2.01e+3 (N/A) \\ \textbf{10/2/1}} & 5.61s & \makecell{1.01e+0 (N/A) \\ \textbf{4/5/4}} & 5.07s & \makecell{5.89e-1 (N/A) \\ \textbf{9/2/2}} & 9.17s & \textbf{30/9/13} \\
\midrule
PMOCO-Aug & \makecell{4.17e+2 (N/A) \\ \textbf{10/1/2}} & 14.7s & \makecell{2.01e+3 (N/A) \\ \textbf{10/2/1}} & 1.17m & \makecell{8.82e-1 (N/A) \\ \textbf{2/0/11}} & 5.21s & \makecell{3.39e-1 (N/A) \\ \textbf{3/2/8}} & 14.3s & \textbf{25/5/22} \\
EMNH-Aug & \makecell{4.17e+2 (N/A) \\ \textbf{11/1/1}} & 14.0s & \makecell{2.00e+3 (N/A) \\ \textbf{8/1/4}} & 1.21m & \makecell{1.08e+0 (N/A) \\ \textbf{11/2/0}} & 5.69s & \makecell{6.51e-1 (N/A) \\ \textbf{13/0/0}} & 15.5s & \textbf{43/4/5} \\
CNH-Aug & \makecell{4.17e+2 (N/A) \\ \textbf{10/2/1}} & 15.6s & \makecell{2.01e+3 (N/A) \\ \textbf{10/2/1}} & 1.19m & \makecell{1.05e+0 (N/A) \\ \textbf{6/5/2}} & 6.31s & \makecell{5.99e-1 (N/A) \\ \textbf{9/2/2}} & 15.9s & \textbf{35/11/6} \\
WE-CA-Aug & \makecell{4.18e+2 (N/A) \\ \textbf{13/0/0}} & 15.9s & \makecell{2.02e+3 (N/A) \\ \textbf{13/0/0}} & 1.25m & \makecell{1.07e+0 (N/A) \\ \textbf{11/2/0}} & 5.42s & \makecell{6.42e-1 (N/A) \\ \textbf{12/0/1}} & 15.1s & \textbf{49/2/1} \\
\bottomrule
\end{tabular}}
\vspace{-4mm}
\end{table*}

\section{In-distribution Results}
Building on the experimental design outlined in the previous section, this section reports the in-distribution evaluation results.
HV results in Tables~\ref{tab:routing_in_distribution}--\ref{tab:mofjsp_cross_distribution} are the mean and standard deviation (SD) over 20 independent runs for search heuristics, averaged over the instances of each test set. To obtain statistically sound conclusions, we employed a two-stage statistical testing procedure at a 0.05 significance level, with the instances of each test set as samples. On each instance, a stochastic method is represented by the HV of its median run, and a deterministic NCO model by its single HV. First, the Friedman test~\cite{friedman1940comparison} was applied to assess whether significant differences existed amongst all algorithms. Subsequently, the Wilcoxon signed-rank test~\cite{wilcoxon1945individual}, paired by instance, was conducted as a post-hoc procedure for pairwise comparisons between all algorithms, with the $p$-values adjusted by the Holm method~\cite{holm1979simple}. Note that since the parameters of NCO models are frozen once trained, SD is not applicable (N/A) for neural heuristics, except for the sampling NCO variants (-S) on MO-FJSP, which are also run 20 times.

\vspace{-2mm}

\subsection{On the Multi-objective Routing Problems}
Table~\ref{tab:routing_in_distribution} reports the in-distribution performance comparison between four neural heuristics (with and without instance augmentation~\cite{lin2022pareto}) and five traditional heuristics, along with random sampling, on four routing test sets (two for MOTSP and two for MOCVRP), whose sizes and distributions are consistent with those used to train the NCO models. For each method, the bold numbers below the HV indicate the numbers of pairwise comparisons in which it is statistically better than, equivalent to, or worse than its competitors, at a 0.05 level by the Wilcoxon signed-rank test with Holm correction.

As shown in Table~\ref{tab:routing_in_distribution}, on the in-distribution test sets, the neural heuristics generally outperform the traditional heuristics at $n = 100$, but at $n = 50$ they do so only on MOTSP and only with augmentation. Specifically, WE-CA-Aug achieves the best overall performance. Among traditional heuristics, SEMO stands out as a simple yet effective local search method.

\subsubsection{On the Travelling Salesman Problem}
On the small-scale MOTSP test sets, local search is very competitive. In particular, on MOTSP-50, SEMO and PPLS/D-C outperform all neural heuristics without augmentation, whereas with augmentation all neural heuristics outperform all traditional heuristics. WE-CA leads among neural heuristics on MOTSP-50, followed by EMNH and CNH.

On MOTSP-100, without augmentation, WE-CA achieves the best results, followed by SEMO and then other neural heuristics. SEMO leads among traditional heuristics, followed by PPLS/D-C and then the MOEAs. Notably, the single-model CNH and WE-CA perform better than multi-model EMNH.

\subsubsection{On the Capacitated Vehicle Routing Problem}
The advantage of neural methods is clearly demonstrated on MOCVRP-100, where WE-CA and EMNH outperform all traditional methods.
On MOCVRP-50, no neural heuristic outperforms SEMO, with or without augmentation. Among traditional heuristics, SEMO outperforms MOEA/D, SMS-EMOA and PPLS/D-C.
On MOCVRP-100, SEMO remains the best traditional heuristic, followed by MOEA/D.

\begin{table}[!t]
\centering
\caption{In-distribution results on MOKP.}
\label{tab:knapsack_in_distribution_comparison}
\footnotesize
\setlength{\tabcolsep}{2pt}
\scalebox{0.8}{%
\begin{tabular}{@{}l|cc|cc|c@{}}
\toprule
\textbf{Method} & \multicolumn{2}{c|}{\textbf{MOKP-100}} & \multicolumn{2}{c|}{\textbf{MOKP-200}} & \textbf{Total} \\
 & HV  & Time & HV  & Time & b/e/w \\
\midrule
Random & \makecell{1.72e+1 (1.51e+0) \\ \textbf{0/0/9}} & 4.74m & \makecell{3.89e+1 (3.01e+0) \\ \textbf{0/0/9}} & 11.2m & \textbf{0/0/18} \\
\midrule
NSGA-II & \makecell{7.76e+1 (1.40e-2) \\ \textbf{9/0/0}} & 6.99m & \makecell{2.13e+2 (1.05e-1) \\ \textbf{9/0/0}} & 12.2m & \textbf{18/0/0} \\
MOEA/D & \makecell{7.76e+1 (2.52e-2) \\ \textbf{8/0/1}} & 9.61m & \makecell{2.13e+2 (1.77e-1) \\ \textbf{7/1/1}} & 17.9m & \textbf{15/1/2} \\
SMS-EMOA & \makecell{7.76e+1 (4.42e-2) \\ \textbf{7/0/2}} & 9.75m & \makecell{2.13e+2 (2.69e-1) \\ \textbf{5/2/2}} & 17.8m & \textbf{12/2/4} \\
SEMO & \makecell{7.73e+1 (1.68e-1) \\ \textbf{3/2/4}} & 1.61m & \makecell{2.12e+2 (4.69e-1) \\ \textbf{2/2/5}} & 2.75m & \textbf{5/4/9} \\
PPLS/D-C & \makecell{7.75e+1 (5.18e-2) \\ \textbf{5/1/3}} & 1.06m & \makecell{2.11e+2 (5.25e-1) \\ \textbf{1/3/5}} & 1.95m & \textbf{6/4/8} \\
\midrule
PMOCO & \makecell{7.71e+1 (N/A) \\ \textbf{2/0/7}} & 6.23s & \makecell{2.12e+2 (N/A) \\ \textbf{2/2/5}} & 8.17s & \textbf{4/2/12} \\
EMNH & \makecell{7.74e+1 (N/A) \\ \textbf{4/2/3}} & 6.51s & \makecell{2.13e+2 (N/A) \\ \textbf{6/2/1}} & 8.76s & \textbf{10/4/4} \\
CNH & \makecell{7.69e+1 (N/A) \\ \textbf{1/0/8}} & 7.30s & \makecell{2.11e+2 (N/A) \\ \textbf{1/1/7}} & 9.52s & \textbf{2/1/15} \\
WE-CA & \makecell{7.74e+1 (N/A) \\ \textbf{3/1/5}} & 6.73s & \makecell{2.12e+2 (N/A) \\ \textbf{5/1/3}} & 9.02s & \textbf{8/2/8} \\
\bottomrule
\end{tabular}}
\vspace{-6mm}
\end{table}

\vspace{-2mm}

\subsection{On the Multi-objective Knapsack Problem}
Table~\ref{tab:knapsack_in_distribution_comparison} reports the in-distribution performance comparison between four neural heuristics and five traditional heuristics, along with random sampling, on two knapsack test sets, whose sizes and distributions are consistent with those used to train the NCO models.

As can be seen, on MOKP, in contrast to the observations on routing problems, MOEAs exhibit an advantage over neural heuristics. In particular, NSGA-II achieves the best performance. On MOKP-200, EMNH and WE-CA outperform the two local search methods. Among the neural methods, the multi-model EMNH outperforms the single-model method WE-CA. This is very different from the case on the routing problems, where WE-CA leads among the neural heuristics.

\begin{table}[!t]
\centering
\caption{In-distribution results on MO-FJSP. With greedy decoding (-G), SD is not applicable (N/A), whereas those with sampling (-S) are independently run 20 times.}
\label{tab:mofjsp_in_distribution}
\footnotesize
\setlength{\tabcolsep}{2pt}
\scalebox{0.8}{%
\begin{tabular}{@{}l|cc|cc|c@{}}
\toprule
\textbf{Method} & \multicolumn{2}{c|}{\textbf{SD1-10$\times$5}} & \multicolumn{2}{c|}{\textbf{SD1-20$\times$10}} & \textbf{Total} \\
 & HV  & Time & HV  & Time & b/e/w \\
\midrule
Random & \makecell{7.54e+2 (2.90e+1) \\ \textbf{0/1/10}} & 12.6m & \makecell{6.28e-1 (2.08e+0) \\ \textbf{0/2/9}} & 54.9m & \textbf{0/3/19} \\
\midrule
NSGA-II & \makecell{1.27e+3 (1.26e+2) \\ \textbf{4/4/3}} & 12.8m & \makecell{6.95e+2 (6.42e+2) \\ \textbf{0/2/9}} & 47.8m & \textbf{4/6/12} \\
MOEA/D & \makecell{1.31e+3 (1.02e+2) \\ \textbf{4/5/2}} & 13.6m & \makecell{1.61e+3 (5.61e+2) \\ \textbf{3/0/8}} & 51.2m & \textbf{7/5/10} \\
SMS-EMOA & \makecell{1.11e+3 (1.05e+2) \\ \textbf{1/4/6}} & 15.4m & \makecell{3.43e+2 (4.16e+2) \\ \textbf{0/2/9}} & 58.3m & \textbf{1/6/15} \\
SEMO & \makecell{1.36e+3 (1.04e+2) \\ \textbf{8/2/1}} & 6.49m & \makecell{4.81e+3 (9.20e+2) \\ \textbf{4/0/7}} & 27.4m & \textbf{12/2/8} \\
PPLS/D-C & \makecell{1.43e+3 (4.88e+1) \\ \textbf{10/1/0}} & 9.53m & \makecell{5.05e+3 (6.37e+2) \\ \textbf{5/0/6}} & 35.5m & \textbf{15/1/6} \\
\midrule
DCAN-G & \makecell{1.16e+3 (N/A) \\ \textbf{3/4/4}} & 15.3s & \makecell{7.64e+3 (N/A) \\ \textbf{8/2/1}} & 1.65m & \textbf{11/6/5} \\
HYPER-G & \makecell{8.54e+2 (N/A) \\ \textbf{0/3/8}} & 9.70s & \makecell{7.07e+3 (N/A) \\ \textbf{7/0/4}} & 1.23m & \textbf{7/3/12} \\
WI-DAN-G & \makecell{9.68e+2 (N/A) \\ \textbf{1/3/7}} & 8.79s & \makecell{6.22e+3 (N/A) \\ \textbf{6/0/5}} & 1.24m & \textbf{7/3/12} \\
\midrule
DCAN-S & \makecell{1.40e+3 (2.54e+1) \\ \textbf{8/3/0}} & 43.5s & \makecell{8.27e+3 (1.00e+2) \\ \textbf{11/0/0}} & 12.0m & \textbf{19/3/0} \\
HYPER-S & \makecell{1.05e+3 (3.86e+1) \\ \textbf{2/5/4}} & 35.3s & \makecell{7.59e+3 (8.00e+1) \\ \textbf{8/2/1}} & 10.9m & \textbf{10/7/5} \\
WI-DAN-S & \makecell{1.31e+3 (3.49e+1) \\ \textbf{6/3/2}} & 36.5s & \makecell{7.75e+3 (1.40e+2) \\ \textbf{8/2/1}} & 11.0m & \textbf{14/5/3} \\
\bottomrule
\end{tabular}}
\vspace{-6mm}
\end{table}

\begin{table*}[!t]
\centering
\caption{Cross-size generalisation results on routing problems. The NCO models are trained on randomly generated instances with problem size $n = 100$.}
\label{tab:routing_across_size_comparison}
\footnotesize
\setlength{\tabcolsep}{2pt}
\scalebox{0.8}{
\begin{tabular}{@{}l|ccc|ccc|ccc|c@{}}
\toprule
\textbf{Method} & \multicolumn{3}{c|}{\textbf{MOTSP-150}} & \multicolumn{3}{c|}{\textbf{MOTSP-200}} & \multicolumn{3}{c|}{\textbf{MOTSP-500}} & \textbf{Total} \\
 & HV & Time & b/e/w & HV & Time & b/e/w & HV & Time & b/e/w & b/e/w \\
\midrule
Random & 3.30e+2 (8.94e+0) & 9.71m & \textbf{0/0/13} & 5.74e+2 (1.43e+1) & 13.0m & \textbf{0/0/13} & 1.85e+3 (4.21e+1) & 32.1m & \textbf{0/0/13} & \textbf{0/0/39} \\
\midrule
NSGA-II & 4.46e+3 (3.88e+1) & 5.37m & \textbf{3/0/10} & 8.27e+3 (8.92e+1) & 6.20m & \textbf{3/0/10} & 4.36e+4 (1.13e+3) & 13.7m & \textbf{1/0/12} & \textbf{7/0/32} \\
MOEA/D & 4.35e+3 (4.16e+1) & 3.97m & \textbf{1/1/11} & 8.18e+3 (7.78e+1) & 4.60m & \textbf{2/0/11} & 4.93e+4 (4.05e+2) & 8.66m & \textbf{3/0/10} & \textbf{6/1/32} \\
SMS-EMOA & 4.35e+3 (4.26e+1) & 4.29m & \textbf{1/1/11} & 8.10e+3 (7.93e+1) & 4.94m & \textbf{1/0/12} & 4.66e+4 (9.26e+2) & 9.49m & \textbf{2/0/11} & \textbf{4/1/34} \\
SEMO & 4.81e+3 (8.33e+0) & 2.18m & \textbf{5/1/7} & 9.17e+3 (1.47e+1) & 2.84m & \textbf{5/0/8} & 5.20e+4 (1.32e+2) & 9.32m & \textbf{4/0/9} & \textbf{14/1/24} \\
PPLS/D-C & 4.58e+3 (2.99e+1) & 1.47m & \textbf{4/0/9} & 8.70e+3 (7.95e+1) & 1.74m & \textbf{4/0/9} & 5.56e+4 (5.25e+2) & 4.15m & \textbf{7/0/6} & \textbf{15/0/24} \\
\midrule
PMOCO & 4.83e+3 (N/A) & 7.75s & \textbf{7/0/6} & 9.36e+3 (N/A) & 11.9s & \textbf{8/0/5} & 6.22e+4 (N/A) & 1.55m & \textbf{9/1/3} & \textbf{24/1/14} \\
EMNH & 4.82e+3 (N/A) & 8.49s & \textbf{5/1/7} & 9.34e+3 (N/A) & 12.1s & \textbf{6/1/6} & 6.22e+4 (N/A) & 1.61m & \textbf{9/1/3} & \textbf{20/3/16} \\
CNH & 4.83e+3 (N/A) & 9.58s & \textbf{8/0/5} & 9.38e+3 (N/A) & 13.2s & \textbf{9/0/4} & 6.20e+4 (N/A) & 1.56m & \textbf{8/0/5} & \textbf{25/0/14} \\
WE-CA & 4.86e+3 (N/A) & 8.48s & \textbf{10/0/3} & 9.34e+3 (N/A) & 12.9s & \textbf{6/1/6} & 5.29e+4 (N/A) & 1.60m & \textbf{5/0/8} & \textbf{21/1/17} \\
\midrule
PMOCO-Aug & 4.87e+3 (N/A) & 4.07m & \textbf{11/0/2} & 9.43e+3 (N/A) & 7.42m & \textbf{12/0/1} & 6.25e+4 (N/A) & 1.51h & \textbf{13/0/0} & \textbf{36/0/3} \\
EMNH-Aug & 4.85e+3 (N/A) & 4.20m & \textbf{9/0/4} & 9.40e+3 (N/A) & 7.67m & \textbf{10/1/2} & 6.25e+4 (N/A) & 1.54h & \textbf{12/0/1} & \textbf{31/1/7} \\
CNH-Aug & 4.87e+3 (N/A) & 4.09m & \textbf{12/0/1} & 9.43e+3 (N/A) & 7.43m & \textbf{13/0/0} & 6.23e+4 (N/A) & 1.51h & \textbf{11/0/2} & \textbf{36/0/3} \\
WE-CA-Aug & 4.89e+3 (N/A) & 4.24m & \textbf{13/0/0} & 9.40e+3 (N/A) & 7.83m & \textbf{10/1/2} & 5.40e+4 (N/A) & 1.56h & \textbf{6/0/7} & \textbf{29/1/9} \\
\midrule\midrule
\textbf{Method} & \multicolumn{3}{c|}{\textbf{MOCVRP-150}} & \multicolumn{3}{c|}{\textbf{MOCVRP-200}} & \multicolumn{3}{c|}{\textbf{MOCVRP-500}} & \textbf{Total} \\
 & HV & Time & b/e/w & HV & Time & b/e/w & HV & Time & b/e/w & b/e/w \\
\midrule
Random & 0.00e+0 (0.00e+0) & 33.2m & \textbf{0/1/12} & 0.00e+0 (0.00e+0) & 45.1m & \textbf{0/1/12} & 0.00e+0 (0.00e+0) & 1.93h & \textbf{0/5/8} & \textbf{0/7/32} \\
\midrule
NSGA-II & 2.29e-1 (8.47e-2) & 20.9m & \textbf{2/1/10} & 1.62e-1 (1.00e-1) & 27.3m & \textbf{2/1/10} & 3.08e-3 (4.73e-3) & 1.21h & \textbf{0/5/8} & \textbf{4/7/28} \\
MOEA/D & 3.30e-1 (7.25e-2) & 18.2m & \textbf{5/1/7} & 3.56e-1 (8.81e-2) & 24.0m & \textbf{5/0/8} & 2.07e-1 (1.04e-1) & 58.7m & \textbf{0/6/7} & \textbf{10/7/22} \\
SMS-EMOA & 2.78e-1 (7.92e-2) & 21.6m & \textbf{3/2/8} & 2.86e-1 (9.22e-2) & 27.3m & \textbf{3/1/9} & 1.27e-1 (9.01e-2) & 1.04h & \textbf{0/6/7} & \textbf{6/9/24} \\
SEMO & 4.59e-1 (5.09e-2) & 5.07m & \textbf{7/0/6} & 5.02e-1 (7.42e-2) & 6.19m & \textbf{6/1/6} & 8.31e-2 (6.19e-2) & 14.8m & \textbf{0/6/7} & \textbf{13/7/19} \\
PPLS/D-C & 0.00e+0 (0.00e+0) & 3.59m & \textbf{0/1/12} & 0.00e+0 (0.00e+0) & 4.46m & \textbf{0/1/12} & 0.00e+0 (0.00e+0) & 9.29m & \textbf{0/5/8} & \textbf{0/7/32} \\
\midrule
PMOCO & 1.91e-1 (N/A) & 12.6s & \textbf{2/2/9} & 2.69e-1 (N/A) & 17.7s & \textbf{2/2/9} & 1.15e+0 (N/A) & 1.92m & \textbf{7/1/5} & \textbf{11/5/23} \\
EMNH & 6.27e-1 (N/A) & 14.3s & \textbf{10/1/2} & 7.97e-1 (N/A) & 19.6s & \textbf{9/2/2} & 1.82e+0 (N/A) & 2.08m & \textbf{10/1/2} & \textbf{29/4/6} \\
CNH & 5.34e-1 (N/A) & 14.4s & \textbf{8/0/5} & 7.09e-1 (N/A) & 19.9s & \textbf{8/0/5} & 1.92e+0 (N/A) & 2.01m & \textbf{10/2/1} & \textbf{26/2/11} \\
WE-CA & 6.07e-1 (N/A) & 13.7s & \textbf{9/1/3} & 7.75e-1 (N/A) & 19.2s & \textbf{9/1/3} & 5.57e-1 (N/A) & 2.45m & \textbf{3/3/7} & \textbf{21/5/13} \\
\midrule
PMOCO-Aug & 3.26e-1 (N/A) & 40.3s & \textbf{4/2/7} & 4.77e-1 (N/A) & 1.20m & \textbf{6/1/6} & 1.45e+0 (N/A) & 13.4m & \textbf{9/0/4} & \textbf{19/3/17} \\
EMNH-Aug & 6.69e-1 (N/A) & 43.2s & \textbf{13/0/0} & 8.64e-1 (N/A) & 1.30m & \textbf{12/1/0} & 2.02e+0 (N/A) & 14.7m & \textbf{11/1/1} & \textbf{36/2/1} \\
CNH-Aug & 6.16e-1 (N/A) & 42.4s & \textbf{9/2/2} & 8.08e-1 (N/A) & 1.26m & \textbf{10/1/2} & 2.19e+0 (N/A) & 14.1m & \textbf{13/0/0} & \textbf{32/3/4} \\
WE-CA-Aug & 6.59e-1 (N/A) & 42.1s & \textbf{12/0/1} & 8.55e-1 (N/A) & 1.26m & \textbf{12/1/0} & 9.15e-1 (N/A) & 17.1m & \textbf{7/1/5} & \textbf{31/2/6} \\
\bottomrule
\end{tabular}}

\end{table*}

\begin{table*}[!t]
\centering
\caption{Cross-size generalisation results on MOKP test sets with capacity $c = n/4$, each with 20 instances. The NCO models are trained on randomly generated instances with problem size $n = 100$ and capacity $c=25$.}
\label{tab:knapsack_across_size_comparison}
\footnotesize
\setlength{\tabcolsep}{2pt}
\scalebox{0.8}{
\begin{tabular}{@{}l|cc|cc|cc|c@{}}
\toprule
\textbf{Method} & \multicolumn{2}{c|}{\textbf{MOKP-150}} & \multicolumn{2}{c|}{\textbf{MOKP-200}} & \multicolumn{2}{c|}{\textbf{MOKP-500}} & \textbf{Total} \\
 & HV & Time & HV  & Time & HV & Time & b/e/w \\
\midrule
Random & \makecell{2.02e+1 (2.50e+0) \\ \textbf{0/0/9}} & 7.09m & \makecell{1.96e+1 (2.88e+0) \\ \textbf{0/0/9}} & 9.36m & \makecell{1.53e-2 (5.95e-2) \\ \textbf{0/0/9}} & 22.5m & \textbf{0/0/27} \\
\midrule
NSGA-II & \makecell{1.86e+2 (8.26e-2) \\ \textbf{9/0/0}} & 9.56m & \makecell{3.54e+2 (2.02e-1) \\ \textbf{9/0/0}} & 12.1m & \makecell{1.99e+3 (3.15e+0) \\ \textbf{8/0/1}} & 28.0m & \textbf{26/0/1} \\
MOEA/D & \makecell{1.86e+2 (1.25e-1) \\ \textbf{8/0/1}} & 13.7m & \makecell{3.53e+2 (3.19e-1) \\ \textbf{6/0/3}} & 18.8m & \makecell{1.97e+3 (4.14e+0) \\ \textbf{5/1/3}} & 42.2m & \textbf{19/1/7} \\
SMS-EMOA & \makecell{1.86e+2 (2.08e-1) \\ \textbf{5/2/2}} & 13.6m & \makecell{3.52e+2 (5.72e-1) \\ \textbf{4/1/4}} & 17.7m & \makecell{1.95e+3 (7.36e+0) \\ \textbf{4/0/5}} & 42.7m & \textbf{13/3/11} \\
SEMO & \makecell{1.85e+2 (2.82e-1) \\ \textbf{3/1/5}} & 2.12m & \makecell{3.53e+2 (4.62e-1) \\ \textbf{4/1/4}} & 2.55m & \makecell{1.98e+3 (4.16e+0) \\ \textbf{7/0/2}} & 5.30m & \textbf{14/2/11} \\
PPLS/D-C & \makecell{1.85e+2 (3.03e-1) \\ \textbf{3/1/5}} & 1.37m & \makecell{3.49e+2 (2.17e+0) \\ \textbf{2/0/7}} & 1.72m & \makecell{1.77e+3 (5.70e+1) \\ \textbf{1/1/7}} & 4.01m & \textbf{6/2/19} \\
\midrule
PMOCO & \makecell{1.85e+2 (N/A) \\ \textbf{2/0/7}} & 8.75s & \makecell{3.51e+2 (N/A) \\ \textbf{3/0/6}} & 11.5s & \makecell{1.97e+3 (N/A) \\ \textbf{5/1/3}} & 1.20m & \textbf{10/1/16} \\
EMNH & \makecell{1.86e+2 (N/A) \\ \textbf{6/1/2}} & 9.16s & \makecell{3.54e+2 (N/A) \\ \textbf{8/0/1}} & 12.2s & \makecell{2.00e+3 (N/A) \\ \textbf{9/0/0}} & 1.23m & \textbf{23/1/3} \\
CNH & \makecell{1.83e+2 (N/A) \\ \textbf{1/0/8}} & 10.0s & \makecell{3.48e+2 (N/A) \\ \textbf{1/0/8}} & 12.8s & \makecell{1.82e+3 (N/A) \\ \textbf{2/1/6}} & 1.16m & \textbf{4/1/22} \\
WE-CA & \makecell{1.86e+2 (N/A) \\ \textbf{5/1/3}} & 9.75s & \makecell{3.54e+2 (N/A) \\ \textbf{7/0/2}} & 12.6s & \makecell{1.80e+3 (N/A) \\ \textbf{1/2/6}} & 1.30m & \textbf{13/3/11} \\
\bottomrule
\end{tabular}}
\vspace{-4mm}
\end{table*}

\vspace{-2mm}
\subsection{On the Multi-objective Flexible Job Shop Scheduling Problem}
Table~\ref{tab:mofjsp_in_distribution} reports the in-distribution performance comparison between three neural heuristics, each with greedy construction (-G) and with sampling (-S), and five traditional heuristics, along with random sampling, on two scheduling test sets, whose sizes and distributions are consistent with those used to train the NCO models.

On SD1-20$\times$10, all neural heuristics, even with greedy decoding, outperform all traditional heuristics. On SD1-10$\times$5, in contrast, no neural heuristic does so. Notably, sampling improves on greedy decoding for all three methods. The two local search heuristics lead, with PPLS/D-C ahead of SEMO, followed by the MOEAs.

\begin{table}[htbp]
\centering
\caption{Cross-size generalisation results on MO-FJSP. The NCO models are trained on SD1-20$\times$10 instances.}
\label{tab:mofjsp_cross_size}
\footnotesize
\setlength{\tabcolsep}{2pt}
\scalebox{0.8}{
\begin{tabular}{@{}l|cc|cc|c@{}}
\toprule
\textbf{Method} & \multicolumn{2}{c|}{\textbf{SD1-30$\times$10}} & \multicolumn{2}{c|}{\textbf{SD1-40$\times$10}} & \textbf{Total} \\
 & HV & Time & HV & Time & b/e/w \\
\midrule
Random & \makecell{2.28e+2 (6.59e+1) \\ \textbf{0/0/11}} & 1.46h & \makecell{1.30e+3 (2.83e+2) \\ \textbf{0/0/11}} & 2.07h & \textbf{0/0/22} \\
\midrule
NSGA-II & \makecell{3.77e+3 (1.85e+3) \\ \textbf{3/0/8}} & 1.28h & \makecell{1.00e+4 (2.40e+3) \\ \textbf{2/1/8}} & 1.82h & \textbf{5/1/16} \\
MOEA/D & \makecell{2.52e+3 (7.84e+2) \\ \textbf{1/1/9}} & 1.32h & \makecell{5.12e+3 (2.22e+3) \\ \textbf{1/0/10}} & 1.86h & \textbf{2/1/19} \\
SMS-EMOA & \makecell{3.02e+3 (1.88e+3) \\ \textbf{1/1/9}} & 1.50h & \makecell{9.66e+3 (2.78e+3) \\ \textbf{2/1/8}} & 2.08h & \textbf{3/2/17} \\
SEMO & \makecell{1.07e+4 (1.47e+3) \\ \textbf{5/1/5}} & 48.9m & \makecell{1.82e+4 (1.92e+3) \\ \textbf{7/0/4}} & 1.24h & \textbf{12/1/9} \\
PPLS/D-C & \makecell{1.11e+4 (8.10e+2) \\ \textbf{5/1/5}} & 55.5m & \makecell{1.72e+4 (1.02e+3) \\ \textbf{6/0/5}} & 1.33h & \textbf{11/1/10} \\
\midrule
DCAN-G & \makecell{1.36e+4 (N/A) \\ \textbf{8/0/3}} & 3.12m & \makecell{2.00e+4 (N/A) \\ \textbf{8/0/3}} & 5.15m & \textbf{16/0/6} \\
HYPER-G & \makecell{1.45e+4 (N/A) \\ \textbf{9/1/1}} & 2.45m & \makecell{2.25e+4 (N/A) \\ \textbf{9/1/1}} & 4.12m & \textbf{18/2/2} \\
WI-DAN-G & \makecell{9.06e+3 (N/A) \\ \textbf{4/0/7}} & 2.48m & \makecell{1.24e+4 (N/A) \\ \textbf{4/0/7}} & 4.22m & \textbf{8/0/14} \\
\midrule
DCAN-S & \makecell{1.48e+4 (2.02e+2) \\ \textbf{9/1/1}} & 25.4m & \makecell{2.25e+4 (2.84e+2) \\ \textbf{9/1/1}} & 45.8m & \textbf{18/2/2} \\
HYPER-S & \makecell{1.53e+4 (1.21e+2) \\ \textbf{11/0/0}} & 23.6m & \makecell{2.36e+4 (1.78e+2) \\ \textbf{11/0/0}} & 42.3m & \textbf{22/0/0} \\
WI-DAN-S & \makecell{1.21e+4 (3.11e+2) \\ \textbf{7/0/4}} & 23.5m & \makecell{1.64e+4 (4.48e+2) \\ \textbf{5/0/6}} & 42.6m & \textbf{12/0/10} \\
\bottomrule
\end{tabular}}
\vspace{-6mm}
\end{table}

\section{Cross-size Generalisation Results}

Most NCO approaches adopt attention-based architectures~\cite{lin2022pareto, fan2024conditional, chen2023efficient, chen2025rethinking} (e.g., Transformer-based encoders and decoders~\cite{vaswani2017attention}) whose parameters are independent of the problem size, allowing a single trained model to process instances of arbitrary scale without any modification. Evaluating such cross-size generalisation is essential, as real-world problems often far exceed the scales seen during training, while directly training on large instances is computationally expensive. It also reflects whether the learned policies capture transferable patterns rather than overfitting to a specific problem size.

For cross-size generalisation, the NCO models were trained on randomly generated instances with problem size $n=100$~\cite{lin2022pareto, chen2023efficient, chen2025rethinking} (20$\times$10 on MO-FJSP~\cite{smit2026neural}).
The trained models were then directly evaluated on larger test sets without further updates. EMNH~\cite{chen2023efficient} was frozen after being fine-tuned on in-distribution instances with problem size $n=100$.

\begin{table*}[!t]
\centering
\caption{Cross-distribution generalisation results on routing problems. The NCO models are trained on randomly generated instances with problem size $n = 100$.}
\label{tab:routing_ood_comparison}
\footnotesize
\setlength{\tabcolsep}{2pt}
\scalebox{0.8}{
\begin{tabular}{l|cc|cc|cc|cc|c}
\toprule
\textbf{Method} & \multicolumn{4}{c|}{\textbf{MOTSP}} & \multicolumn{4}{c|}{\textbf{MOCVRP}} & \textbf{Total} \\
\cmidrule(lr){2-5}\cmidrule(lr){6-9}
 & \multicolumn{2}{c|}{\textbf{Kro-100}} & \multicolumn{2}{c|}{\textbf{Clu-100}} & \multicolumn{2}{c|}{\textbf{XML-Rand-100}} & \multicolumn{2}{c|}{\textbf{XML-Clu-100}} & \\
 & HV  & Time & HV  & Time & HV  & Time & HV  & Time & b/e/w \\
\midrule
Random & \makecell{1.52e+2 (4.23e+0) \\ \textbf{0/0/13}} & 6.44m & \makecell{1.49e+2 (4.79e+0) \\ \textbf{0/0/13}} & 6.43m & \makecell{0.00e+0 (0.00e+0) \\ \textbf{0/0/13}} & 22.3m & \makecell{0.00e+0 (0.00e+0) \\ \textbf{0/0/13}} & 22.2m & \textbf{0/0/52} \\
\midrule
NSGA-II & \makecell{1.36e+3 (6.93e+0) \\ \textbf{3/0/10}} & 4.28m & \makecell{1.30e+3 (5.06e+0) \\ \textbf{4/3/6}} & 4.27m & \makecell{1.34e+0 (7.97e-2) \\ \textbf{6/2/5}} & 15.6m & \makecell{5.32e-1 (3.81e-2) \\ \textbf{5/6/2}} & 15.2m & \textbf{18/11/23} \\
MOEA/D & \makecell{1.32e+3 (1.12e+1) \\ \textbf{1/0/12}} & 3.29m & \makecell{1.26e+3 (8.89e+0) \\ \textbf{1/0/12}} & 3.32m & \makecell{1.26e+0 (1.13e-1) \\ \textbf{4/2/7}} & 12.6m & \makecell{5.35e-1 (3.56e-2) \\ \textbf{5/6/2}} & 12.7m & \textbf{11/8/33} \\
SMS-EMOA & \makecell{1.33e+3 (1.06e+1) \\ \textbf{2/0/11}} & 3.62m & \makecell{1.28e+3 (7.94e+0) \\ \textbf{2/0/11}} & 3.60m & \makecell{1.30e+0 (9.45e-2) \\ \textbf{4/2/7}} & 15.9m & \makecell{5.20e-1 (4.18e-2) \\ \textbf{5/6/2}} & 15.9m & \textbf{13/8/31} \\
SEMO & \makecell{1.40e+3 (2.41e+0) \\ \textbf{12/0/1}} & 1.56m & \makecell{1.33e+3 (2.06e+0) \\ \textbf{13/0/0}} & 1.57m & \makecell{1.43e+0 (5.81e-2) \\ \textbf{8/3/2}} & 4.07m & \makecell{5.73e-1 (2.56e-2) \\ \textbf{9/3/1}} & 3.91m & \textbf{42/6/4} \\
PPLS/D-C & \makecell{1.37e+3 (4.23e+0) \\ \textbf{4/0/9}} & 1.22m & \makecell{1.29e+3 (5.18e+0) \\ \textbf{3/1/9}} & 1.19m & \makecell{3.92e-1 (1.18e-1) \\ \textbf{1/1/11}} & 2.91m & \makecell{2.44e-1 (5.78e-2) \\ \textbf{1/2/10}} & 2.82m & \textbf{9/4/39} \\
\midrule
PMOCO & \makecell{1.37e+3 (N/A) \\ \textbf{5/0/8}} & 5.06s & \makecell{1.30e+3 (N/A) \\ \textbf{4/2/7}} & 5.01s & \makecell{5.28e-1 (N/A) \\ \textbf{1/1/11}} & 8.48s & \makecell{1.31e-1 (N/A) \\ \textbf{1/1/11}} & 8.62s & \textbf{11/4/37} \\
EMNH & \makecell{1.38e+3 (N/A) \\ \textbf{6/1/6}} & 6.79s & \makecell{1.31e+3 (N/A) \\ \textbf{5/2/6}} & 5.86s & \makecell{1.46e+0 (N/A) \\ \textbf{9/2/2}} & 9.77s & \makecell{5.58e-1 (N/A) \\ \textbf{6/6/1}} & 9.74s & \textbf{26/11/15} \\
CNH & \makecell{1.39e+3 (N/A) \\ \textbf{6/1/6}} & 6.73s & \makecell{1.31e+3 (N/A) \\ \textbf{7/1/5}} & 6.39s & \makecell{1.29e+0 (N/A) \\ \textbf{4/3/6}} & 9.98s & \makecell{4.03e-1 (N/A) \\ \textbf{4/1/8}} & 10.3s & \textbf{21/6/25} \\
WE-CA & \makecell{1.39e+3 (N/A) \\ \textbf{8/0/5}} & 5.72s & \makecell{1.31e+3 (N/A) \\ \textbf{3/5/5}} & 5.67s & \makecell{1.40e+0 (N/A) \\ \textbf{7/2/4}} & 9.26s & \makecell{4.73e-1 (N/A) \\ \textbf{4/4/5}} & 10.8s & \textbf{22/11/19} \\
\midrule
PMOCO-Aug & \makecell{1.39e+3 (N/A) \\ \textbf{9/0/4}} & 1.17m & \makecell{1.32e+3 (N/A) \\ \textbf{9/1/3}} & 1.17m & \makecell{8.03e-1 (N/A) \\ \textbf{3/0/10}} & 14.5s & \makecell{3.02e-1 (N/A) \\ \textbf{2/1/10}} & 15.6s & \textbf{23/2/27} \\
EMNH-Aug & \makecell{1.40e+3 (N/A) \\ \textbf{10/0/3}} & 1.22m & \makecell{1.32e+3 (N/A) \\ \textbf{9/1/3}} & 1.22m & \makecell{1.55e+0 (N/A) \\ \textbf{13/0/0}} & 15.6s & \makecell{6.10e-1 (N/A) \\ \textbf{13/0/0}} & 15.8s & \textbf{45/1/6} \\
CNH-Aug & \makecell{1.40e+3 (N/A) \\ \textbf{11/0/2}} & 1.19m & \makecell{1.32e+3 (N/A) \\ \textbf{11/1/1}} & 1.19m & \makecell{1.45e+0 (N/A) \\ \textbf{9/2/2}} & 16.0s & \makecell{5.37e-1 (N/A) \\ \textbf{6/6/1}} & 17.8s & \textbf{37/9/6} \\
WE-CA-Aug & \makecell{1.41e+3 (N/A) \\ \textbf{13/0/0}} & 1.25m & \makecell{1.33e+3 (N/A) \\ \textbf{11/1/1}} & 1.25m & \makecell{1.53e+0 (N/A) \\ \textbf{12/0/1}} & 15.2s & \makecell{5.53e-1 (N/A) \\ \textbf{6/6/1}} & 18.1s & \textbf{42/7/3} \\
\bottomrule
\end{tabular}}
\vspace{-4mm}
\end{table*}

\vspace{-2mm}
\subsection{On the Multi-objective Routing Problems}

Table~\ref{tab:routing_across_size_comparison} presents the results of the fourteen methods on larger routing problems. On these problems, the neural heuristics show strong cross-size generalisation ability, outperforming the traditional heuristics on the majority of the test sets.

\subsubsection{On the Travelling Salesman Problem}
On MOTSP, the neural heuristics generally outperform the traditional heuristics across all tested problem sizes, showing strong cross-size generalisation capability. Among the traditional heuristics, the local search methods consistently outperform the MOEAs.

On MOTSP-200, all neural heuristics surpass the traditional heuristics, followed by SEMO. Among the neural heuristics, the performance differences are relatively small. The local search methods (SEMO and PPLS/D-C) perform better than the MOEAs. On MOTSP-500, PMOCO and EMNH achieve the best performance among all considered heuristics, followed by CNH, both with and without augmentation. Among the traditional heuristics, PPLS/D-C performs best and even outperforms WE-CA.

\subsubsection{On the Capacitated Vehicle Routing Problem}

On MOCVRP, the performance of the neural heuristics remains competitive as the problem size increases. In particular, EMNH and CNH consistently outperform the search methods. Among the search methods, SEMO performs better than the MOEAs and PPLS/D-C on MOCVRP-150 and MOCVRP-200.
On MOCVRP-500, EMNH and CNH lead among all considered methods.

\vspace{-2mm}

\subsection{On the Multi-objective Knapsack Problem}

On MOKP, in contrast to the findings on routing problems, the traditional heuristics generally outperform the neural heuristics, except for EMNH on MOKP-500. Table~\ref{tab:knapsack_across_size_comparison} reports the results of the ten methods on three larger MOKP test sets.

In general, NSGA-II achieves the best performance among all considered methods, followed by EMNH and MOEA/D. Among the neural heuristics, multi-model EMNH performs significantly better than all three single-model PMOCO, CNH and WE-CA. Notably, EMNH even performs better than NSGA-II on larger MOKP-500. Among the search heuristics, the MOEAs outperform the local search methods.

\vspace{-2mm}

\subsection{On the Multi-objective Flexible Job Shop Scheduling Problem}
On MO-FJSP, similar to the findings on routing problems, the neural heuristics generally outperform the traditional heuristics on the larger problems. Table~\ref{tab:mofjsp_cross_size} reports the results of the twelve methods on SD1-30$\times$10 and SD1-40$\times$10.

HYPER-S achieves the best performance, followed by HYPER-G and DCAN-S. Among the traditional heuristics, the local search methods consistently outperform the MOEAs. On SD1-30$\times$10, all neural heuristics except WI-DAN-G outperform the traditional heuristics. On SD1-40$\times$10, DCAN and HYPER continue to outperform the traditional heuristics, whereas WI-DAN falls behind the local search methods, with both greedy construction and sampling.

\begin{table}[htbp]
\centering
\caption{Cross-distribution generalisation results on MOKP. The NCO models are trained on randomly generated instances with problem size $n = 100$.}
\label{tab:knapsack_ood_comparison}
\footnotesize
\setlength{\tabcolsep}{2pt}
\scalebox{0.8}{
\begin{tabular}{@{}l|cc|cc|c@{}}
\toprule
\textbf{Method} & \multicolumn{2}{c|}{\textbf{Gaussian Value-100}} & \multicolumn{2}{c|}{\textbf{Gaussian Weight-100}} & \textbf{Total} \\
 & HV  & Time & HV  & Time & b/e/w \\
\midrule
Random & \makecell{0.00e+0 (0.00e+0) \\ \textbf{0/0/9}} & 4.76m & \makecell{6.53e+1 (1.86e+0) \\ \textbf{0/0/9}} & 4.86m & \textbf{0/0/18} \\
NSGA-II & \makecell{3.99e+0 (3.59e-3) \\ \textbf{9/0/0}} & 6.51m & \makecell{1.27e+2 (2.24e-2) \\ \textbf{9/0/0}} & 7.31m & \textbf{18/0/0} \\
MOEA/D & \makecell{3.99e+0 (7.41e-3) \\ \textbf{7/1/1}} & 9.35m & \makecell{1.27e+2 (4.41e-2) \\ \textbf{8/0/1}} & 9.72m & \textbf{15/1/2} \\
SMS-EMOA & \makecell{3.98e+0 (8.61e-3) \\ \textbf{6/2/1}} & 8.91m & \makecell{1.27e+2 (6.53e-2) \\ \textbf{7/0/2}} & 9.57m & \textbf{13/2/3} \\
SEMO & \makecell{3.90e+0 (4.09e-2) \\ \textbf{3/2/4}} & 1.35m & \makecell{1.27e+2 (1.20e-1) \\ \textbf{5/1/3}} & 1.87m & \textbf{8/3/7} \\
PPLS/D-C & \makecell{3.96e+0 (2.36e-2) \\ \textbf{4/3/2}} & 1.00m & \makecell{1.27e+2 (1.11e-1) \\ \textbf{5/1/3}} & 1.15m & \textbf{9/4/5} \\
\midrule
PMOCO & \makecell{3.75e+0 (N/A) \\ \textbf{1/1/7}} & 6.39s & \makecell{1.25e+2 (N/A) \\ \textbf{1/0/8}} & 5.11s & \textbf{2/1/15} \\
EMNH & \makecell{3.94e+0 (N/A) \\ \textbf{4/2/3}} & 6.54s & \makecell{1.26e+2 (N/A) \\ \textbf{3/1/5}} & 5.13s & \textbf{7/3/8} \\
CNH & \makecell{3.73e+0 (N/A) \\ \textbf{1/1/7}} & 7.61s & \makecell{1.26e+2 (N/A) \\ \textbf{2/0/7}} & 6.17s & \textbf{3/1/14} \\
WE-CA & \makecell{3.92e+0 (N/A) \\ \textbf{3/2/4}} & 6.94s & \makecell{1.26e+2 (N/A) \\ \textbf{3/1/5}} & 5.41s & \textbf{6/3/9} \\
\bottomrule
\end{tabular}}
\vspace{-6mm}
\end{table}

\begin{table}[htbp]
\centering
\caption{Cross-distribution generalisation results on MO-FJSP. The NCO models are trained on SD1-20$\times$10 instances.}
\label{tab:mofjsp_cross_distribution}
\footnotesize
\setlength{\tabcolsep}{2pt}
\scalebox{0.8}{
\begin{tabular}{@{}l|cc|cc|c@{}}
\toprule
\textbf{Method} & \multicolumn{2}{c|}{\textbf{SD2-20$\times$10}} & \multicolumn{2}{c|}{\textbf{Brandimarte}} & \textbf{Total} \\
 & HV  & Time & HV  & Time & b/e/w \\
\midrule
Random & \makecell{6.39e+6 (5.92e+4) \\ \textbf{0/0/11}} & 54.3m & \makecell{7.17e+4 (1.32e+3) \\ \textbf{0/5/6}} & 34.9m & \textbf{0/5/17} \\
NSGA-II & \makecell{1.04e+7 (2.41e+5) \\ \textbf{5/3/3}} & 46.7m & \makecell{1.72e+5 (2.19e+3) \\ \textbf{10/1/0}} & 32.5m & \textbf{15/4/3} \\
MOEA/D & \makecell{9.35e+6 (2.91e+5) \\ \textbf{2/0/9}} & 55.6m & \makecell{1.63e+5 (3.27e+3) \\ \textbf{6/4/1}} & 37.6m & \textbf{8/4/10} \\
SMS-EMOA & \makecell{1.04e+7 (2.49e+5) \\ \textbf{5/3/3}} & 56.7m & \makecell{1.71e+5 (2.17e+3) \\ \textbf{8/2/1}} & 39.3m & \textbf{13/5/4} \\
SEMO & \makecell{1.11e+7 (2.61e+5) \\ \textbf{9/2/0}} & 30.4m & \makecell{1.75e+5 (2.20e+3) \\ \textbf{7/4/0}} & 23.2m & \textbf{16/6/0} \\
PPLS/D-C & \makecell{1.04e+7 (2.05e+5) \\ \textbf{5/3/3}} & 31.9m & \makecell{1.57e+5 (3.60e+3) \\ \textbf{6/3/2}} & 24.7m & \textbf{11/6/5} \\
\midrule
DCAN-G & \makecell{9.83e+6 (N/A) \\ \textbf{3/1/7}} & 1.63m & \makecell{1.04e+5 (N/A) \\ \textbf{0/3/8}} & 1.15m & \textbf{3/4/15} \\
HYPER-G & \makecell{1.10e+7 (N/A) \\ \textbf{9/1/1}} & 1.20m & \makecell{1.07e+5 (N/A) \\ \textbf{0/5/6}} & 52.8s & \textbf{9/6/7} \\
WI-DAN-G & \makecell{8.18e+6 (N/A) \\ \textbf{1/0/10}} & 1.22m & \makecell{1.05e+5 (N/A) \\ \textbf{0/4/7}} & 53.3s & \textbf{1/4/17} \\
\midrule
DCAN-S & \makecell{1.03e+7 (8.92e+4) \\ \textbf{5/3/3}} & 11.7m & \makecell{1.12e+5 (1.96e+3) \\ \textbf{1/5/5}} & 8.63m & \textbf{6/8/8} \\
HYPER-S & \makecell{1.14e+7 (5.78e+4) \\ \textbf{10/1/0}} & 10.6m & \makecell{1.14e+5 (2.05e+3) \\ \textbf{4/4/3}} & 7.94m & \textbf{14/5/3} \\
WI-DAN-S & \makecell{9.80e+6 (1.17e+5) \\ \textbf{3/1/7}} & 10.8m & \makecell{1.12e+5 (2.12e+3) \\ \textbf{2/4/5}} & 8.00m & \textbf{5/5/12} \\
\bottomrule
\end{tabular}}
\vspace{-4mm}
\end{table}

\vspace{-2mm}
\section{Cross-distribution Generalisation Results}

To evaluate cross-distribution generalisation, we follow the common practice in the NCO literature (e.g., in~\cite{lin2022pareto,chen2023efficient,fan2024conditional,chen2025rethinking,smit2026neural}). Specifically, for MOTSP, we concatenate pairs of kro instances (from TSPLIB~\cite{reinelt1991tsplib}) to form a composite test set, denoted as Kro-100, and likewise concatenate pairs of clustered instances generated as in~\cite{lust2010twophase} to construct a second test set, denoted as Clu-100. Clu-100 exhibits a clustered node distribution, whereas Kro-100 follows a random distribution. For MOCVRP, we select XML-Rand-100 and XML-Clu-100, in which XML-Rand-100 presents randomly distributed nodes and XML-Clu-100 presents clustered nodes. For MOKP, we additionally generate two Gaussian-distributed test sets. For MO-FJSP, we select SD2-20$\times$10 and the Brandimarte benchmark, in which the processing times follow distributions different from that of the training data.

As traditional heuristics are distribution-agnostic, they are expected to outperform (or at least be competitive with) NCO methods in such scenarios.

\vspace{-4mm}

\subsection{On the Multi-objective Routing Problems}
On the cross-distribution routing problems, the neural heuristics generally exhibit competitive performance relative to the traditional heuristics, demonstrating a reasonable degree of transferability from the training distribution to instances with distinct spatial structures. Table~\ref{tab:routing_ood_comparison} reports the HV results of the fourteen methods on the four out-of-distribution routing test sets. Overall, EMNH-Aug and WE-CA-Aug show the best performance across the routing benchmarks together with SEMO, followed by CNH-Aug. Among the traditional heuristics, SEMO consistently outperforms the MOEAs and PPLS/D-C, and remains competitive with the leading neural heuristics without augmentation.

\subsubsection{On the Travelling Salesman Problem}

On Kro-100, the neural heuristics achieve strong performance. WE-CA-Aug achieves the best HV result, closely followed by SEMO, CNH-Aug, EMNH-Aug and PMOCO-Aug. Among the traditional heuristics, SEMO remains close to the leading neural heuristics, and outperforms all neural heuristics without augmentation, whereas the MOEAs and PPLS/D-C fall behind.

On Clu-100, SEMO achieves the best performance, even when the neural heuristics use augmentation, which suggests that the cross-distribution setting does have some influence on the performance of the neural heuristics. Nevertheless, with augmentation, all the neural heuristics outperform the remaining traditional heuristics (the MOEAs and PPLS/D-C), whereas without augmentation only CNH does so. This indicates that the neural heuristics retain a reasonable degree of cross-distribution generalisation capability on routing.

\subsubsection{On the Capacitated Vehicle Routing Problem}
On XML-Rand-100, EMNH-Aug leads among all methods, closely followed by WE-CA-Aug, CNH-Aug and SEMO. Notably, EMNH and WE-CA perform comparably to SEMO.

XML-Clu-100 exhibits a different node distribution from XML-Rand-100, comprising multiple clusters. EMNH-Aug achieves the best HV result, followed by SEMO, WE-CA-Aug and CNH-Aug. The clustered node distribution in XML-Clu-100 poses a greater challenge for the neural heuristics without augmentation, of which only EMNH performs comparably to SEMO, while PMOCO lies noticeably behind the leading methods. PPLS/D-C again performs worst among the traditional heuristics, whereas the three MOEAs perform worse than both SEMO and the leading neural heuristics.

\vspace{-4mm}

\subsection{On the Multi-objective Knapsack Problem}

On the cross-distribution MOKP, the traditional heuristics generally outperform the neural heuristics. Table~\ref{tab:knapsack_ood_comparison} reports the HV results of the ten methods on the two Gaussian-distributed test sets. Overall, NSGA-II achieves the best performance on both, followed by MOEA/D and SMS-EMOA. 
\vspace{-3mm}

On Gaussian Value-100, NSGA-II attains the best HV result, closely followed by MOEA/D, SMS-EMOA and PPLS/D-C. Among the neural heuristics, EMNH and WE-CA perform better than PMOCO and CNH, and comparably to SEMO and PPLS/D-C. On Gaussian Weight-100, NSGA-II again performs better than other heuristics, followed by MOEA/D, SMS-EMOA, PPLS/D-C and SEMO. Among the neural heuristics, EMNH and WE-CA perform best, whereas PMOCO continues to underperform, and all of them are outperformed by every traditional heuristic.

\vspace{-2mm}
\subsection{On the Multi-objective Flexible Job Shop Scheduling Problem}
On the cross-distribution MO-FJSP problems, similar to the findings on routing problems, the neural heuristics generally exhibit competitive performance relative to the traditional heuristics. Table~\ref{tab:mofjsp_cross_distribution} reports the HV results of the twelve methods on SD2-20$\times$10 and the Brandimarte benchmark. Overall, SEMO shows the strongest performance, followed by NSGA-II and HYPER-S. Among the neural heuristics, HYPER-S performs best, and sampling improves on greedy construction for all three methods. However, it should be noted that the relative performance of the methods varies between the two test sets, as detailed below.

On SD2-20$\times$10, HYPER achieves strong performance. HYPER-S achieves the best HV result, closely followed by SEMO and HYPER-G. Both HYPER-S and HYPER-G perform comparably to SEMO, whereas DCAN and WI-DAN fall behind SEMO. On the Brandimarte benchmark, NSGA-II and SEMO achieve the best performance, followed by SMS-EMOA. Nevertheless, HYPER-S performs comparably to the remaining traditional heuristics (MOEA/D and PPLS/D-C), whereas the other neural heuristics fall behind. This indicates that the neural heuristics retain only a limited degree of cross-distribution generalisation capability on MO-FJSP.

\begin{figure*}[!t]
  \centering
  \includegraphics[width=0.85\textwidth]{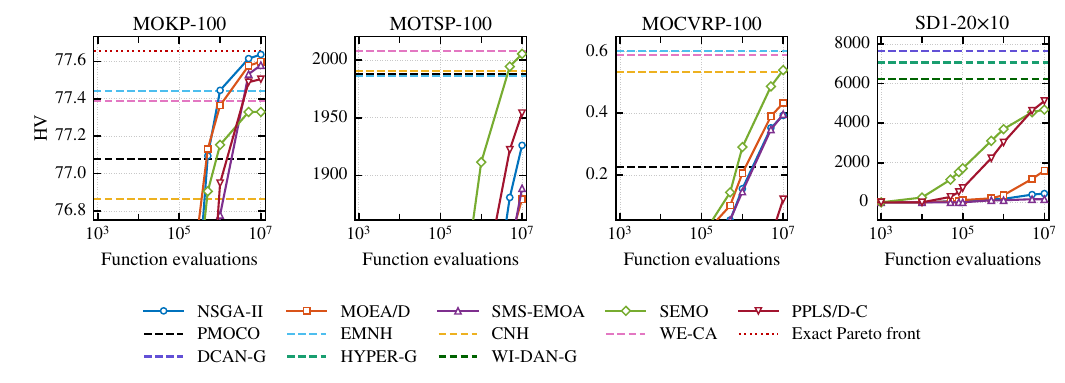}
  \caption{HV trajectories of the search heuristics on four in-distribution problems, averaged over the 20 instances. For each search heuristic, the run with the median final HV of 20 independent runs is used on each instance. The dashed lines are the HV of the NCO methods without augmentation, and the dotted line is the HV of the exact Pareto fronts on MOKP-100.}
  \label{fig:traj_100}
  \vspace{-6mm}
\end{figure*}

\section{Summary}

This section summarises and explains the experimental results reported above, comparing the learning-based NCO methods with the traditional search-based heuristics (MOEAs and local search methods) across the routing, knapsack and flexible job shop scheduling problems under the in-distribution, cross-size, and cross-distribution settings.

\vspace{-2mm}

\subsection{Which Paradigm Performs Better?}

The relative performance is problem-dependent, with no paradigm dominating across all problems and settings:
\begin{itemize}
    \item On the routing problems, the NCO methods generally perform better than (or at least comparably to) the traditional heuristics under the in-distribution and cross-size settings, and generalise reasonably across distributions with augmentation. However, this advantage is not robust to strong distributional shifts, e.g., on Clu-100 SEMO~\cite{laumanns2004running} outperforms all neural heuristics even with augmentation.
    \item On the knapsack problem, the classical MOEAs, led by NSGA-II~\cite{deb2002fast}, generally outperform the neural heuristics under all three settings.
    \item On the flexible job shop scheduling problem, the NCO methods~\cite{smit2026neural} generally outperform the traditional heuristics under the in-distribution and cross-size settings. Similar to the routing problems, this advantage is not robust to strong distributional shifts.
\end{itemize}

\vspace{-2mm}

\subsection{Notable Findings}
\begin{itemize}
    \item \emph{Simple local search remains competitive.} SEMO performs better than (or at least comparably to) the neural heuristics without augmentation on several cases, including MOTSP-50, MOCVRP-50, SD1-10$\times$5, and all cross-distribution problems (on Clu-100, even instance augmentation cannot overturn its lead).
    \item \emph{NCO methods generalise well across problem sizes on routing and scheduling.} Although the generalisation ability of NCO models is often questioned~\cite{joshi2022learning,manchanda2022generalization}, on routing and scheduling problems most of them retain a clear advantage over MOEAs and local search on instances larger than those seen in training (up to five times on routing and twice on scheduling), suggesting that cross-size generalisation is a relative strength of NCO rather than a weakness on these problems, at least against general-purpose search-based methods.
    \item \emph{Cross-distribution generalisation is overlooked.} Even on the routing problems with $n=100$, where NCO methods show strong performance, a shift from a uniform to a clustered distribution of nodes on Euclidean MOTSP is already sufficient for the local search SEMO to outperform all NCO methods, even with augmentation. Likewise, on MO-FJSP, all NCO methods outperform SEMO on SD1-20$\times$10, whereas none does so on SD2-20$\times$10, where the distribution of processing times changes. Although some methods employ post-training fine-tuning to improve performance under such shifts~\cite{manchanda2022generalization, chen2023efficient}, this depends on additional time and target-distribution data.
\end{itemize}

\subsection{Why the Paradigms Perform Differently Across Problems?}

As summarised above, the NCO methods generally perform better than the traditional heuristics on the routing and scheduling problems, but worse on the knapsack problem. We explain this difference as follows:

\begin{itemize}
    \item \emph{NCO methods produce many duplicate solutions on knapsack, where the order of decisions does not matter.} A knapsack solution is a set of items, and the choice of the next item depends only on the items already selected. Thus, two rollouts that have selected the same items, in any order, end in the same solution. These duplicates lead to worse performance. This weakness does not show in single-objective problems, where only the best solution is reported, whereas in MOCOPs the whole Pareto front matters. In contrast, on routing, where the order matters, a solution is a sequence of nodes, and the next node also depends on the current one, so duplicates within a preference are rare. For example, on average 64--66\% of the rollouts of a preference are duplicates on MOKP-100, compared with only 0.4--3.1\% on MOTSP-100 and MOCVRP-100.
    \item \emph{The traditional heuristics have nearly converged on knapsack, but not on routing and scheduling.} Figure~\ref{fig:traj_100} shows how their HV grows with the number of function evaluations (FEs). On MOKP-100, the curves flatten well before the end of the budget $10^7$ FEs, and the three MOEAs nearly reach the exact Pareto fronts, leaving all NCO methods behind. On MOTSP-100, MOCVRP-100 and SD1-20$\times$10, in contrast, the curves are generally still rising at the end of the budget.

\end{itemize}

\section{Conclusion}
This paper empirically compared twelve representative learning-based NCO methods and well-established traditional search-based heuristics (MOEAs and local search), along with random sampling, on a range of multi-objective combinatorial optimisation problems. Three evaluation settings were considered, namely, in-distribution evaluation, cross-size generalisation, and cross-distribution generalisation.

The results, on one hand, demonstrated the potential of NCO methods for solving multi-objective combinatorial problems. They in general outperform evolutionary and local search heuristics on routing and scheduling problems, particularly in terms of their ability to generalise across problem sizes. On the other hand, the results suggest the pressing need for more effective problem-agnostic NCO models. Current state-of-the-art NCO methods perform poorly on knapsack problems, where, unlike routing problems, the order of the items is irrelevant.

It is worth noting that the traditional heuristics considered in this study are rather standard, which may not represent state of the art in the area, e.g., simple randomised local search SEMO (though it performs competitively). More advanced MOEAs and local search heuristics specifically designed for MOCOPs may yield different results, such as those in~\cite{derbel2026efficiently,Jiang2026one,ren2026not}. 
On the NCO side, more recent methods such as 
POCCO~\cite{fan2025preference}, which scales model capacity, may exhibit different performance characteristics. Investigating these approaches would therefore be a valuable direction for future work.